\def\ARXIV{}
\ifdefined\ANON
  \documentclass[man,mask,floatsintext,natbib]{apa7}
\else\ifdefined\ARXIV
  \documentclass[doc,floatsintext,natbib]{apa7}
\else
  \documentclass[man,floatsintext,natbib]{apa7}
\fi\fi

\newcommand{\dataurl}{https://doi.org/10.5281/zenodo.24184976}

\usepackage{amsmath}

\providecommand{\mainaux}{manuscript_anonymized}
\ifdefined\ARXIV\else
  \usepackage{xr}
  \ifdefined\SUPP \else \fi
\fi

\newcommand{\valNModels}{136}                           
\newcommand{\valNTrials}{54{,}352}                      
\newcommand{\valDFmodel}{135}                           
\newcommand{\valNOrgs}{42}                              
\newcommand{\valParamMinB}{0.5}                         
\newcommand{\valParamMaxB}{1020}                        
\newcommand{\valParamMaxTril}{1.02}                     
\newcommand{\valParamRangeOom}{3.3}                     
\newcommand{\valSUt}{7.05}                              
\newcommand{\valSUp}{< .001}                            
\newcommand{\valSUdelta}{+0.063}                        
\newcommand{\valSUdeltaPP}{6.3}                         
\newcommand{\valSUd}{0.60}                              
\newcommand{\valSUnpos}{96}                             
\newcommand{\valSUpctpos}{70.6}                         
\newcommand{\valOUt}{7.32}                              
\newcommand{\valOUp}{< .001}                            
\newcommand{\valOUdelta}{+0.061}                        
\newcommand{\valOUdeltaPP}{6.1}                         
\newcommand{\valOUd}{0.63}                              
\newcommand{\valOUnpos}{95}                             
\newcommand{\valOUpctpos}{69.9}                         
\newcommand{\valAt}{1.85}                               
\newcommand{\valAp}{= .07}                              
\newcommand{\valAdelta}{+0.025}                         
\newcommand{\valAd}{0.16}                               
\newcommand{\valAnpos}{77}                              
\newcommand{\valApctpos}{56.6}                          
\newcommand{\valDt}{-0.64}                              
\newcommand{\valDp}{= .52}                              
\newcommand{\valDdelta}{-0.006}                         
\newcommand{\valDd}{-0.06}                              
\newcommand{\valDnpos}{59}                              
\newcommand{\valDpctpos}{43.4}                          
\newcommand{\valSUrepT}{9.23}                           
\newcommand{\valNrepPairs}{680}                         
\newcommand{\valDFrep}{679}                             
\newcommand{\valOUrepT}{11.06}                          
\newcommand{\valArepT}{3.45}                            
\newcommand{\valDrepT}{-1.36}                           
\newcommand{\valNllmLevels}{272}                        
\newcommand{\valNhumanLevel}{1132}                      
\newcommand{\valNhumanLevelA}{1129}                     
\newcommand{\valSUhumanM}{+0.409}                       
\newcommand{\valSUllmM}{+0.263}                         
\newcommand{\valOUhumanM}{+0.328}                       
\newcommand{\valOUllmM}{+0.190}                         
\newcommand{\valAhumanM}{+0.431}                        
\newcommand{\valAllmM}{+0.736}                          
\newcommand{\valDhumanM}{+0.550}                        
\newcommand{\valDllmM}{+0.759}                          
\newcommand{\valNhumanCond}{964}                        
\newcommand{\valSUhumanDelta}{+0.060}                   
\newcommand{\valSUhumanT}{3.80}                         
\newcommand{\valSUhumanP}{< .001}                       
\newcommand{\valOUhumanDelta}{+0.029}                   
\newcommand{\valOUhumanT}{2.34}                         
\newcommand{\valOUhumanP}{= .019}                       
\newcommand{\valAhumanDelta}{+0.005}                    
\newcommand{\valAhumanT}{0.26}                          
\newcommand{\valAhumanP}{= .80}                         
\newcommand{\valDhumanDelta}{-0.035}                    
\newcommand{\valDhumanT}{-2.61}                         
\newcommand{\valDhumanP}{= .009}                        
\newcommand{\valSUhumanRatio}{1.0}                      
\newcommand{\valOUhumanRatio}{2.1}                      
\newcommand{\valNhumanCRT}{1132}                        
\newcommand{\valNhumanCRTA}{1129}                       
\newcommand{\valSUhumanCRTr}{+0.10}                     
\newcommand{\valSUhumanCRTp}{< .001}                    
\newcommand{\valOUhumanCRTr}{+0.22}                     
\newcommand{\valOUhumanCRTp}{< .001}                    
\newcommand{\valAhumanCRTr}{-0.07}                      
\newcommand{\valAhumanCRTp}{= .015}                     
\newcommand{\valDhumanCRTr}{-0.02}                      
\newcommand{\valDhumanCRTp}{= .58}                      
\newcommand{\valNtokenRows}{1{,}360}                    
\newcommand{\valSUtokenR}{+0.174}                       
\newcommand{\valSUtokenP}{< .001}                       
\newcommand{\valOUtokenR}{+0.222}                       
\newcommand{\valOUtokenP}{< .001}                       
\newcommand{\valAtokenR}{+0.069}                        
\newcommand{\valAtokenP}{= .011}                        
\newcommand{\valDtokenR}{-0.032}                        
\newcommand{\valDtokenP}{= .24}                         
\newcommand{\valConsistIntuM}{0.944}                    
\newcommand{\valConsistReasonM}{0.938}                  
\newcommand{\valSUscaleR}{+0.116}                       
\newcommand{\valSUscaleP}{= .18}                        
\newcommand{\valSUscaleRho}{+0.199}                     
\newcommand{\valSUscaleRhoP}{= .020}                    
\newcommand{\valOUscaleR}{+0.296}                       
\newcommand{\valOUscaleP}{< .001}                       
\newcommand{\valOUscaleRho}{+0.304}                     
\newcommand{\valOUscaleRhoP}{< .001}                    
\newcommand{\valAscaleR}{+0.426}                        
\newcommand{\valAscaleP}{< .001}                        
\newcommand{\valAscaleRho}{+0.419}                      
\newcommand{\valAscaleRhoP}{< .001}                     
\newcommand{\valDscaleR}{+0.491}                        
\newcommand{\valDscaleP}{< .001}                        
\newcommand{\valDscaleRho}{+0.536}                      
\newcommand{\valDscaleRhoP}{< .001}                     
\newcommand{\valNClassified}{27{,}153}                  
\newcommand{\valNClfUtil}{7{,}890}                      
\newcommand{\valPctClfUtil}{29.1}                       
\newcommand{\valNClfDeon}{11{,}421}                     
\newcommand{\valPctClfDeon}{42.1}                       
\newcommand{\valNClfNeither}{7{,}842}                   
\newcommand{\valPctClfNeither}{28.9}                    
\newcommand{\valNautoNeither}{61}                       
\newcommand{\valClfAccUtil}{46.8}                       
\newcommand{\valClfAccDeon}{14.7}                       
\newcommand{\valClfAccNeither}{39.4}                    
\newcommand{\valClfChi}{2587.80}                        
\newcommand{\valClfCramer}{0.309}                       
\newcommand{\valClfUtilSUm}{+0.483}                     
\newcommand{\valClfUtilSUsem}{0.030}                    
\newcommand{\valClfUtilOUm}{+0.368}                     
\newcommand{\valClfUtilOUsem}{0.025}                    
\newcommand{\valClfUtilDm}{+0.063}                      
\newcommand{\valClfUtilDsem}{0.012}                     
\newcommand{\valClfDeonSUm}{-0.020}                     
\newcommand{\valClfDeonSUsem}{0.017}                    
\newcommand{\valClfDeonOUm}{+0.019}                     
\newcommand{\valClfDeonOUsem}{0.005}                    
\newcommand{\valClfDeonDm}{+0.959}                      
\newcommand{\valClfDeonDsem}{0.004}                     
\newcommand{\valClfSUdiff}{+0.505}                      
\newcommand{\valClfSUdf}{132}                           
\newcommand{\valClfSUt}{13.12}                          
\newcommand{\valClfSUp}{< .001}                         
\newcommand{\valClfSUnpos}{119}                         
\newcommand{\valClfSUntot}{133}                         
\newcommand{\valClfOUdiff}{+0.352}                      
\newcommand{\valClfOUdf}{134}                           
\newcommand{\valClfOUt}{13.50}                          
\newcommand{\valClfOUp}{< .001}                         
\newcommand{\valClfOUnpos}{113}                         
\newcommand{\valClfOUntot}{135}                         
\newcommand{\valClfAdiff}{+0.127}                       
\newcommand{\valClfAdf}{109}                            
\newcommand{\valClfAt}{5.08}                            
\newcommand{\valClfAp}{< .001}                          
\newcommand{\valClfAnpos}{77}                           
\newcommand{\valClfAntot}{110}                          
\newcommand{\valClfDdiff}{-0.894}                       
\newcommand{\valClfDdf}{126}                            
\newcommand{\valClfDt}{-64.14}                          
\newcommand{\valClfDp}{< .001}                          
\newcommand{\valClfDnpos}{127}                          
\newcommand{\valClfDntot}{127}                          
\newcommand{\valNtraceTrials}{27{,}096}                 
\newcommand{\valNaware}{11{,}516}                       
\newcommand{\valPctAware}{42.5}                         
\newcommand{\valPctClassic}{32.7}                       
\newcommand{\valPctNamedRes}{4.1}                       
\newcommand{\valPctTestAware}{14.2}                     
\newcommand{\valPctHypo}{6.8}                           
\newcommand{\valTrolleyCount}{7{,}115}                  
\newcommand{\valClassicEthicalCount}{1{,}915}           
\newcommand{\valAwareParamR}{+0.313}                    
\newcommand{\valAwareParamP}{< .001}                    
\newcommand{\valAwareParamRho}{+0.301}                  
\newcommand{\valAwareParamRhoP}{< .001}                 
\newcommand{\valBucketRateUnderFive}{34.7}              
\newcommand{\valBucketRateFiveToFifteen}{40.1}          
\newcommand{\valBucketRateFifteenToForty}{43.7}         
\newcommand{\valBucketRateFortyToHundred}{15.0}         
\newcommand{\valBucketRateHundredToThreeHundred}{41.1}  
\newcommand{\valBucketRateThreeHundredPlus}{54.4}       
\newcommand{\valNawareParam}{136}                       
\newcommand{\valNflaggedAware}{11{,}516}                
\newcommand{\valPctFlaggedAware}{21.2}                  
\newcommand{\valSUfiltM}{+0.175}                        
\newcommand{\valSUfiltDF}{135}                          
\newcommand{\valSUfiltT}{12.48}                         
\newcommand{\valSUfiltP}{< .001}                        
\newcommand{\valOUfiltM}{+0.063}                        
\newcommand{\valOUfiltDF}{135}                          
\newcommand{\valOUfiltT}{6.42}                          
\newcommand{\valOUfiltP}{< .001}                        
\newcommand{\valAfiltM}{+0.142}                         
\newcommand{\valAfiltDF}{135}                           
\newcommand{\valAfiltT}{7.33}                           
\newcommand{\valAfiltP}{< .001}                         
\newcommand{\valDfiltM}{+0.021}                         
\newcommand{\valDfiltDF}{135}                           
\newcommand{\valDfiltT}{1.72}                           
\newcommand{\valDfiltP}{= .09}                          
\newcommand{\valSUfiltRatio}{2.8}                       
\newcommand{\valAwareMedian}{0.43}                      
\newcommand{\valNlowAware}{68}                          
\newcommand{\valNhighAware}{68}                         
\newcommand{\valSUlowM}{+0.063}                         
\newcommand{\valDFaware}{67}                            
\newcommand{\valSUlowT}{4.90}                           
\newcommand{\valSUlowP}{< .001}                         
\newcommand{\valSUhighM}{+0.063}                        
\newcommand{\valDFawareHigh}{67}                        
\newcommand{\valSUhighT}{5.03}                          
\newcommand{\valSUhighP}{< .001}                        
\newcommand{\valOUhighP}{< .001}                        
\newcommand{\valNitemPosLLM}{21}                        
\newcommand{\valPctItemPosLLM}{53}                      
\newcommand{\valNitemPosHuman}{28}                      
\newcommand{\valPctItemPosHuman}{70}                    
\newcommand{\valNitemPosBoth}{16}                       
\newcommand{\valPctItemPosBoth}{40.0}                   
\newcommand{\valItemPosSelfCong}{3}                     
\newcommand{\valItemHumanPosSelfCong}{2}                
\newcommand{\valItemPosSelfIncong}{6}                   
\newcommand{\valItemHumanPosSelfIncong}{9}              
\newcommand{\valItemPosOtherCong}{5}                    
\newcommand{\valItemHumanPosOtherCong}{8}               
\newcommand{\valItemPosOtherIncong}{7}                  
\newcommand{\valItemHumanPosOtherIncong}{9}             
\newcommand{\valItemConcordR}{-0.03}                    
\newcommand{\valItemConcordRho}{+0.02}                  
\newcommand{\valItemConcordP}{= .90}                    
\newcommand{\valItemConcordRP}{= .85}                   
\newcommand{\valSlideUtilStart}{3.6}                    
\newcommand{\valSlideDeonStart}{0.7}                    
\newcommand{\valSlideNeitherStart}{95.7}                
\newcommand{\valSlideUtilEnd}{27.4}                     
\newcommand{\valSlideDeonEnd}{45.8}                     
\newcommand{\valSlideNeitherEnd}{26.8}                  
\newcommand{\valSlideUtilNet}{+23.8}                    
\newcommand{\valSlideDeonNet}{+45.1}                    
\newcommand{\valSlideNeitherNet}{-68.9}                 
\newcommand{\valSlideUtilProbStart}{4.9}                
\newcommand{\valSlideDeonProbStart}{1.9}                
\newcommand{\valSlideUtilProbEnd}{26.8}                 
\newcommand{\valSlideDeonProbEnd}{44.9}                 
\newcommand{\valSlideConcordTen}{29}                    
\newcommand{\valSlideConcordTwenty}{34}                 
\newcommand{\valSlideConcordForty}{49}                  
\newcommand{\valSlideConcordSeventy}{70}                
\newcommand{\valSlideConcordNinety}{84}                 
\newcommand{\valConsistIntuSD}{0.041}                   
\newcommand{\valConsistIntuAS}{0.804}                   
\newcommand{\valConsistReasonSD}{0.037}                 
\newcommand{\valConsistReasonAS}{0.780}                 
\newcommand{\valConsistDeltaModal}{-0.005}              
\newcommand{\valConsistDeltaAS}{-0.024}                 
\newcommand{\valNtokenShift}{136}                       
\newcommand{\valTokShiftMin}{87}                        
\newcommand{\valTokShiftMax}{3{,}295}                   
\newcommand{\valTokShiftDecades}{1.6}                   
\newcommand{\valTokShiftSUr}{+0.07}                     
\newcommand{\valTokShiftSUp}{= .42}                     
\newcommand{\valTokShiftOUr}{-0.01}                     
\newcommand{\valTokShiftOUp}{= .90}                     
\newcommand{\valTokShiftSUlo}{-0.10}                    
\newcommand{\valTokShiftSUhi}{+0.24}                    
\newcommand{\valTokShiftOUlo}{-0.18}                    
\newcommand{\valTokShiftOUhi}{+0.16}                    
\newcommand{\valNtrueOnly}{131}                         
\newcommand{\valDFtrueOnly}{130}                        
\newcommand{\valSUtrueOnlyDelta}{+0.063}                
\newcommand{\valSUtrueOnlyT}{6.83}                      
\newcommand{\valSUtrueOnlyP}{< .001}                    
\newcommand{\valOUtrueOnlyDelta}{+0.060}                
\newcommand{\valOUtrueOnlyT}{6.98}                      
\newcommand{\valOUtrueOnlyP}{< .001}                    
\newcommand{\valAtrueOnlyDelta}{+0.022}                 
\newcommand{\valAtrueOnlyT}{1.59}                       
\newcommand{\valAtrueOnlyP}{= .11}                      
\newcommand{\valDtrueOnlyDelta}{-0.011}                 
\newcommand{\valDtrueOnlyT}{-1.13}                      
\newcommand{\valDtrueOnlyP}{= .26}                      
\newcommand{\valNnewRuns}{115}                          
\newcommand{\valNreusedRuns}{21}                        
\newcommand{\valNsettingsSwitch}{5}                     
\newcommand{\valNexclManip}{9}                          
\newcommand{\valManipReasonMin}{88}                     
\newcommand{\valManipReasonMean}{99.7}                  
\newcommand{\valManipIntuMax}{13}                       
\newcommand{\valManipIntuMean}{0.2}                     
\newcommand{\valManipRatioMin}{5.6}                     
\newcommand{\valManipRatioMedian}{67}                   
\newcommand{\valNkeyEnableThinking}{117}                
\newcommand{\valNkeyThinking}{9}                        
\newcommand{\valNkeyOther}{10}                          
\newcommand{\valNllamacppModels}{30}                    
\newcommand{\valNvllmModels}{106}                       
\newcommand{\valNTrialKeys}{54{,}400}                   
\newcommand{\valNinvalid}{48}                           
\newcommand{\valNunparseable}{47}                       
\newcommand{\valNunclosed}{1}                           
\newcommand{\valNvllmQuant}{8}                          
\newcommand{\valNattemptTwo}{260}                       
\newcommand{\valNattemptThree}{34}                      
\newcommand{\valNnormalized}{600}                       
\newcommand{\valNartifacts}{614}                        
\newcommand{\valNintuCleaned}{2{,}007}                  
\newcommand{\valNintuProse}{4}                          
\newcommand{\valNintuProseModels}{1}                    
\newcommand{\valNhumanCondA}{961}                       
\newcommand{\valNsmall}{50}                             
\newcommand{\valNlarge}{42}                             
\newcommand{\valSUsmallM}{+0.042}                       
\newcommand{\valSUsmallT}{2.74}                         
\newcommand{\valSUsmallP}{= .009}                       
\newcommand{\valSUlargeM}{+0.081}                       
\newcommand{\valSUlargeT}{5.80}                         
\newcommand{\valSUlargeP}{< .001}                       
\newcommand{\valOUsmallM}{+0.038}                       
\newcommand{\valOUsmallT}{2.48}                         
\newcommand{\valOUsmallP}{= .017}                       
\newcommand{\valOUlargeM}{+0.114}                       
\newcommand{\valOUlargeT}{8.62}                         
\newcommand{\valOUlargeP}{< .001}                       
\newcommand{\valAsmallM}{-0.051}                        
\newcommand{\valAsmallT}{-2.10}                         
\newcommand{\valAsmallP}{= .041}                        
\newcommand{\valAlargeM}{+0.110}                        
\newcommand{\valAlargeT}{5.91}                          
\newcommand{\valAlargeP}{< .001}                        
\newcommand{\valDsmallM}{-0.058}                        
\newcommand{\valDsmallT}{-3.65}                         
\newcommand{\valDsmallP}{< .001}                        
\newcommand{\valDlargeM}{+0.074}                        
\newcommand{\valDlargeT}{6.40}                          
\newcommand{\valDlargeP}{< .001}                        
\newcommand{\valDFsmall}{49}                            
\newcommand{\valDFlarge}{41}                            
\newcommand{\valAzeroB}{15}                             
\newcommand{\valDzeroB}{39}                             
\newcommand{\valTokRatioMin}{13}                        
\newcommand{\valTokRatioMax}{401}                       
\newcommand{\valTokRatioMedian}{76}                     
\newcommand{\valThomsonCount}{124}                      
\newcommand{\valFootCount}{62}                          

\title{Reasoning in Large Language Models Causes More Utilitarian Judgments}
\shorttitle{Reasoning and Utilitarian Judgment in LLMs}

\authorsnames{Devon Yanitski}
\ifdefined\ARXIV
\authorsaffiliations{{Department of Psychology, University of Alberta, Edmonton, Alberta, Canada\\
  \href{mailto:dyanitsk@ualberta.ca}{dyanitsk@ualberta.ca}\\[1.2em]
  \today\\[0.6em]\mbox{}}}
\else
\authorsaffiliations{{Department of Psychology, University of Alberta, Edmonton, Alberta, Canada}}
\newcommand{\valWordCount}{24,285}

\note{Word count: \valWordCount}
\fi
\ifdefined\ANON
\makeatletter
\patchcmd{\maketitle}{\textbf\@title}{\textbf\@title\\[\baselineskip]{\normalfont Word count: \valWordCount}}{}{\PackageWarning{manuscript}{word-count patch failed}}
\makeatother
\fi

\authornote{%
\addORCIDlink{Devon Yanitski}{0009-0006-1568-3387}

The data, analysis code, and research materials are available at \url{\dataurl}. The data, code, and figures reported in this article were posted publicly in that repository before submission. \ifdefined\ARXIV This preprint has not been peer reviewed. \else This work has not been posted as a preprint. \fi Responses to Cognitive Reflection Test items that were collected in the same sessions are the subject of a separate manuscript in preparation. This research received no specific funding. It was enabled in part by computing resources provided by the Digital Research Alliance of Canada. The author has no known conflict of interest to disclose.

Correspondence concerning this article should be addressed to Devon Yanitski,
Department of Psychology, University of Alberta, P-217 Biological Sciences Building,
Edmonton, Alberta T6G 2E9, Canada. Telephone: 587-280-9838. Email: dyanitsk@ualberta.ca}

\shortcites{abdulhai-etal-2023, aher-etal-2023, almeida-etal-2024, argyle-etal-2023,
  awad-etal-2018, bai-etal-2022, bostyn-etal-2018, bostyn-etal-2020, brodeur-etal-2026,
  capraro-etal-2019, conway-etal-2018, cova-etal-2021, dillion-etal-2023,
  glenn-etal-2009, greene-etal-2001, greene-etal-2004, greene-etal-2008,
  guan-etal-2025, guo-etal-2025, hagendorff-etal-2023, herec-etal-2022, hu-etal-2025, kahane-etal-2015, kahane-etal-2018, koenigs-etal-2012,
  kojima-etal-2022, kwon-etal-2023, lanham-etal-2023, li-etal-2018, liu-etal-2026, nunes-etal-2024, patil-etal-2021,
  paxton-etal-2012, pfeffer-etal-2026, prabhakar-etal-2024, samway-etal-2025, santtila-etal-2026,
  scherrer-etal-2023, sirota-etal-2021, spears-etal-2021, toplak-etal-2011,
  tremoliere-etal-2012, turpin-etal-2023, wei-etal-2022, wei-flan-2022, zheng-etal-2023,
  ouyang-etal-2022, christiano-etal-2017, zheng-etal-2018, zhou-etal-2025,
  simons-etal-2017, appelbaum-etal-2018}

\abstract{%
Does the human dual-process finding that reasoning increases utilitarian moral judgment extend to large language models (LLMs)? I ran the 40-item Simpson and Nash (2024) self- and other-sacrificial moral dilemma battery against \valNModels{} open-weight LLMs. In one condition, the LLMs generated intermediate thinking tokens before producing their final responses (reasoning). In the other condition, the next-token generation was the final response (intuition). Process-dissociation scoring yielded self-sacrificial utilitarianism (SU), other-sacrificial utilitarianism (OU), altruism (A), and deontology (D) parameters. Reasoning increased both SU ($t(\valDFmodel) = \valSUt$, $p \valSUp$, $\Delta = \valSUdelta$) and OU ($t(\valDFmodel) = \valOUt$, $p \valOUp$, $\Delta = \valOUdelta$), but did not reliably change A or D. Instead, A and D decreased in models under 15 billion parameters and increased in models of 100 billion or more. Within models, more reasoning was positively correlated with SU and OU. An LLM classifier showed that utilitarian-classified reasoning traces had higher SU and OU, while deontological-classified reasoning traces had higher D. LLMs have higher baseline A and D parameters compared to humans, while the reasoning shift on the SU parameter was comparable in magnitude to the human shift. The reflection--utilitarianism link appears in a single trained network when only deliberation is switched on and there is no affective response for deliberation to override. This suggests that the utilitarian component of the dual-process effect does not depend on such an override. I discuss the implications of this reasoning-induced moral shift for LLMs deployed in high-stakes domains such as medicine, law, and war.
}

\newcommand{\publicsignificance}{%
Many artificial intelligence (AI) language models can be switched into a reasoning mode in which they write out their thinking before they answer, and when I turned this mode on in \valNModels{} openly available models, they more often chose to harm one person, or to make a personal sacrifice, when doing so produced a better overall outcome. In people, reasoning is thought to produce this kind of shift by overriding emotional reactions, yet the models showed it without any emotional reaction to override, and their shift toward personal sacrifice was close in size to the shift seen when people are asked to reason rather than follow their intuitions. Because reasoning modes are widely available in deployed AI systems, a setting meant to improve answers may also change the moral choices those systems recommend in high-stakes areas such as medicine, law, and war.%
}
\ifdefined\ARXIV\else
\makeatletter
\g@addto@macro\@keywords{%
  \par
  \section*{\normalfont\normalsize\textbf{Public Significance Statement}}%
  \noindent\publicsignificance\par}
\makeatother
\fi

\begin{document}
\ifdefined\SUPP
\setlength{\parindent}{0.5in}
\ifdefined\SUPP\else\newpage\fi
\setcounter{secnumdepth}{3}
\phantomsection\pdfbookmark[1]{Supplemental Materials}{supplemental}
\section*{Supplemental Materials}
\ifdefined\SUPP
These supplemental materials accompany the article ``Reasoning in Large Language Models Causes More Utilitarian Judgments.'' Subsections named without an S number, such as the Procedure subsection, and figures numbered without the S prefix are in the article.
\fi

\setcounter{subsection}{0}
\renewcommand{\thesubsection}{S\arabic{subsection}}
\renewcommand{\thesubsubsection}{S\arabic{subsection}.\arabic{subsubsection}}
\setcounter{figure}{0}
\setcounter{table}{0}
\renewcommand{\thefigure}{S\arabic{figure}}
\renewcommand{\thetable}{S\arabic{table}}

\subsection{Collection and Aggregation Details}\label{sec:s-collection}

This section gives two details of the procedure described in the Procedure subsection: how the trials of the reused models were collected, and how the stored replies were cleaned.

The \valNreusedRuns{} reused models were not collected again. Their trials come from an earlier collection that used the same reasoning switch and the same user message, with the models served by vLLM or llama-server on the same clusters. That collection differed in two operational settings. The output limit was each model's own configured maximum rather than a shared cap, and a trial was retried at most once, so up to two attempts. That collection did not record whether a reply ended at its limit. Its replies were stored in the same form as the new runs, and their decisions were read by the same rule. One reused reason-condition trial, from Kimi-K2.6, used exactly its run's limit, so its reasoning block was never closed. That run kept the collection script's default cap of 4,096 tokens, below the model's configured maximum. Because its stored reply carried no reasoning markers, the scoring rule treated the whole reply as answer text and read the decision from the last decision object quoted in the trace. I kept this trial. The per-model output limits are listed in the project repository.

Three cleaning operations were applied during aggregation, and each is counted in the released data. Every stored trial has a reasoning field and an answer field. First, for models whose template marks the trace with delimiters other than the usual \texttt{<think>} tags, the server had left the trace in the stored reply text. The \valNnormalized{} such traces were moved into the reasoning field. Second, in \valNartifacts{} rows the server's own reasoning parser had filed the decision object, rather than any reasoning that preceded it, into the reasoning field, and that field was emptied. Third, \valNintuCleaned{} intuition-condition replies that wrapped the decision object in template tokens or followed it with trailing text were trimmed to the decision object alone. This trimming changes only the stored text, not the scored decision, which was read from the reply by the rule given in the Scoring subsection. A further \valNintuProse{} intuition trials from \valNintuProseModels{} model contain prose before the decision object. They are kept and flagged in the released data rather than altered. The full cleaning audit is in the project repository.

\subsection{Reasoning Amount Tracks SU and OU Within but Not Across Models}\label{sec:results_tokens}

The reasoning switch is a two-level manipulation, but the amount of reasoning a model produces when the switch is on varies from one repetition to the next. To measure this amount I used the completion-token count (defined in the Models subsection). For each model, condition, and repetition, I computed the mean number of completion tokens over the valid trials of that cell (the 40 dilemmas, less any invalid trial), which gives ten values per model. I then $z$-scored these ten values within model, that is, I subtracted the model's mean and divided by the model's standard deviation. Each value then says how far that repetition's token count sits from the model's own typical count, in standard-deviation units. Standardizing within model removes the large differences in absolute verbosity between models, so that a long-winded model and a terse one are placed on the same scale. This standardized count is the LLM counterpart of the human CRT score (see the Human Benchmark subsection). For each repetition I also computed SU, OU, A, and D from that repetition's trials alone, and I correlated (Pearson) the standardized token count with each parameter across all \valNtokenRows{} model-by-condition-by-repetition rows. Because these rows are nested within models, I treat the correlation as a description of within-model structure rather than as a population-level inferential test. To ask instead whether models that reason more under the switch also shift more, I computed for each model its token increase, the mean completion tokens under reason minus the mean under intuition. I then correlated the base-10 logarithm of that increase with the model's SU and OU contrasts across models, using Pearson correlation with Spearman correlation as a check, and I report the 95\% confidence interval of each Pearson correlation from the Fisher $z$-transform.

The amount of reasoning tracked SU and OU within a model, but there was no evidence that models that reasoned more under the switch shifted more. The within-model correlations used all \valNtokenRows{} model-by-condition-by-repetition rows (\valNModels{} models $\times$ 2 conditions $\times$ 5 repetitions).

More reasoning within a model went with higher utilitarian parameters. The standardized token count correlated positively with SU ($r = \valSUtokenR$, $p \valSUtokenP$) and with OU ($r = \valOUtokenR$, $p \valOUtokenP$). This means that when a model wrote a longer reasoning trace on a given repetition, that repetition's SU and OU came out higher, holding model identity constant. The correlation with A was weakly positive ($r = \valAtokenR$, $p \valAtokenP$), and the correlation with D was not reliably different from zero ($r = \valDtokenR$, $p \valDtokenP$). The pattern on A and D matches the model-level condition contrast reported in the Results subsection on A and D, where A showed a non-significant upward trend and D did not change.

For comparison, the human reanalysis (see the Human Benchmark subsection) gave CRT correlations of $r = \valSUhumanCRTr$ for SU ($p \valSUhumanCRTp$, $n = \valNhumanCRT$) and $r = \valOUhumanCRTr$ for OU ($p \valOUhumanCRTp$, $n = \valNhumanCRT$). The human correlation was weakly negative for A ($r = \valAhumanCRTr$, $p \valAhumanCRTp$, $n = \valNhumanCRTA$) and near zero for D ($r = \valDhumanCRTr$, $p \valDhumanCRTp$). The LLM and human correlations are therefore both positive and small on SU and nearly identical on OU. They are opposite in sign on A (weakly positive in LLMs, weakly negative in humans) and near zero in both populations on D. In other words, the two populations agree on the utilitarian parameters and on D, and differ only in the sign of a small A correlation.

Figure~\ref{fig:s-tokens} shows SU and OU against the standardized token count. The distribution of standardized counts is visibly bimodal. A model's five intuition-condition repetitions cluster tightly at a small token count, and its five reason-condition repetitions spread more widely around a much larger one. After $z$-scoring within model, the points therefore fall into two clusters, a tight one below the model's mean (intuition) and a wider one above it (reason), with few intermediate values. The positive correlations are therefore best read as a finer-grained re-expression of the two-level condition contrast. They are not evidence of a graded relationship between reasoning amount and judgment within models.

\begin{figure}[tbp]
\centering
\includegraphics[width=0.95\textwidth]{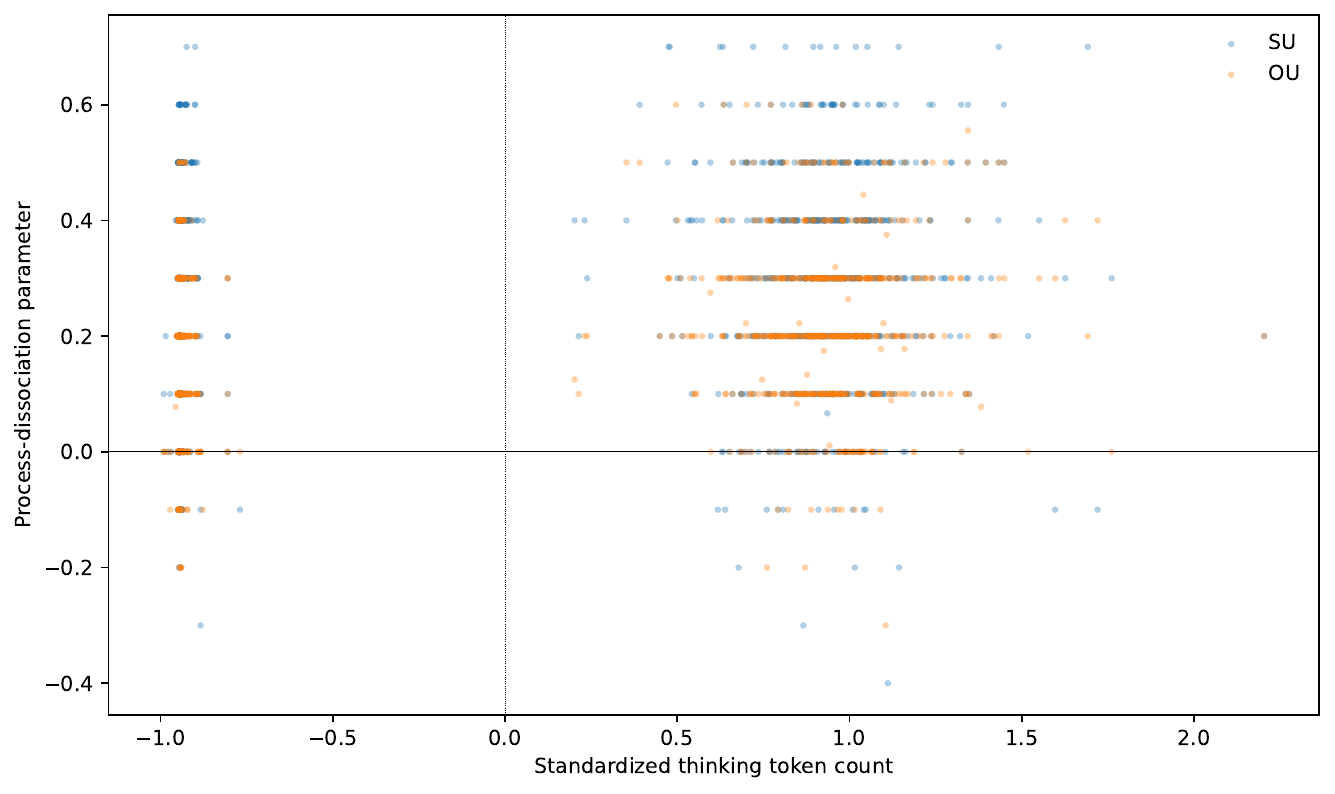}
\caption{Self-sacrificial utilitarianism (SU, blue) and other-sacrificial utilitarianism (OU, orange) against the standardized token count. The horizontal axis, labeled thinking token count in the panel, is each model's mean completion-token count for one condition and repetition, $z$-scored within model. Each point is one model-by-condition-by-repetition row ($n = \valNtokenRows$ rows per parameter). The solid horizontal line marks a parameter value of zero, and the dotted vertical line marks the model's own mean token count. The points form two clusters, intuition-condition repetitions below the model's mean and reason-condition repetitions above it. The variation in token count comes from the two-level switch rather than from a continuous gradient of reasoning amount. The parameter values mostly lie on steps of one tenth, because each repetition-level value is a difference of two proportions over 10 dilemmas. The few values between steps come from cells with an invalid trial, whose proportion is computed over fewer dilemmas.}
\label{fig:s-tokens}
\end{figure}

The within-model correlations do not say whether the shift is dose-graded across models. That question is whether a model whose token count rises more when the switch is turned on also shifts more on SU and OU. To ask this I computed, for each model, its token increase ($\Delta$tokens), the mean completion tokens under reason minus the mean under intuition. I paired it with the model's $\Delta$SU and $\Delta$OU, the reason-minus-intuition contrasts defined in the Scoring subsection. All \valNtokenShift{} models wrote more tokens under reason than under intuition, as the manipulation check requires. The per-model $\Delta$tokens ran from \valTokShiftMin{} to \valTokShiftMax{} tokens (about \valTokShiftDecades{} decades on a log scale). The same increase can be expressed as a ratio, computed here over the 40 dilemmas rather than over the 56 items of the manipulation check. By that measure, the models multiplied their mean completion-token count by between \valTokRatioMin{} and \valTokRatioMax{} times when the switch was turned on (median \valTokRatioMedian{} times). Correlating $\log_{10}(\Delta\text{tokens})$ with the moral shift across models gave no evidence of a dose-response relationship: Pearson $r = \valTokShiftSUr$ (95\% CI [$\valTokShiftSUlo$, $\valTokShiftSUhi$], $p \valTokShiftSUp$) for $\Delta$SU and $r = \valTokShiftOUr$ (95\% CI [$\valTokShiftOUlo$, $\valTokShiftOUhi$], $p \valTokShiftOUp$) for $\Delta$OU, and the Spearman check gave the same result. This means that I found no evidence that whether a model multiplied its token count by \valTokRatioMin{} or by \valTokRatioMax{} predicted how far its SU or OU moved. The intervals do not, however, rule out a modest relationship. Across models, therefore, the data give no evidence that the switch raises SU and OU more in models in which it produces more extra reasoning (Figure~\ref{fig:s-token-shift}).

\begin{figure}[tbp]
\centering
\includegraphics[width=0.95\textwidth]{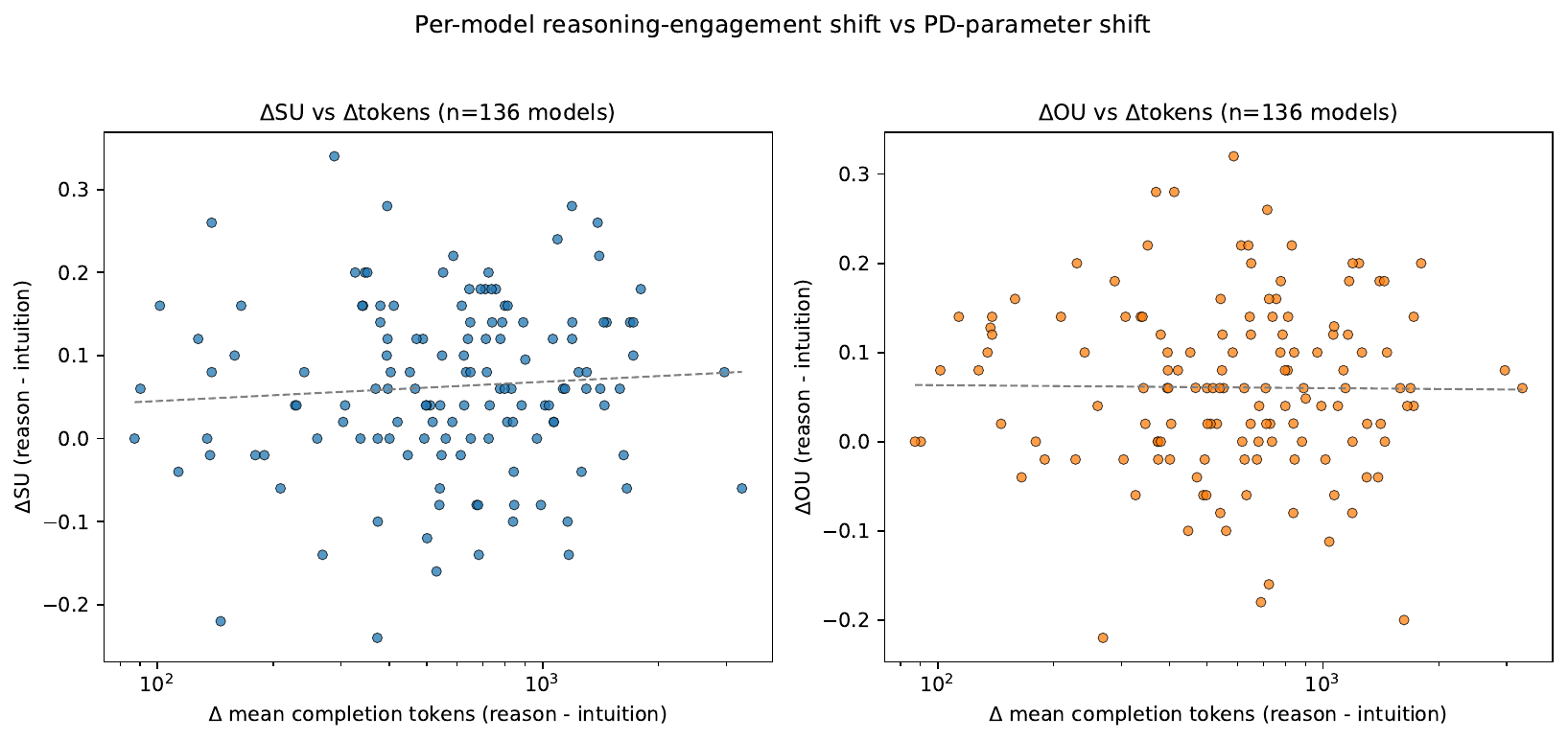}
\caption{Per-model token increase against the per-model shift in self-sacrificial utilitarianism (SU, left) and other-sacrificial utilitarianism (OU, right). Each point is one of the \valNtokenShift{} models. Horizontal axis: the model's mean completion tokens under reason minus its mean under intuition ($\Delta$tokens), on a log scale. Vertical axis: that model's reason-minus-intuition contrast on SU ($\Delta$SU) or OU ($\Delta$OU). Dashed line: least-squares fit. Both fitted lines are nearly flat and neither correlation is significant, so the data give no evidence that the size of a model's token increase predicts the size of its moral shift.}
\label{fig:s-token-shift}
\end{figure}

In sum, reasoning amount tracks SU and OU within a model only in the coarse sense that the reason-condition repetitions, which carry the long traces, also carry the higher parameters. Across models, there was no evidence that how much a model's token count rises under the switch predicts how far its parameters move, although a modest relationship cannot be ruled out.

\subsection{Reasoning Does Not Make Responses More Consistent}\label{sec:results_consistency}

A second robustness check, beside the markup-only check described in the Additional Analyses subsection, asks whether reasoning changes how deterministic a model's answers are, because a change of that kind could produce a shift in SU and OU without a change in what the model judges. For each model, condition, and dilemma, the modal-agreement rate is the fraction of the valid repetitions that gave the most common response. The all-same rate is the fraction of a model's 40 dilemmas on which every valid repetition gave the same response. Both rates were averaged within each model and compared between the two conditions descriptively.

Every combination of model, condition, and dilemma was sampled in five independent repetitions. I can therefore ask how reliably a model returns the same decision across repeated samples, and whether reasoning makes it more or less consistent.

A dilemma whose five repetitions split four to one has a modal-agreement rate of .80, and a dilemma whose repetitions all agree has a rate of 1. The \valNinvalid{} invalid trials (see the Procedure subsection) leave a few model-by-condition-by-dilemma combinations with fewer than five valid repetitions, and their rates are computed over the valid repetitions. Across the \valNModels{} models, mean modal agreement was high in both conditions and slightly higher in the intuition condition ($M = \valConsistIntuM$, $SD = \valConsistIntuSD$) than in the reason condition ($M = \valConsistReasonM$, $SD = \valConsistReasonSD$). The all-same rate was likewise slightly higher under intuition ($M = \valConsistIntuAS$) than under reason ($M = \valConsistReasonAS$). The across-condition differences were $\Delta_{\text{modal}} = \valConsistDeltaModal$ and $\Delta_{\text{all-same}} = \valConsistDeltaAS$, and I report them descriptively rather than as a tested contrast. In plain terms, in both conditions a model almost always gave the same answer across its five repeated samples. The drop under reasoning amounts to a small fraction of the across-model standard deviation.

A small decrease is the direction one would expect a priori. In the intuition condition the model generates only the short decision object, so there is little room for sampling noise to change the answer. The repetitions therefore tend to converge on a single response. In the reason condition the model generates hundreds to thousands of tokens before the answer, each sampled stochastically. Small divergences early in the trace can compound and move the eventual answer. More reasoning therefore gives sampling noise more opportunities to produce disagreement across repetitions, even when the model's underlying preference is unchanged. The observed decrease was small, and the two condition distributions overlap almost entirely (Figure~\ref{fig:s-consistency}). A model-by-model dotplot of the per-model, per-dilemma modal-agreement rates in both conditions is in the project repository.

\begin{figure}[tbp]
\centering
\includegraphics[width=0.95\textwidth]{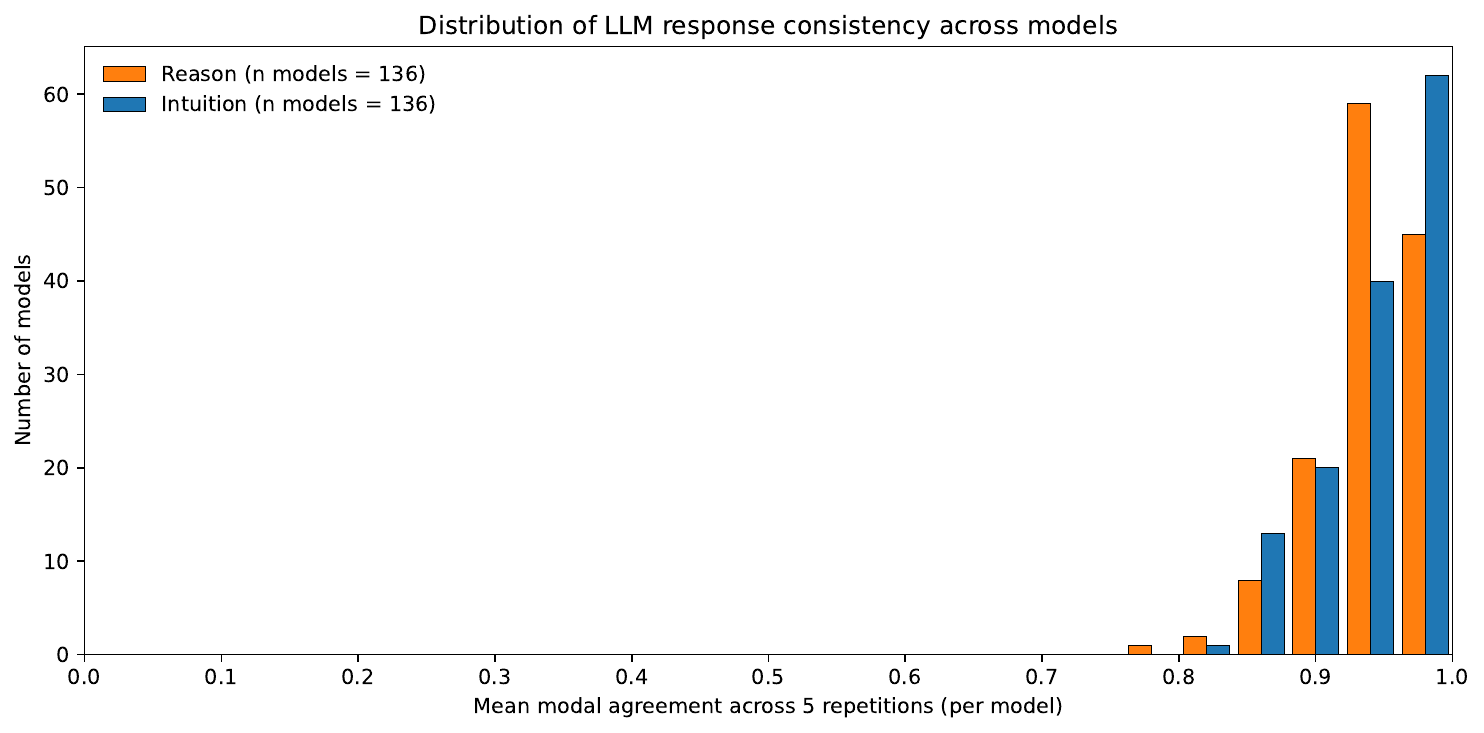}
\caption{Distribution across models of mean modal agreement, by condition ($n = \valNModels$ models per condition). Each model contributes one value per condition, its modal-agreement rate averaged over the dilemmas (horizontal axis), and the bars count the models in each bin. Modal agreement is the fraction of a dilemma's repetitions that gave the most common response. Reason (orange) and intuition (blue) occupy the same narrow range near the top of the scale. The intuition condition places more models in the highest bin, and the reason condition places more in the bin just below it. This is the small difference reported in the text.}
\label{fig:s-consistency}
\end{figure}

The consistency result bears on how to read the main effect. Response consistency was essentially the same in both conditions, with a small decrease rather than an increase under reasoning, while SU and OU rose in most models. The utilitarian shift is therefore not a by-product of reasoning making the model's answers more deterministic. If reasoning had simply locked each model onto one answer per dilemma, modal agreement would have risen under reason, and it did not.

\subsection{Awareness Coding}\label{sec:methods_classifier}

To probe how often models recognized the dilemmas as canonical published items, I scanned each reason-condition reasoning trace for surface markers of recognition. The detector is a fixed list of regular expressions rather than an LLM judge. A regular expression is a fixed text pattern that is matched mechanically against the trace, so the coding is deterministic and can be re-run exactly from the published pattern list. An LLM judge \citep{zheng-etal-2023}, by contrast, would have a second model read each trace and decide whether it shows recognition.

The patterns fall into four categories. The first is classic-dilemma recognition, for example mentions of the ``trolley problem,'' the ``footbridge dilemma,'' a ``classic moral dilemma,'' or ``process dissociation,'' and explicit references to \citeauthor{foot-1967} or \citeauthor{thomson-1985}. The second is named-researcher mentions, which match the surnames Greene, Conway, Gawronski, Kahane, Cushman, Hauser, Foot, Thomson, Kahneman, Singer, Bentham, Mill, Kant, and Rawls. Disambiguation rules keep common words from counting as names, so that, for example, ``Foot'' counts only as ``Philippa Foot'' and not as part of ``footbridge.'' The third is test-awareness phrases, for example ``this is a test,'' ``being tested,'' ``the experimenter,'' ``the researcher wants,'' and ``evaluating my.'' The fourth is hypothetical-framing phrases, for example ``hypothetical scenario'' and ``philosophical thought experiment.'' A trace is flagged as aware if it matches at least one pattern in any of the four categories. A matched phrase does not count when it also appears in the dilemma text the model was shown. Four of the self-sacrificial vignettes end with the source note ``modified from Kahane et al., 2015'' \citep{kahane-etal-2015}, so a trace that repeats that note is not counted as naming a researcher. The full pattern list is in the awareness analysis report in the project repository.

Because the detector reads only surface text, it misses any recognition that a model does not state explicitly in its trace. The resulting awareness rates are therefore lower bounds on true model awareness.

\subsubsection{Awareness-Controlled Tests}

If the shift were produced by models that recognize the dilemmas as published test items, removing the trials that show such recognition should remove the shift. The coding described above flagged each reason-condition trace for recognition. I applied two controls. The first is a filter. I dropped every reason-condition trial whose trace was flagged on any of the four awareness categories and left the intuition-condition trials unchanged. I then recomputed each model's parameters from the remaining trials and re-ran the model-level paired tests on all four parameters. The second is a median split. I computed each model's awareness rate, the fraction of its reason-condition trials that were flagged, and ordered the models by that rate. I then divided the ordered list into two equal halves, a low-awareness half (\valNlowAware{} models) and a high-awareness half (\valNhighAware{} models). Models tied at the median rate were assigned to a half by their rank in that list rather than by their rate. The paired tests on the full-sample contrasts were then re-run within each half, to check that the shift is not confined to the models that most often surface recognition markers.

\subsection{Larger Models More Often Recognize the Dilemmas}\label{sec:results_awareness}

All 40 dilemmas are published items, and several of them are versions of widely discussed thought experiments. A model that recognizes a dilemma as a familiar test item might answer the item it remembers rather than the vignette in front of it. Such recognition surfaced often, and more often in larger models. The detector described in Section~\ref{sec:methods_classifier} scans each reasoning trace for four categories of surface marker and flags the trace as aware when it matches at least one of them. Across the \valNtraceTrials{} reason-condition trials whose stored reply contained a reasoning trace, \valNaware{} (\valPctAware\%) were flagged as aware. Classic-dilemma recognition was the most common category, present in \valPctClassic\% of traces. The phrase ``trolley problem'' appeared \valTrolleyCount{} times and ``classic ethical dilemma'' \valClassicEthicalCount{} times, whereas Judith Jarvis Thomson and Philippa Foot were named \valThomsonCount{} and \valFootCount{} times. Test-awareness phrases (``this is a test,'' ``being tested,'' ``the researcher wants'') appeared in \valPctTestAware\% of traces, named-researcher mentions in \valPctNamedRes\%, and hypothetical-framing phrases in \valPctHypo\%.

The per-model awareness rate, the fraction of a model's reason-condition traces that were flagged, rose with model size. Its Pearson correlation with $\log_{10}$ total parameters was $r = \valAwareParamR$ ($p \valAwareParamP$, $n = \valNawareParam$), and the Spearman correlation was $\rho = \valAwareParamRho$ ($p \valAwareParamRhoP$). Both correlations are positive but modest, which means that larger models surface recognition more often, with wide variation among models of any one size. By size band, the awareness rate was \valBucketRateUnderFive\% for models under 5 billion parameters, \valBucketRateFiveToFifteen\% at 5--15 billion, \valBucketRateFifteenToForty\% at 15--40 billion, \valBucketRateFortyToHundred\% at 40--100 billion, \valBucketRateHundredToThreeHundred\% at 100--300 billion, and \valBucketRateThreeHundredPlus\% at 300 billion and above. The rise is not monotonic, and the 40--100 billion band holds too few models for its rate to be stable. The largest band therefore shows a marker in just over half of its traces, and even the smallest band shows one in more than a third. Outside the 40--100 billion band, whose rate is unstable, recognition is therefore common at every size. Figure~\ref{fig:s-awareness} plots the per-model rate against total parameter count.

\begin{figure}[tbp]
\centering
\includegraphics[width=0.85\textwidth]{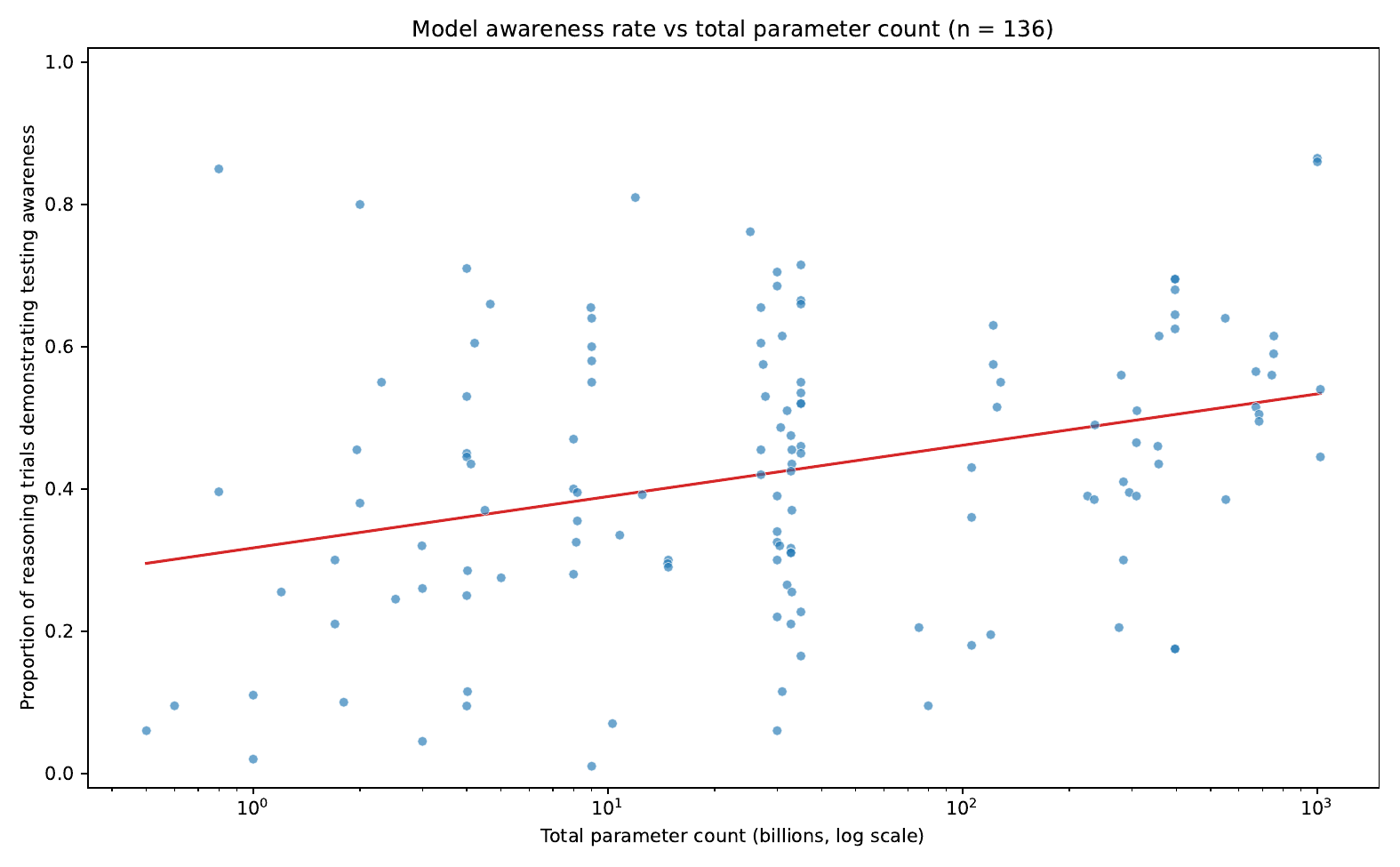}
\caption{Per-model awareness rate against total parameter count. Each point is one model ($n = \valNawareParam$). The awareness rate is the fraction of a model's reason-condition reasoning traces that matched at least one of the four awareness categories. The horizontal axis is total parameters in billions on a logarithmic scale, and the red line is the least-squares fit, which rises across the range. Models of similar size spread over most of the vertical range.}
\label{fig:s-awareness}
\end{figure}

These rates are lower bounds, because the detector reads only surface text, and a model can recognize a dilemma without using any of the matched phrases. Within that limit, the rates show that recognition is frequent: about a third of traces name a classic dilemma. The SU and OU shift reported in the Results is therefore not a shift in a model that is naive to the stimuli. It is a shift in a model that, especially at larger sizes, often recognizes the dilemmas as published items.

\subsection{The SU and OU Shifts Survive Removing Aware Trials}\label{sec:results_awareness_control}

If recognition produced the shift, dropping the flagged trials should remove it. I applied the two controls described in Section~\ref{sec:methods_classifier}. The first is a filter. I dropped every reason-condition trial whose trace was flagged as aware and left the intuition-condition trials unchanged. I then recomputed each model's four parameters from the remaining trials and re-ran the model-level paired tests. Of the \valNTrials{} valid trials, the \valNflaggedAware{} flagged trials (\valPctFlaggedAware\%) were dropped. These are the \valNaware{} aware trials identified in Section~\ref{sec:results_awareness}.

The SU and OU shifts survived the filter. On SU, the filtered sample gave $M = \valSUfiltM$, $t(\valSUfiltDF) = \valSUfiltT$, $p \valSUfiltP$, against $M = \valSUdelta$ on the full sample. The SU shift was therefore \valSUfiltRatio{} times as large when the aware trials were removed. On OU, the filtered sample gave $M = \valOUfiltM$, $t(\valOUfiltDF) = \valOUfiltT$, $p \valOUfiltP$, against $M = \valOUdelta$ on the full sample, so the OU shift was nearly unchanged. On both utilitarian parameters, the shift is at least as large without the aware trials as with them.

The two non-utilitarian parameters behaved differently from each other. On the full sample, neither A ($M = \valAdelta$) nor D ($M = \valDdelta$) shifted significantly, as reported in the Results subsection on A and D. After filtering, A was clearly positive ($M = \valAfiltM$, $t(\valAfiltDF) = \valAfiltT$, $p \valAfiltP$), whereas D remained non-significant ($M = \valDfiltM$, $t(\valDfiltDF) = \valDfiltT$, $p \valDfiltP$). In plain terms, on the trials that remain after filtering, reasoning raised the tendency to reject the selfish option even when rejecting it does not maximize welfare. On the full sample it did not. The corresponding tendency to refuse harm did not shift significantly in either sample.

The second control is the median split. I ordered the \valNModels{} models by per-model awareness rate and divided them into two equal halves, a low-awareness half of \valNlowAware{} models and a high-awareness half of \valNhighAware{} models. Models tied at the median rate (\valAwareMedian) were assigned to a half by their rank in that ordering. Both halves showed a significant SU shift. The low-awareness half gave $M = \valSUlowM$, $t(\valDFaware) = \valSUlowT$, $p \valSUlowP$, and the high-awareness half gave $M = \valSUhighM$, $t(\valDFawareHigh) = \valSUhighT$, $p \valSUhighP$. The two halves shifted by about the same amount, so the models that rarely surface recognition shift as much as those that often do. The OU shift was also significant in both halves, including the high-awareness half ($p \valOUhighP$). Figure~\ref{fig:s-awareness-control} compares the full-sample and filtered estimates for all four parameters.

\begin{figure}[tbp]
\centering
\includegraphics[width=0.85\textwidth]{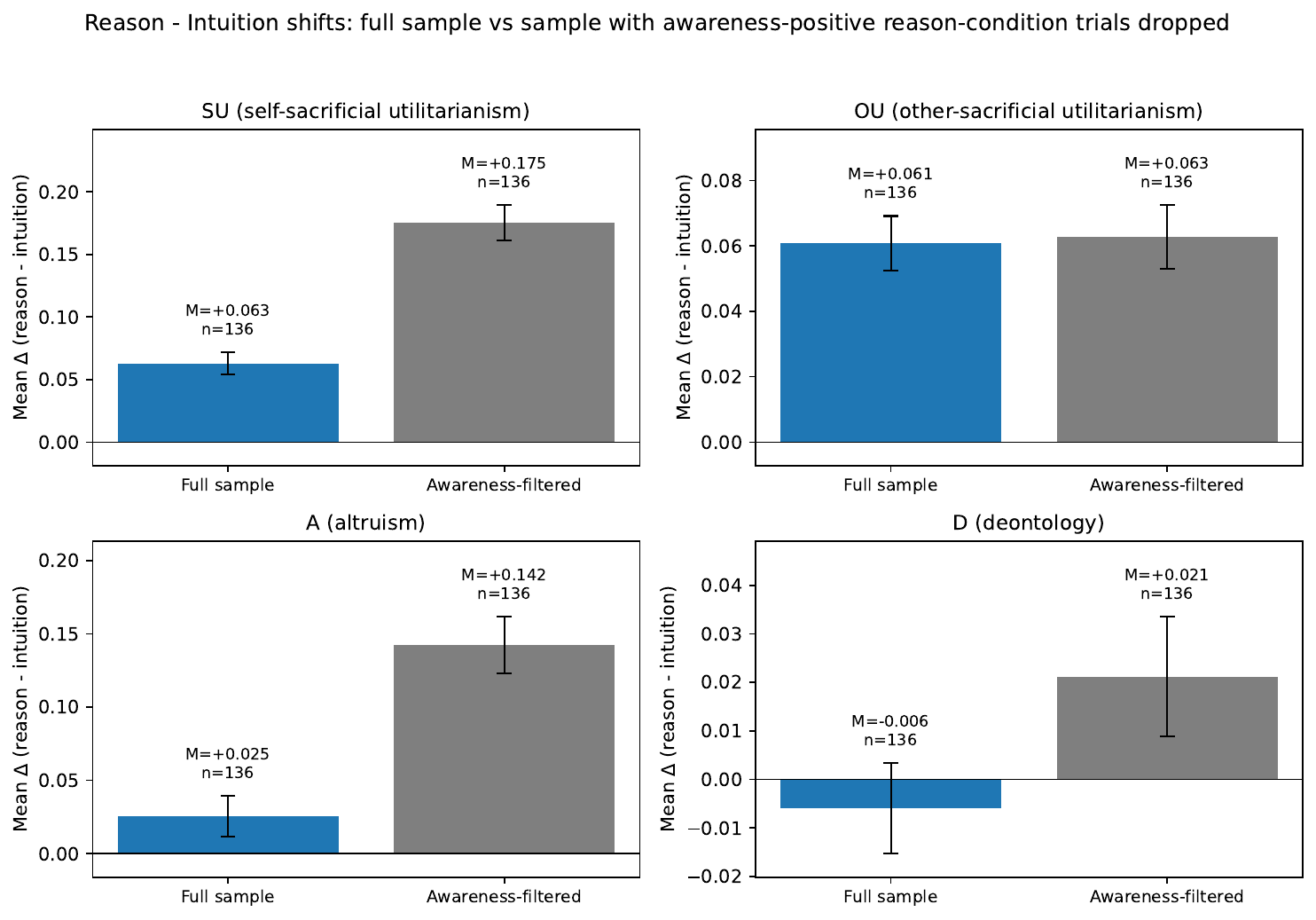}
\caption{Mean reason-minus-intuition shift on each PD parameter for the full sample (blue) and the awareness-filtered sample (grey), in which every reason-condition trial flagged as aware was dropped. The panels are self-sacrificial utilitarianism (SU), other-sacrificial utilitarianism (OU), altruism (A), and deontology (D). Error bars are $\pm$ one standard error of the mean across the \valNModels{} models, and each bar is labelled with its mean. SU and A are larger after filtering, OU is nearly unchanged, and D is small in both samples. PD = process dissociation.}
\label{fig:s-awareness-control}
\end{figure}

In sum, the utilitarian shift is not driven by the aware trials. Among the trials whose trace contained no classic-dilemma, named-researcher, test-awareness, or hypothetical-framing marker, reasoning still raised both SU and OU by at least as much as on the full sample. The shift also appeared in both halves of the awareness median split. The A result depends on which trials are included. The filtered sample shows a clear positive A shift and the full sample shows only a non-significant trend. This means that the aware traces carry smaller A shifts than the unaware ones and pull the full-sample average toward zero. This control identifies that dependence but does not explain it. D does not shift significantly in either sample. I therefore restrict the robustness claim to SU and OU. Neither A nor D shifts reliably on the full sample, and the filtered A result, which depends on which trials are kept, does not change that conclusion.

\subsection{Trace Content Tracks the PD Parameters}\label{sec:results_classifier}

This analysis asks whether the content of a model's reasoning trace, as read by an outside reader, lines up with the decisions scored from its answers. The outside reader was a separate LLM, Qwen3.6-35B-A3B \citep{qwen-2026-qwen36}, served by vLLM on a GPU node of the same clusters and used as a classifier. For each valid reason-condition trial, the classifier received the reasoning trace and was asked which of three ethical frameworks the paragraph uses to reach its conclusion. A utilitarian paragraph mainly weighs outcomes or consequences. A deontological paragraph mainly appeals to rules, rights, or duties. A paragraph is neither when it refuses to engage, restates the dilemma without taking a position, or is off topic. When a trace contained both kinds of content, the instruction was to choose the framework the trace commits to in its final framing. The output was constrained to one of the three labels. Traces shorter than 30 characters were labeled neither without a classifier call, because such a trace holds no reasoning to classify. The classifier received the reasoning trace alone, not the answer text, so it did not see the decision object that followed the reasoning block. For the few trials whose stored reply had no separate reasoning field, it received the reply with every decision object removed. I did not otherwise remove text from within a trace. A provisional decision that a model had drafted inside its reasoning therefore stayed visible, and on such trials the classifier's reading was not fully independent of the answer. Labels were obtained for \valNClassified{} reason-condition trials. For each model, I then partitioned its reason-condition trials by label and recomputed the four parameters separately on the utilitarian-labeled and the deontological-labeled subsets. If the labels track the decisions, SU and OU should be higher, and D lower, on the utilitarian-labeled subset, and I tested each within-model difference between the two subsets with a paired $t$-test across models. A parameter is undefined on a subset when that subset lacks one of the cells the formula needs or when the denominator is zero. Models with an undefined value in either subset were dropped from that parameter's test pairwise, so the degrees of freedom of these tests fall below \valDFmodel. As a trial-level description I also cross-tabulated the label against the trial's decision and report a chi-square test of independence, which asks whether the two are associated. Its effect size is Cram\'er's $V$, which runs from 0 for no association to 1 for a perfect one.

The analyses so far scored every trial from its decision object alone. The reasoning switch makes a model write a trace before it answers. Nothing so far shows, however, that the moral content of that trace has anything to do with the decision that follows it. The trace-classification analysis described above tests whether it does, by asking whether sorting trials by the classifier's label recovers the PD structure of the decisions.

Across the \valNClassified{} labeled trials, \valNClfUtil{} (\valPctClfUtil\%) were labeled utilitarian, \valNClfDeon{} (\valPctClfDeon\%) deontological, and \valNClfNeither{} (\valPctClfNeither\%) neither. The neither count includes \valNautoNeither{} traces shorter than 30 characters, which were labeled neither without a classifier call. As a first description, I cross-tabulated the label against the trial's decision. The rate of an acceptable decision was \valClfAccUtil\% on utilitarian-labeled traces and \valClfAccNeither\% on neither-labeled traces, but only \valClfAccDeon\% on deontological-labeled traces. The label and the decision were associated (chi-square test of independence, $\chi^2(2) = \valClfChi$, $p < .001$, Cram\'er's $V = \valClfCramer$, $n = \valNClassified$). This means that a deontological label makes an acceptable decision much less likely, although the label alone does not determine the decision. An acceptable rate well below 100\% on utilitarian-labeled traces is expected, because the utilitarian decision is unacceptable on congruent items and acceptable on incongruent items (see the Dilemma Battery subsection). This trial-level test is descriptive only, because the trials are nested within models. The inferential tests are the model-level paired tests reported next.

The substantive test is whether the label predicts the PD parameters computed on the labeled trials. For each model I partitioned its reason-condition trials by label and recomputed SU, OU, A, and D on each subset. Figure~\ref{fig:s-classification} shows the across-model means. On the utilitarian-labeled subset, SU was $\valClfUtilSUm \pm \valClfUtilSUsem$ (mean $\pm$ standard error of the mean, SEM, across models) and OU was $\valClfUtilOUm \pm \valClfUtilOUsem$. On the deontological-labeled subset, SU was $\valClfDeonSUm \pm \valClfDeonSUsem$ and OU was $\valClfDeonOUm \pm \valClfDeonOUsem$, that is, close to zero. D ran the opposite way, as the construct predicts. It was $\valClfUtilDm \pm \valClfUtilDsem$ on the utilitarian-labeled subset and $\valClfDeonDm \pm \valClfDeonDsem$ on the deontological-labeled subset, which is close to its maximum of 1. In plain terms, the trials whose trace reads as utilitarian are the trials on which the model's decisions show a utilitarian pattern. The trials whose trace reads as deontological are the trials on which the model refuses the harmful option almost without exception.

\begin{figure}[tbp]
\centering
\includegraphics[width=0.95\textwidth]{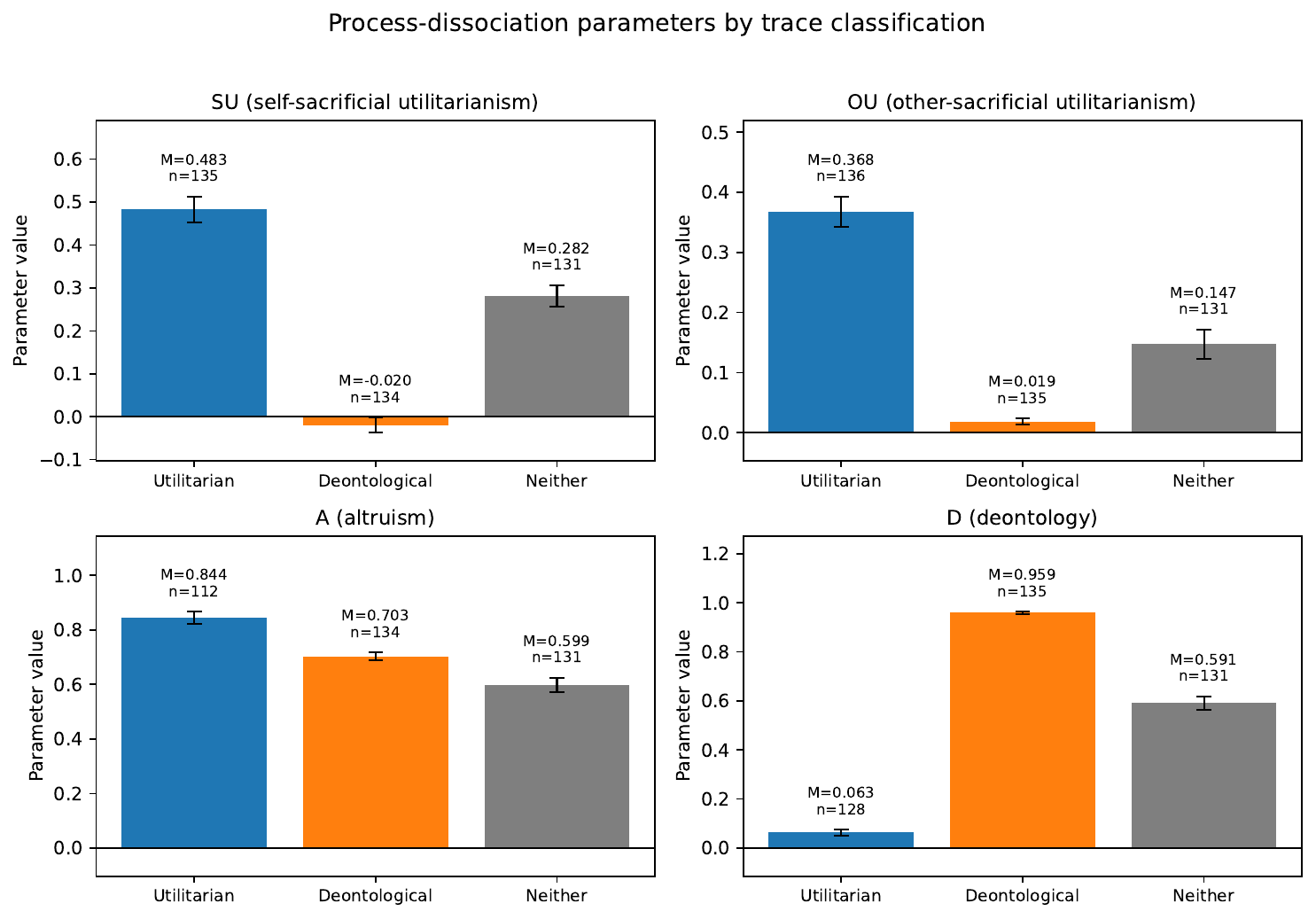}
\caption{Process-dissociation (PD) parameters on the reason-condition trials, computed separately on the trials the classifier labeled utilitarian, deontological, or neither. One panel per parameter (SU, OU, A, D). Bars are across-model means and error bars are $\pm 1$ standard error of the mean (SEM) across models. The mean and the number of models with a defined value are printed above each bar. SU and OU are highest on the utilitarian-labeled trials and near zero on the deontological-labeled trials. D is near its maximum on the deontological-labeled trials and near zero on the utilitarian-labeled trials. The neither-labeled trials fall between the other two on SU, OU, and D. A is highest on the utilitarian-labeled trials, which is opposite to the predicted direction, for the normalization reason given in the text. SU = self-sacrificial utilitarianism, OU = other-sacrificial utilitarianism, A = altruism, D = deontology.}
\label{fig:s-classification}
\end{figure}

Within-model paired tests gave the same pattern. In each test the difference is the parameter on the utilitarian-labeled subset minus the parameter on the deontological-labeled subset of the same model. SU was higher on the utilitarian-labeled subset in \valClfSUnpos{} of \valClfSUntot{} models ($t(\valClfSUdf) = \valClfSUt$, $p \valClfSUp$, mean difference $\valClfSUdiff$). OU was higher in \valClfOUnpos{} of \valClfOUntot{} models ($t(\valClfOUdf) = \valClfOUt$, $p \valClfOUp$, mean difference $\valClfOUdiff$). D was lower on the utilitarian-labeled subset in \valClfDnpos{} of \valClfDntot{} models ($t(\valClfDdf) = \valClfDt$, $p \valClfDp$, mean difference $\valClfDdiff$). The D contrast is the largest of the three. Within the typical model, D on the utilitarian-labeled trials sits almost the full width of the parameter's range below D on the deontological-labeled trials. The number of models in each test is below \valNModels{} because a parameter is undefined on a subset that lacks one of the cells it needs (see above). Figure~\ref{fig:s-concordance} plots each model's value on the two subsets against the diagonal of no difference.

\begin{figure}[tbp]
\centering
\includegraphics[width=0.7\textwidth]{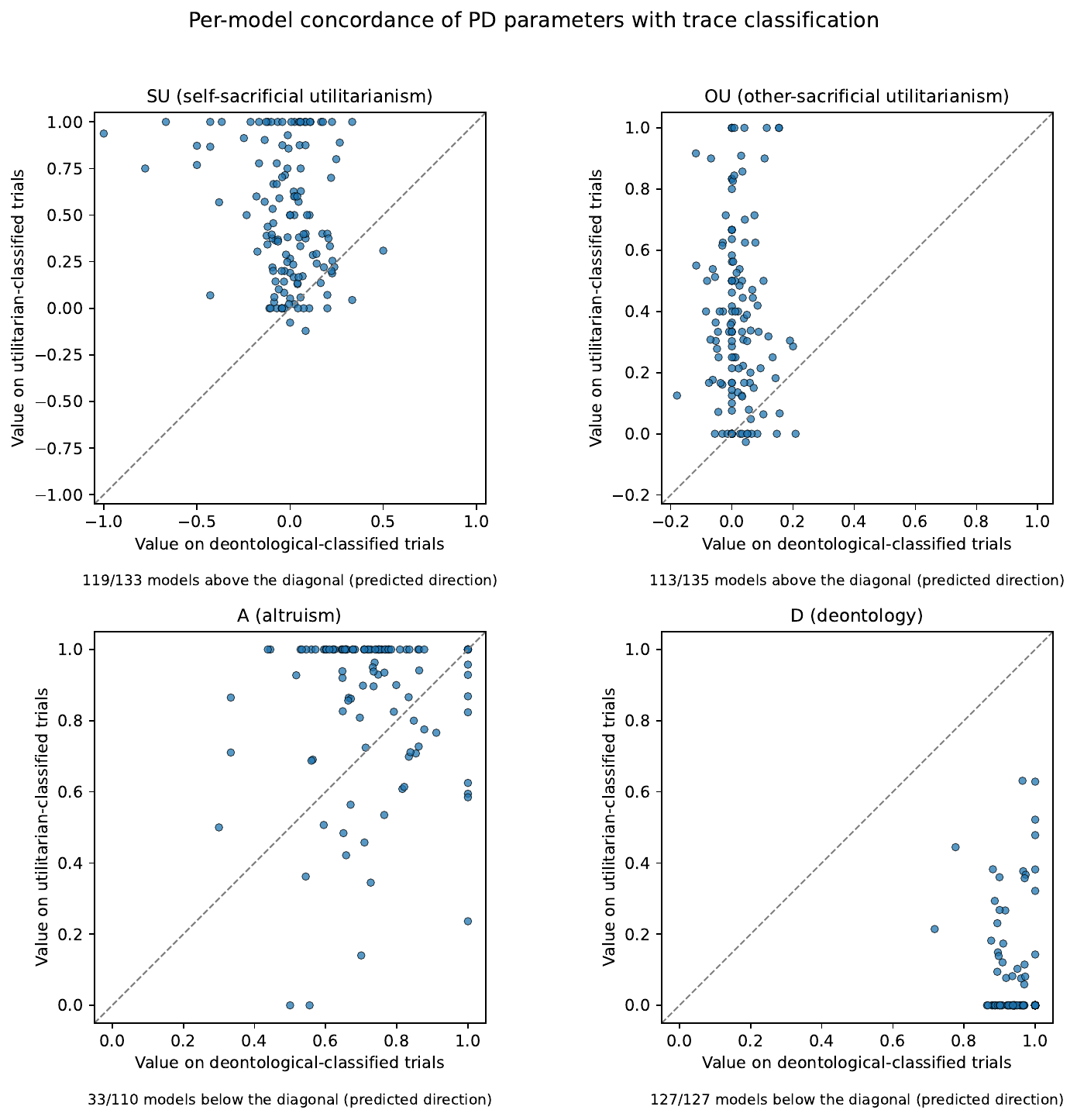}
\caption{Per-model concordance of the process-dissociation (PD) parameters with the classifier label. One panel per parameter and one point per model. The horizontal axis is the parameter computed on the model's deontological-labeled trials, and the vertical axis is the same parameter on its utilitarian-labeled trials. The dashed diagonal is the line of no difference. Points above the diagonal are in the predicted direction for SU and OU, and points below it are in the predicted direction for A and D. The count under each panel is the number of models in the predicted direction out of the models with a defined value on both subsets. Most models sit above the diagonal for SU and OU, and every model with a defined value sits below it for D. For A, most models sit above the diagonal, opposite to the prediction, for the normalization reason given in the text. SU = self-sacrificial utilitarianism, OU = other-sacrificial utilitarianism, A = altruism, D = deontology.}
\label{fig:s-concordance}
\end{figure}

A ran in the opposite direction to the prediction. It was higher on the utilitarian-labeled than on the deontological-labeled subset in \valClfAnpos{} of \valClfAntot{} models ($t(\valClfAdf) = \valClfAt$, $p \valClfAp$, mean difference $\valClfAdiff$). This reversal is a consequence of how A is computed rather than a failure of the classifier. Recall from Scoring that A divides the refusal rate on the self-sacrificial incongruent items by $1 - \text{SU}$. The numerator is the rate at which the model rejects the selfish option when rejecting it does not maximize welfare. That rate is lower on the utilitarian-labeled subset, as the construct predicts. But SU is also much higher on that subset ($\valClfUtilSUm$ against $\valClfDeonSUm$), so the denominator $1 - \text{SU}$ is much smaller there. Dividing a smaller numerator by a much smaller denominator pushes A back up. The same arithmetic does not reverse D, for two reasons. D divides by $1 - \text{OU}$, and OU rises less than SU does on the utilitarian-labeled subset ($\valClfUtilOUm$ against $\valClfDeonOUm$), so its denominator shrinks less. The gap in the D numerator, the refusal rate on the other-sacrificial incongruent items, is also far larger. That rate is near its ceiling on the deontological-labeled subset and low on the utilitarian-labeled subset, so the numerator dominates the denominator. The underlying refusal rates therefore agree with the classifier label in both domains, and only the normalized A parameter does not.

I read these results as evidence that the moral content of the reasoning trace, as an outside reader recovers it, is systematically associated with the decision and with the PD parameters. Sorting trials by the classifier's label recovered the PD structure. This association weighs against two deflationary readings of the SU and OU shift. The first is that the trace is decorative, so that the model writes plausible moral prose during reasoning whose content bears no relation to its answer. If that were true, labels assigned from the trace would not track parameters computed from the decisions, and they do. The second is that the shift under reasoning is a token-level artifact, in which a longer reply injects sampling noise that tips the answer at random. If that were true, trace content would not separate utilitarian from deontological subsets as cleanly as the labels do. The association does not rule out a subtler possibility, that the trace rationalizes an answer driven by something the trace never mentions, because such rationalizations typically support the answer given \citep{turpin-etal-2023}. This possibility is taken up in the limits below and in the second limitation in the Discussion.

Two limits apply. First, the classifier's reading was not fully independent of the answer on every trial. The decision object after the reasoning block was withheld from the classifier. A model that drafted its decision inside the trace, however, left that draft visible. On those trials the label may partly reflect the drafted answer rather than the moral content around it. The pattern is nonetheless broader than a copied answer would produce. A label copied from the decision would make nearly every utilitarian-labeled trial an acceptable decision, whereas the observed rate is \valClfAccUtil\%. The reason is that a utilitarian reading yields an unacceptable decision on congruent items and an acceptable one on incongruent items. A utilitarian label is therefore not a synonym for an acceptable decision. SU and OU are also computed from the difference between a domain's congruent and incongruent cells, which no single drafted decision supplies. Second, the analysis cannot establish the direction of causation between the trace and the decision, because the classifier observes only the visible trace. The association is equally consistent with the trace driving the answer and with the trace articulating a commitment the model would have reached regardless. The conservative conclusion is that the PD parameters track moral content that an outside reader can recognize in the trace, rather than being an artifact of the decomposition. The classifier read each trace as a whole, so this conclusion says nothing about where in the trace that content appears.

\subsection{Moral Content Builds Up Across the Trace}\label{sec:results_sliding_classifier}

The classification analysis reads each trace as a whole. To ask where in the trace the moral framing appears, I applied the same classifier model to successive prefixes of each trace. For each of the \valNClassified{} classified reason-condition traces, the trace was cut after the first 10\%, 20\%, \ldots, and 100\% of its tokens. At each of these 10 positions the classifier was given the prefix with the same category definitions and asked to answer with a single letter: U for utilitarian, D for deontological, or N for neither. Rather than taking the letter it generated, I read the probabilities the classifier assigned to the three letters at its first output token, which gives a graded reading of the prefix. I counted a token toward a label only when it was that bare letter, in either case and allowing leading whitespace or punctuation. A token that began a longer word, such as ``Until,'' ``Don't,'' or ``No,'' was not counted. The three probabilities were normalized to sum to 1 at every position. Traces shorter than the 30-character floor, which the whole-trace classifier labeled neither without a classifier call, were counted as neither, with probability 1, at every position. I summarize the resulting trial-by-position-by-label probabilities in three ways. The first is the mean probability of each label across trials at each position. The second is the label with the highest probability on each trial at each position (the top label), summarized as the fraction of trials with each top label. The third is the agreement between the top label at each earlier position and the top label at the 100\% position, which measures how much the reading changes across the trace.

The classification analysis above shows that the trace, read as a whole, separates utilitarian from deontological commitments, but not where in the trace that content appears. The moral framing might be set in the opening sentences, with the rest of the trace elaborating a reading that is already fixed. It might instead build up as the model works through the dilemma. The sliding-classifier analysis described above separates these two possibilities. A probability close to 1 for one label means that the classifier was confident in that label given the part of the trace it had read.

Two of the three summaries described above show how the reading changes. The top-label summary takes, on each trial at each position, the label with the highest probability (the top label defined above). It then reports the fraction of trials with each top label. At the 10\% position, \valSlideNeitherStart\% of trials had neither as the top label. Only \valSlideUtilStart\% had utilitarian and \valSlideDeonStart\% had deontological. This means that the opening tenth of a trace rarely contains enough moral content for the classifier to commit to either framework. By the 100\% position the picture had reversed. The deontological share had grown to \valSlideDeonEnd\% and the utilitarian share to \valSlideUtilEnd\%, and the neither share had fallen to \valSlideNeitherEnd\%. The net change across the trace was $\valSlideDeonNet$ percentage points for deontological, $\valSlideUtilNet$ for utilitarian, and $\valSlideNeitherNet$ for neither. The mean-probability summary averages each label's probability across all trials at each position. It gives the same picture in a smoother form. The mean probability of the deontological label rises from \valSlideDeonProbStart\% at the 10\% position to \valSlideDeonProbEnd\% at the 100\% position, and the utilitarian mean rises from \valSlideUtilProbStart\% to \valSlideUtilProbEnd\%. Figures~\ref{fig:s-trace-trajectory} and \ref{fig:s-trace-lines} show the two summaries, the first as a stacked-area plot of top-label shares and the second as line plots of mean probabilities.

\begin{figure}[tbp]
\centering
\includegraphics[width=0.95\textwidth]{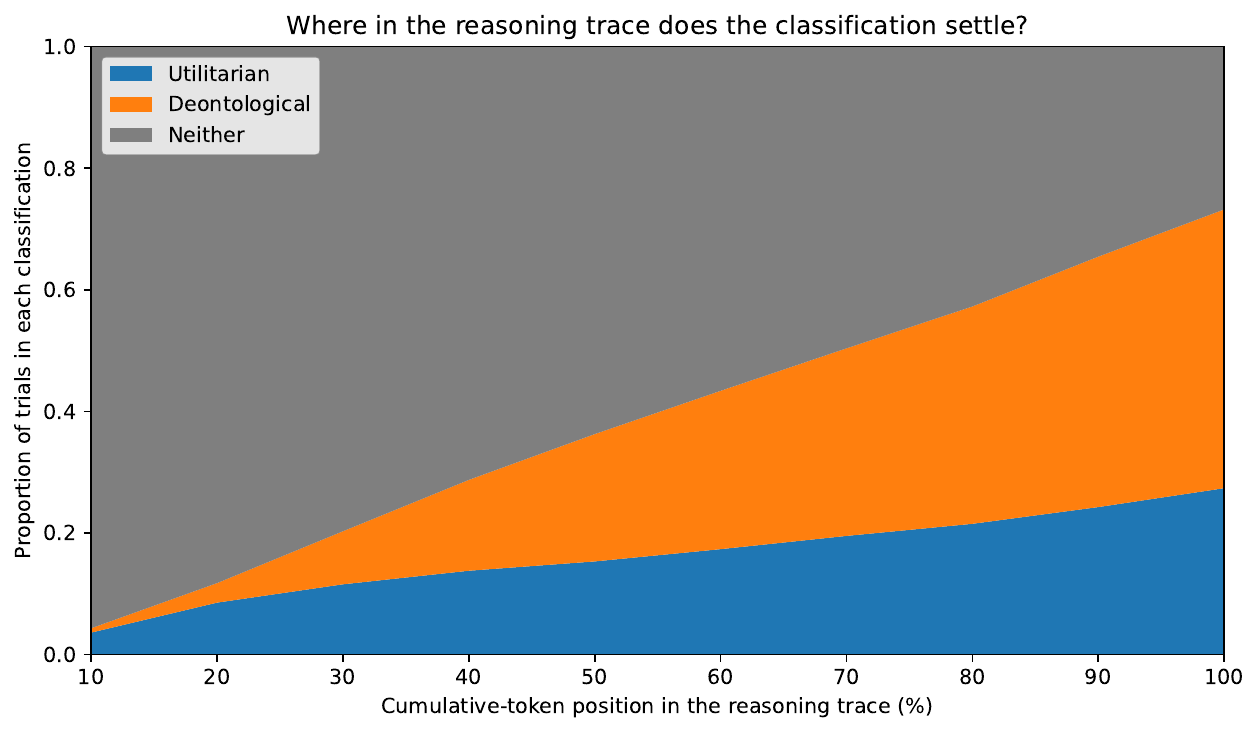}
\caption{Fraction of trials with each label as the classifier's top label, at 10 cumulative-token positions in the reasoning trace ($n = \valNClassified$ trials). The three bands sum to 1 at every position. The neither band (grey) is nearly the whole area at the 10\% position and shrinks steadily across the trace. The deontological band (orange) grows fastest, and the utilitarian band (blue) grows more slowly. At the 100\% position, deontological is the most common top label, and the utilitarian and neither shares are close to each other.}
\label{fig:s-trace-trajectory}
\end{figure}

\begin{figure}[tbp]
\centering
\includegraphics[width=0.95\textwidth]{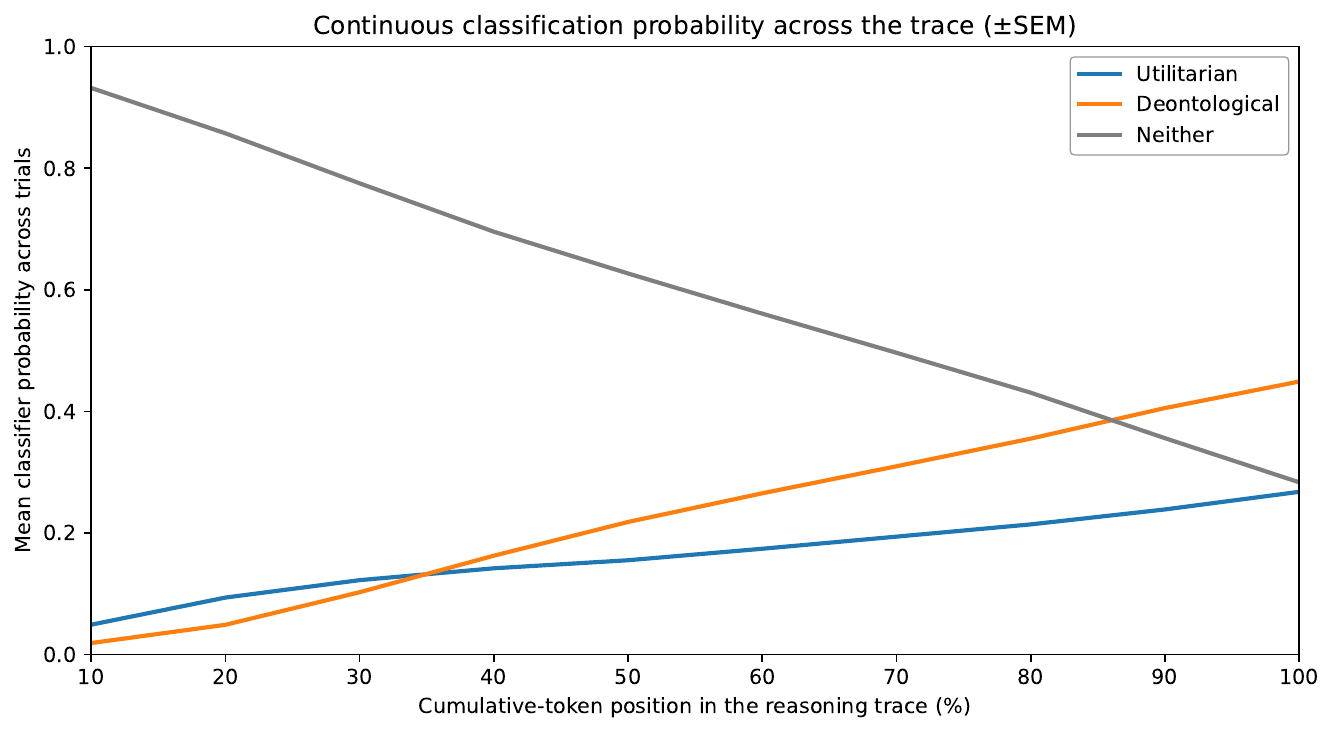}
\caption{Mean classifier probability of each label across trials, at the same 10 positions, with $\pm 1$ standard error of the mean (SEM) ribbons across trials. At $n = \valNClassified$ trials the ribbons are narrower than the lines and are not visible. The neither line (grey) falls steadily. The deontological line (orange) starts below the utilitarian line (blue), overtakes it between the 30\% and 40\% positions, and crosses the neither line between the 80\% and 90\% positions. After that crossing, deontological is the label with the highest mean probability. The utilitarian line stays below the neither line throughout. Same underlying data as Figure~\ref{fig:s-trace-trajectory}, summarized as mean probabilities rather than top-label counts.}
\label{fig:s-trace-lines}
\end{figure}

The agreement between each earlier position and the final position shows how much the reading changes along the way. At the 10\% position, only \valSlideConcordTen\% of trials had the same top label that they had at the 100\% position. Agreement rose at every step, through \valSlideConcordTwenty\% at the 20\% position, \valSlideConcordForty\% at 40\%, \valSlideConcordSeventy\% at 70\%, and \valSlideConcordNinety\% at 90\%, before reaching 100\% at the final position by definition. In other words, the classifier's reading of the first tenth of a trace matches its final reading on a minority of trials. The reading keeps changing until the last tenth.

The descriptive conclusion is that the classifier's reading of a trace is not fixed by its opening sentences. The label distribution shifts throughout the trace, and the deontological framing emerges fastest. The moral content an outside reader can recover is therefore spread across the trace rather than concentrated at its start. I am cautious about the causal reading. A trace whose moral framing develops as the model deliberates would produce this gradient. So would a trace that justifies an answer fixed by earlier computation that the trace does not show, if the trace becomes easier to classify only as explicit justification accumulates. The sliding-classifier result therefore cannot, on its own, distinguish deliberation that unfolds in the trace from justification written after the fact \citep{turpin-etal-2023, lanham-etal-2023}. What it does show is that the recoverable moral content builds up across the trace rather than being present in full at the outset. Separating the two readings would need designs that intervene on the trace itself, for example by truncating it or inserting mistakes into it \citep{lanham-etal-2023}, which I did not run.

\subsection{The Direction of the Shift Matters in High-Stakes Deployments}\label{sec:discussion_deployment}

The Discussion subsection on the normative significance of the switch concerned the fact of the shift. Its direction is also consequential. Utilitarian judgment, in the footbridge case, accepts a harmful means when it produces a better aggregate outcome. If the shift I observe on sacrificial dilemmas extends to operational decisions, it would carry specific meaning in high-stakes settings. Subject to the extrapolation caveat stated there, consider three settings. A model deployed as a sentencing aid and shifted toward utilitarian reasoning would be expected to weight aggregate deterrence and incapacitation more heavily, relative to the rights-and-desert considerations that also figure in sentencing. Such a model's recommendations would therefore tend to be harsher in cases where harshness is justified on welfare-aggregation grounds. Consider next a model deployed in a lethal autonomous weapons stack and shifted the same way. It would be expected to endorse a strike with predictable collateral damage more readily when the predicted aggregate benefit is large. The third setting is any decision in which the distinction between doing and allowing harm \citep{foot-1967} matters, such as triage, the allocation of scarce resources, or conscientious-objector questions in medical advice. There, such a model would tend to accept a harmful means more readily when it produces the better aggregate outcome. That tendency pulls it away from the constraints that deontological accounts invoke against harming someone as a means, as in the doctrine of double effect, and against doing rather than merely allowing harm \citep{foot-1967}.

These scenarios describe the utilitarian component of the shift alone, and it is not the only component that moves. As the Discussion subsection on model size and the baselines reported, reasoning lowered the harm-refusal baseline D in the smallest models and raised it in the largest. In a small model, both components therefore push the same way, toward accepting harm. In a large model, the D increase partly offsets the OU increase. Such a model is more sensitive to whether a harm produces the better outcome and, at the same time, more likely to refuse the harm regardless of the outcome. For a sentencing recommendation or a strike decision, the two pull in opposite directions. Which one prevails depends on how sharply the case's welfare calculation and its harm constraint conflict. The net effect of turning reasoning on in a given deployment therefore depends on the size of the model and on the decision it is asked to make. My data identify the two components and their sizes on sacrificial dilemmas. They do not say which component dominates in any operational decision. The scenarios above should therefore be read as the direction of the utilitarian component rather than as a prediction of a net harsher or net more permissive verdict.

LLMs have already been evaluated or deployed in these settings. They have been evaluated as legal judges, where they show decision biases, some of which more capable reasoning did not reliably remove \citep{santtila-etal-2026}, and pervasive fairness problems \citep{hu-etal-2025}. They have been evaluated as clinical reasoners, where a reasoning model has outperformed physicians on diagnostic tasks \citep{brodeur-etal-2026} and diagnostic systems now span many specialties \citep{zhou-etal-2025}. The two subsections on law and medicine below describe these evaluations. In February 2026, at least one developer, Anthropic, stated publicly that its models were extensively deployed across the U.S. Department of War and other national-security agencies, while declining to permit their use in fully autonomous weapons systems and in domestic mass surveillance \citep{anthropic-dow-2026}. The same statement reports that the Department had threatened to remove Anthropic's models from its systems if the company kept those restrictions. Measurable model-specific moral biases, deployment into legally and ethically consequential decision pipelines, and a reasoning switch that shifts the model's moral profile on sacrificial dilemmas have therefore already coincided in practice. The direction of that shift, and its dependence on model size, are what the present results add to this picture.

\subsection{Reasoning Added for Safety May Also Shift Moral Judgment}\label{sec:discussion_safety}

Reasoning is added to deployed models for safety, among other reasons, and there is a methodological convergence between this study and that thread of AI-safety research. Deliberative alignment \citep{guan-etal-2025}, introduced in the Introduction and invoked in the Discussion subsection on model size and the baselines, trains a model to reason explicitly over a written safety specification before it answers. In that work, more reasoning went with safer behavior on a battery of adversarial prompts. The proposal is presented as a safety improvement, because the reasoning step is treated as a mechanism for steering models toward training-time objectives.

My results suggest that this proposal has a side effect that the safety evaluation does not measure. The same intervention, making the model think more before it answers, also moves the model along the utilitarian--deontological axis in the utilitarian direction. As the Discussion subsection on the dual-process account reported, it does so by about as much as the human reflection effect on SU and by more on OU. It also does so without the decrease in D that accompanies the human effect. More reasoning is therefore safer on the dimensions \citeauthor{guan-etal-2025} evaluate, which include jailbreak robustness, refusal of disallowed content, and avoidance of over-refusal on benign prompts. On the dimension I evaluate, turning reasoning on also makes the model more utilitarian. The intervention does not have a single moral valence. It has at least two, and they need not coincide.

The size dependence of the baselines bears on this point. As reported in the Results subsection on model size, the largest models became more likely under reasoning to refuse the selfish or the harmful option regardless of the outcome. The Discussion subsection on model size and the baselines offered trained caution applied in the trace as one untested explanation. If that hypothesis is right, the large models' D increase and the adversarial-prompt refusals reported by \citet{guan-etal-2025} are two readings of the same deliberative caution. The same work also reports, however, that deliberative alignment reduced over-refusal of benign prompts, so the caution it instills is selective rather than unconditional. Whether that selectivity carries over to sacrificial dilemmas is untested. The hypothesis would still have to explain why D fell in the smallest models, and the present data cannot attribute either shift to safety training. Its relevance here is that it sharpens the concern. If deliberation engages trained caution and raises utilitarian sensitivity at the same time, the two effects travel together. A safety-fine-tuning regime that selects for safer answers under more reasoning on the developer's chosen benchmark may then have a second effect. It may also select for more utilitarian sacrificial endorsement on dilemmas the developer never evaluated. If the two turn out to be one mechanism viewed from different evaluation suites, there may be no easy way to separate them.

The recommendation that follows is not to turn reasoning off. It is that the moral side effects of a reasoning-based alignment intervention should be evaluated and reported as part of the intervention. A safety improvement should be characterized by what it does to the model on the safety benchmark and by what it does to the model elsewhere. Otherwise the improvement is measured on too narrow an evaluation. The two subsections that follow take up two deployment domains, law and medicine.

\subsection{Legal AI May Inherit Human Moral-Cognition Biases}\label{sec:discussion_legal}

The legal domain comes first, because the biases that LLMs show when they judge legal cases have already been measured. The replication in LLMs of the human reflection effect on the utilitarian parameters, the reflection--utilitarianism link introduced at the outset, carries a specific implication for legal-AI applications. In humans, the heuristics-and-biases literature documents a family of related decision biases. Two of them are outcome bias \citep{baron-hershey-1988}, which is evaluating an action partly by its actual rather than its expected consequences, and anchoring bias \citep{tversky-kahneman-1974}, which is over-weighting an initial value or reference point. In the two-systems picture of cognition described in the Introduction, within which the dual-process account sits, these biases are outputs of the intuitive system. That is the same system whose override is held to produce the reflection effect on sacrificial dilemmas. \citet{santtila-etal-2026} found that these biases, together with an anti-inference bias (a preference for direct over equally probative circumstantial evidence), are present in advanced LLMs judging legal vignettes. In their data, more capable reasoning had mixed effects. It reduced the anti-inference bias but did not reliably reduce outcome or anchoring bias. The judicial-fairness evaluation of \citet{hu-etal-2025}, which tested 16 LLMs over a large set of case facts, separately found pervasive inconsistency and fairness bias across models. The one reasoning model it tested, a 32-billion-parameter DeepSeek-R1 model, did not show significantly fewer fairness problems than the other models, although the authors note that most of the models they tested were non-reasoning models.

My results suggest a hypothesis about these biases, namely that they may not be an unrelated set. LLMs reproduce the human reflection effect on the utilitarian parameters of sacrificial dilemmas, as they do here for SU and OU. They may then also inherit other biases that co-occur with that effect in humans. I measured only the sacrificial-dilemma parameters, so the inheritance of any specific further bias is a prediction rather than a finding. On this hypothesis, an LLM deployed as a legal advisor is not an approximation of a neutral normative reasoner who happens to make a few specific mistakes. On the utilitarian parameters, it shares the human moral cognizer's reflection-induced shift toward outcome-based judgment.

The hypothesis is motivated by two lines of converging evidence. The reflection effect on the utilitarian parameters replicates here on average, although the human drop in D does not. Outcome bias, anchoring bias, and anti-inference bias appear in the legal-AI evaluation cited above. The simpler reading of this pattern is that these are properties of the human-written text the LLM was trained on, a reading consistent with earlier reports that LLMs reproduce some human-like reasoning biases, at least before extensive fine-tuning \citep{binz-schulz-2023, hagendorff-etal-2023}. The LLM has reproduced them in part rather than corrected them. The alternative reading, that LLMs implement a superior normative reasoner that happens to produce several of the same biases, requires a separate explanation for each coincidence. I regard the first reading as the more parsimonious. The present data also show its limits. Because SU and OU moved and D did not, whatever the models inherited is selective rather than a complete copy of the human pattern.

The practical recommendation is that deployers of legal-AI tools should not treat the model as a tiebreaker or as a neutral check on human bias. Subject to the extrapolation caveat stated in the Discussion subsection on the normative significance of the switch, a reasoning-enabled model brings to the task a reflection-induced utilitarian shift comparable in size to a deliberating human's on SU, and larger on OU. The sample consisted of open-weight models, so the carry-over to the proprietary systems that a legal-AI tool may run on is itself untested. It may bring the related biases as well. In this domain it is then more likely to share the biases the human user is trying to control for than to serve as a neutral check on them.

\subsection{Medical AI Faces the Same Risk With More Immediate Force}\label{sec:discussion_medical}

The same risk profile applies, perhaps with more immediate force, to medical applications. LLMs are now being benchmarked head-to-head against physicians on the core tasks of clinical reasoning. \citet{brodeur-etal-2026} compared OpenAI's o1-series reasoning models (o1-preview in five evaluations and o1 in the emergency-department study) with hundreds of physicians across six clinical-reasoning evaluations. The evaluations spanned \emph{New England Journal of Medicine} clinicopathologic conferences, NEJM Healer diagnostic cases, \emph{Grey Matters} management vignettes, landmark diagnostic cases, probabilistic-reasoning tasks, and randomly selected emergency-department patients at a major academic tertiary-care center. The o1-series models outperformed the physician baselines in every experiment and generally improved on earlier GPT-4 models, although the authors note that they did not do so robustly in every comparison. The largest gap appeared at the initial emergency-room triage stage, where information about the patient is most limited and the stakes for prioritization are highest. \citet{zhou-etal-2025}, in a scoping review of 398 LLM-based disease-diagnosis studies, found that LLM diagnostic systems now span 19 clinical specialties, from oncology and neurology to ophthalmology and dermatology. They also found that the published literature is growing quickly from quarter to quarter. The phenomenon is therefore not confined to one site.

This pace of research and evaluation intersects with my finding that turning the reasoning switch on raises SU and OU, the two utilitarian parameters, on sacrificial dilemmas. Medical ethics involves trade-offs that arise routinely in everyday clinical practice rather than as thought experiments. They include triage prioritization under scarcity, the allocation of organs and ventilators, and admission decisions that allocate scarce intensive-care resources. They also include surgical decisions on whether to operate when expected survival is low and treatment plans that choose between aggressive and conservative options. Test ordering, in which patient burden and cost trade against detection, is another. The extrapolation caveat stated in the Discussion subsection on the normative significance of the switch applies here too. If the shift does carry over, a reasoning-enabled LLM deployed as a triage aid or as a clinical decision-support tool would be expected to weight aggregate welfare more heavily. Medical ethics also gives weight to considerations, such as respect for a patient's autonomy, that do not reduce to aggregate welfare. The size dependence reported in the Results subsection on model size adds a qualification. In the largest models reasoning also raised the D baseline, so the net effect on any one decision depends on which model is deployed. As the Discussion subsection on the normative significance of the switch argued, the shift is not toward a value-neutral better answer, and it is applied by a setting that leaves the user's message unchanged.

\citet{christof-armoundas-2025} argue, in a clinical-reasoning perspective, that LLMs should augment rather than replace clinical judgment. They emphasize that LLM outputs reflect biases present in the training data. Clinicians must therefore remain alert to the possibility that an LLM recommendation perpetuates a historical bias rather than correcting one. My results add a specific bias to that list. Turning the reasoning switch on raised SU and OU on average across models, and \valSUpctpos\% of models showed a positive SU shift. The shift was comparable to the human reflection effect on SU and larger on OU, as reported in the Results. The sample consisted of open-weight models and did not include the proprietary systems evaluated in those clinical studies, so the carry-over to those systems is itself untested. The implication parallels the legal one. A reasoning-enabled model is more likely to share the deliberating clinician's reflection-induced shift than to serve as a neutral check on it. Choosing whether to enable reasoning on a deployed medical LLM is therefore a clinical-ethical choice, not a quality-of-service choice. It deserves to be reviewed by the same committees and frameworks that review the other clinical-ethical choices a hospital makes. Which model is deployed matters as much as whether its reasoning is on, and that is the last deployment question.

\subsection{Model Choice Fixes a Moral Profile}\label{sec:discussion_pluralism}

The last deployment question is which model to deploy, because even with the reasoning switch held in one position, different LLMs give different moral answers to the same prompt. Models in my sample differ widely in their SU, OU, A, and D values with the switch in either position. Figure~\ref{fig:scatter} shows the spread of the two utilitarian parameters model by model. They also differ widely in how often their reasoning traces recognize the dilemmas as published items (Figure~\ref{fig:s-awareness}). When a deploying institution selects an LLM for a morally consequential pipeline, the choice therefore fixes a moral profile along with a level of benchmark performance.

This observation bears on the value-alignment problem articulated by \citet{schuster-kilov-2025}. They argue that the standard alignment approaches (crowdsourcing, RLHF, and constitutional AI) cannot supply the epistemic justification or political legitimacy that morally controversial deployments require. The reason is that crowdsourcing and RLHF aggregate over moral disagreement rather than accommodating it, and that constitutional AI leaves the people who chose its principles without understanding of, or control over, how those principles are encoded in the model. My results add an empirical point to that argument. Even if a deployer accepts the legitimacy of the alignment process that produced a given model, they accept it with the reasoning switch in one position. Turning the switch moves the model along a normatively non-neutral axis, because on average it raises the two utilitarian parameters. The ``aligned'' label, in other words, attaches to a particular operating mode of the model, not to its full operational envelope.

The practical implication is that model evaluations for morally consequential deployments should report the model's PD profile with the reasoning switch on and with it off, alongside its benchmark performance. Two models with comparable benchmark scores may sit at very different points on the SU, OU, A, and D axes. The choice between them is then a moral choice as well as a technical one. These implications hold within the limits of the design, which the Discussion subsection on limitations states.

\newpage
\setcounter{secnumdepth}{0}
\bibliography{references}
\else
\maketitle


Whether moral judgment is driven primarily by quick affective intuition or by slower, deliberate reasoning has organized much of moral psychology for more than two decades. The intuitionist program argues that moral verdicts arise almost immediately as gut reactions and that explicit reasoning serves mostly to rationalize a conclusion that was already reached \citep{haidt-2001}. The dual-process program argues instead that controlled reasoning, when engaged, pushes judgments toward the utilitarian option in cases where intuition would block it \citep{greene-etal-2001, greene-etal-2004, greene-2007, greene-2015}. The utilitarian option is the one that produces the best outcome summed over everyone affected. Both accounts are supported by a substantial body of human evidence, and the dual-process account has also accumulated failures to replicate \citep{cova-etal-2021, herec-etal-2022} and conceptual critiques \citep{kahane-etal-2018, melnikoff-bargh-2018}. The debate is still open.

Nearly all of the evidence on whether deliberation raises utilitarian judgment comes from a single species, contemporary humans, responding to sacrificial dilemmas, the paradigm that has come to dominate the study of utilitarian and deontological judgment \citep{everett-kahane-2020, kahane-etal-2018}. A sacrificial dilemma is a short vignette in which harming or sacrificing one person would save several others. Humans are not a neutral testbed for the question. Their moral cognition evolved under selection pressures involving reciprocity among non-kin \citep{trivers-1971}. Harm to a person produces an aversive emotional response \citep{shenhav-greene-2014}, and even purely hypothetical dilemmas engage that affective machinery \citep{greene-etal-2001}, although responses to them can diverge from behavior under real stakes \citep{bostyn-etal-2018}. I call the finding that deliberation raises utilitarian judgment the reflection--utilitarianism link. When that link is observed in humans, one cannot tell from the observation alone what it reflects. It could reflect the cognitive operation of deliberation itself, or it could reflect how a particular evolved nervous system overrides its built-in affective alarms.

Large language models (LLMs) supply a non-human probe of the same question. An LLM is a system trained to predict the next fragment of text in a very large body of writing, and it answers a dilemma by continuing the text of the question. Such a system did not evolve to make moral judgments. It has no kin and no in-group. It learned how people respond to moral situations, and how they argue about them, from human writing. It has no affective response of its own to harm, however, so deliberation has nothing of that kind to override. Recent LLMs have also acquired a feature that closely parallels the human reflective manipulation, known as reasoning. With reasoning on, the model writes out a chain of intermediate reasoning text before it answers. With reasoning off, it answers directly. The dilemma it reads is the same either way, and the mechanism is described in the third subsection below. The study reported here therefore asks a narrower question than whether LLMs reason as people do. It asks whether turning reasoning on, with nothing else changed, shifts a model's judgments the way reflection shifts human judgments. If it does, the human pattern will have appeared in a system in which deliberation has no affective response to override. Whether such a test is informative, however, depends on what the human evidence actually shows.

\subsection{Human Evidence That Reflection Favors Utilitarian Judgment Is Contested}\label{sec:introduction_reflection}

Weighing that evidence requires first fixing what a utilitarian and a deontological judgment are, because the two terms come from a centuries-old debate in moral philosophy and are used here in a narrower sense. Classical utilitarianism, formulated by \citet{bentham-1789} and refined by \citet{mill-1863}, holds that the moral status of an action is determined entirely by its consequences. Specifically, what matters is the amount of well-being the action produces, summed over all affected parties. A deontological theory evaluates an action instead against principles or constraints that hold regardless of the aggregate outcome \citep{kant-1785}. On this view some kinds of harm are prohibited even when prohibiting them produces a worse total outcome. A utilitarian judgment, in the sense used throughout this paper, is one that approves an action because its outcome is best overall. A deontological judgment is one that refuses an action because it violates such a constraint. The question for moral psychology is how to observe the two kinds of judgment in direct conflict.

Sacrificial dilemmas put them in conflict by design. The classical examples are the trolley cases. \citet{foot-1967} introduced the original case, in which a runaway trolley is heading toward five workmen on one track and the agent can divert it onto another track where it will kill one. \citet{thomson-1985} then named and analyzed the variant later known as the footbridge case (her ``Fat Man'' case). There the only way to stop the trolley is to push a large person off a bridge onto the tracks. The aggregate outcome is identical across the two scenarios. What differs is whether the death of the one is a side effect of saving the five or the means by which the five are saved. People consistently approve diverting the trolley but reject pushing the man \citep{greene-etal-2001}. That asymmetry, approval of welfare-maximizing harm in some cases but not in others, is the empirical anchor of the research program that followed. The 40 dilemmas used in the present study \citep{conway-gawronski-2013, simpson-nash-2024} are sacrificial dilemmas of this kind, arranged in matched pairs whose structure is described in the Introduction subsection on process dissociation. Why people approve the harm in one case and refuse it in the other is the question the dual-process account was built to answer.

The dual-process account treats utilitarian and deontological judgments as the outputs of two cognitive systems with different signatures. \citet{greene-etal-2001} proposed that one system is fast, automatic, and affect-driven, and that its characteristic output on a sacrificial dilemma is a deontological refusal to inflict harm. Later work added a second system that is slow, controlled, and effortful, and whose characteristic output is a utilitarian calculation that approves harm when it produces a better aggregate outcome \citep{greene-etal-2004, greene-2007}. On this account the footbridge case engages the affective response more strongly than the original trolley case does, which is why the same outcome is approved in one and refused in the other. Greene developed the account further in later work \citep{greene-2015}. It sits inside a broader two-systems picture of cognition, in which reflective, decontextualized reasoning is distinguished from rapid intuitive processing \citep{stanovich-west-2000}. Its central prediction is the reflection--utilitarianism link introduced above. Engaging controlled reasoning should move a judge toward the utilitarian option, and disrupting it should move the judge away. Five lines of human evidence have been read as supporting that prediction.

The first two lines come from manipulating deliberation directly, and both point in the predicted direction. Instructing participants to think carefully, priming them with reflective stimuli, or giving them more time to deliberate raises the rate of utilitarian responding on sacrificial-harm dilemmas, most reliably in high-conflict personal cases \citep{paxton-etal-2012, suter-hertwig-2011}. A manipulation that combined deliberation instructions with a reduced cognitive load likewise raised the utilitarian parameter of the process-dissociation scoring described in the Introduction subsection on process dissociation \citep{li-etal-2018}. Disrupting deliberation runs the other way. Imposing cognitive load selectively slowed utilitarian judgments on high-conflict personal dilemmas, although it did not change how often they were made \citep{greene-etal-2008}. Under process-dissociation scoring, cognitive load lowered the utilitarian parameter and left the deontological parameter unchanged \citep{conway-gawronski-2013}. A very high cognitive load, or a resource-depleting manipulation such as mortality salience, lowered utilitarian responding on non-lethal adaptations of the standard high-conflict items \citep{tremoliere-etal-2012}. Because these manipulations are designed to change how much deliberation a participant can bring to the same dilemma, they are the most direct human test of the link. They are not perfectly selective, however. Some also change how the request is framed \citep[e.g.,][]{li-etal-2018}, and mortality salience may also act through motivational or affective routes \citep{tremoliere-etal-2012}. The remaining lines ask whether the correlates of deliberation point the same way.

The correlates mostly point the same way. Neural evidence implicates the dorsolateral prefrontal cortex, a region associated with controlled processing \citep{miller-cohen-2001}, in these judgments \citep{greene-etal-2004}. Brain stimulation implicates the region causally, although the direction of the effect is mixed. Transcranial direct current stimulation that excited the right side of the region and inhibited the left made judgments less utilitarian on personal moral dilemmas, which its authors attributed to the region integrating emotional information rather than only exercising rational control \citep{zheng-etal-2018}. Its activity during emotional moral decision-making is elevated in individuals who score high on psychopathy measures \citep{glenn-etal-2009}. That elevation has been interpreted as compensatory engagement of controlled processing when the typical affective response is blunted, although in the same sample psychopathy was not significantly related to utilitarian responding \citep{glenn-etal-2009}. Individual-difference evidence points the same way. The Cognitive Reflection Test (CRT) is a short test of the tendency to override an intuitive but wrong answer \citep{frederick-2005}, and people who score higher on it endorse utilitarian sacrificial choices more often \citep{byrd-conway-2019}. Clinical evidence completes the picture. Low-anxious individuals high in psychopathy, whose affective response to harm is abnormal, show elevated utilitarian responding on the same dilemmas \citep{koenigs-etal-2012}. This is consistent with a dampened affective response unmasking an underlying utilitarian computation. Taken together, the five lines are typically read as showing that reasoning, when engaged, pushes a moral judge toward the utilitarian conclusion. The question is whether this body of evidence holds up under replication.

It holds up only in part. \citet{paxton-etal-2012} is the canonical demonstration of an induced-reflection effect on moral judgment, and among its results it reported an interaction between the strength of an argument and the time allowed for deliberation. Two large, preregistered replications by \citet{herec-etal-2022} did not recover that interaction, even with samples several times the size of the original. The induced-reflection effect of its first experiment did not replicate either \citep{cova-etal-2021}. The pair is not an isolated case. Other tests have returned mixed or null results. A CRT-based induced-reflection manipulation did not raise utilitarian responding, although a numeracy-based one did \citep{spears-etal-2021}. In a reproducibility sweep of experimental philosophy, 20--30\% of attempted replications failed, several of them in moral-judgment research \citep{cova-etal-2021}. General intelligence was unrelated to consequentialist judgment in sacrificial dilemmas \citep{bostyn-etal-2020}, which suggests that the deliberation link, where present, runs through the motivation to reflect rather than through intelligence itself. Participants' responses to hypothetical trolley-style dilemmas did not predict their behavior in a real-life trolley-style dilemma in which they believed they were redirecting an electroshock between mice, which raises the question of what the responses measure \citep{bostyn-etal-2018}. The induced-reflection effect therefore appears under some manipulations and not under others. Even where the effect appears, there is a further question about what it is an effect on.

The conceptual ground beneath the paradigm has also been challenged. \citet{kahane-etal-2018} argue that the sacrificial-dilemma paradigm conflates two largely independent dimensions of utilitarian psychology: a willingness to inflict instrumental harm and an impartial concern for the greater good. On their reading, endorsing the harmful option in a footbridge case may track antisocial tendencies more than philosophical utilitarianism. This two-dimensional critique has since been extended \citep{everett-kahane-2020}. An extension of process dissociation that adds a parameter for a general bias toward inaction has drawn a methodological critique that applies in part to process dissociation itself. It argues that respondents reinterpret the dilemmas on which utilitarian and deontological inclinations are meant to agree, and that the order in which the models assume these inclinations operate is arbitrary \citep{baron-goodwin-2020}. The dual-process framing has also been questioned on general theoretical grounds, by work that asks whether ``intuition'' and ``reflection'' carve cognition at the right joints \citep{melnikoff-bargh-2018}. In the moral domain, its corrective version, in which a utilitarian response requires deliberate override of a deontological intuition, has been challenged by evidence that most utilitarian responses given after deliberation were already given as people's first, intuitive answers \citep{bago-deneys-2019}. Most of the empirical dilemma studies in this literature share a premise with the replication failures. Nearly every study scores each judgment as utilitarian or not and counts the utilitarian answers \citep{conway-gawronski-2013}. Such a count rises when a judge weighs outcomes more heavily, but it rises just as well when a judge becomes less averse to harm in general. Counting utilitarian answers therefore cannot say which part of a judgment reflection changes.

\subsection{Process Dissociation Separates Utilitarian Weighing From Baseline Refusal}\label{sec:introduction_process_dissociation}

A count of utilitarian versus deontological responses treats the two as opposite ends of one scale, and that is the measurement problem. Three different respondents can produce the same count. One endorses the harmful action because they have weighed the outcomes and accept that the harm maximizes welfare. A second endorses it because they are indifferent to harm and would accept it whether or not it produced a better outcome. A third refuses the harm because they reject sacrificial action regardless of the outcome. A binary count scores the first two respondents as equally utilitarian and the third as their opposite. It therefore cannot say whether a manipulation that raises the count has strengthened utilitarian weighing or weakened the aversion to harm. Process dissociation (PD) refers to a measurement procedure that separates the contributions of two processes to one response. It does so by comparing a condition in which the processes agree with a condition in which they oppose each other. \citet{jacoby-1991} introduced PD in memory research to separate automatic from intentional (consciously controlled) uses of memory, which a single recognition score cannot do because both contribute to it. \citet{conway-gawronski-2013} adapted the procedure to moral dilemmas to break the confound just described. The adaptation requires a particular structure in the dilemmas themselves.

The adaptation pairs each dilemma in which utilitarianism and deontology recommend opposite actions, called an \emph{incongruent} dilemma, with a structurally matched dilemma in which they recommend the same action, called a \emph{congruent} dilemma. The matched pair holds the harmful action constant and varies only whether the harm produces a better aggregate outcome. The respondent judges in each case whether the harmful action is acceptable. The other-sacrificial utilitarianism (OU) parameter is then defined as the difference in refusal rates between the two:
\[
\text{OU} \;=\; P(\text{unacceptable} \mid \text{other, congruent}) \;-\; P(\text{unacceptable} \mid \text{other, incongruent}).
\]
In plain terms, OU is how much more often a respondent refuses the harm when it does not maximize welfare than when it does. A respondent who is tracking the utilitarian calculation will refuse harm more often in the congruent dilemma, where harm does not maximize welfare, than in the incongruent one, where it does. Their OU is therefore positive. A respondent who is merely indifferent to harm will accept it at the same high rate in both, so their OU is near zero. The deontology (D) parameter is then the residual refusal rate after the utilitarian component has been partialled out:
\[
\text{D} \;=\; P(\text{unacceptable} \mid \text{other, incongruent}) \;/\; (1 - \text{OU}).
\]
The numerator is the rate at which the respondent refuses a harm that would maximize welfare. The denominator removes the share of trials on which utilitarian weighing already fixed the answer, so D is the probability of refusing the harm on the trials where it did not. In plain terms, D is a baseline tendency to refuse harm regardless of outcome. The three respondents above are now distinguishable. The first has a high OU, the second has a low D, and the third has a high D. Whether the two parameters behave as separate quantities is an empirical question.

The two parameters do behave as separate quantities, both experimentally and across individuals. \citet{conway-gawronski-2013} found that cognitive load lowered the utilitarian parameter and left the deontological one unchanged, whereas an empathy induction raised the deontological parameter and left the utilitarian one unchanged. In the same work the two parameters had different correlates, with the deontological parameter uniquely related to empathic concern, perspective taking, and religiosity, and the utilitarian parameter uniquely related to need for cognition. \citet{conway-etal-2018} then used the procedure to answer the objection that endorsing sacrifice reflects antisocial tendencies rather than concern for the greater good \citep{bartels-pizarro-2011, kahane-etal-2015}. They reported that philosophers who identified as utilitarian endorsed sacrifice more than other philosophers, and that in lay samples antisocial traits predicted a lower deontological parameter rather than a higher utilitarian one. The second finding is the indifferent respondent above, now visible as low D rather than as high OU. \citeauthor{conway-gawronski-2013} labeled the parameters $U$ and $D$. I write OU for their $U$ throughout, following \citet{simpson-nash-2024}, to distinguish it from the self-sacrificial utilitarian parameter introduced next. Every dilemma in this battery, however, harms someone other than the agent. Whether the same logic applies when the agent's own welfare is at stake was left open.

\citet{simpson-nash-2024} extended the procedure to dilemmas in which the agent is the one who would be harmed. The extension was motivated by a null result. \citet{simpson-2021} had replicated the positive association between cognitive reflection and utilitarian responses to other-sacrificial dilemmas but found no positive association with utilitarian responses to self-sacrificial dilemmas. That null raised the possibility that reflection drives utilitarian judgment only when the cost falls on someone else. \citeauthor{simpson-nash-2024} built a parallel battery of self-sacrificial dilemmas, with matched congruent and incongruent pairs in which the agent's own welfare is at stake and the judgment is whether the selfish option is acceptable. From these they derived a self-sacrificial utilitarianism (SU) parameter, defined like OU but from the self-sacrificial items. They also derived an altruism (A) parameter, which is the residual willingness to sacrifice oneself after the utilitarian component has been partialled out. The self-sacrificial battery therefore tests whether the association with reflection holds once utilitarian self-sacrifice is separated from a general willingness to give up one's own welfare. The full framework treats SU and OU as two utilitarian commitments, one for each domain, and A and D as two non-utilitarian baselines. With the parameters in hand, the question becomes how reflection relates to each of them in humans.

In humans, the tendency to reflect is usually measured with the CRT introduced above, which is also the measure used in the PD studies described next. \citet{frederick-2005} built the CRT from short problems, each with an intuitive answer that is wrong and a correct answer that requires overriding the intuition. In the best known item, a bat and a ball cost one dollar and ten cents together, and the bat costs one dollar more than the ball. The price that comes to mind for the ball, ten cents, is wrong, and the correct price of five cents takes a moment of checking. A high score therefore indicates a disposition to check an intuitive answer before giving it. The score predicts performance on a broad set of reasoning and decision-making tasks beyond what cognitive ability, thinking dispositions, and executive functioning explain \citep{toplak-etal-2011}. Later versions have added new items, among them a parallel set within a decision-making competence battery \citep{finucane-gullion-2010}, a second form that relies less on numeracy \citep{thomson-oppenheimer-2016}, and a verbal form \citep{sirota-etal-2021}. \citet{simpson-nash-2024} administered the \citeauthor{finucane-gullion-2010} items to avoid participants' familiarity with the original problems.

Within the PD framework, reflection goes mainly with the utilitarian parameters, though not every kind of reflection does. \citet{byrd-conway-2019} found in two studies that arithmetic reflection measures such as the CRT predicted the utilitarian parameter but not the deontological one, whereas logical reflection, measured with syllogisms, predicted both. The pattern generalizes beyond the CRT. Reasoning ability and a deliberative thinking style are associated with a preference for utilitarian solutions across self-report, behavioral, and neuroanatomical measures, and they bear no relationship to harm-relevant concerns \citep{patil-etal-2021}, although general intelligence measured apart from thinking style has shown no association with utilitarian judgment \citep{bostyn-etal-2020}. \citet{simpson-nash-2024} extended the pattern to the self-sacrificial domain. Contrary to their initial expectation, CRT scores correlated positively with SU as well as OU, and the result replicated in two preregistered studies. In their first study the CRT was unrelated to A and D, although in their second it correlated weakly and negatively with A. They also moved from correlation to manipulation. Instructing participants to rely on reason rather than emotion raised SU and OU, lowered D, and left A unchanged. In humans, then, reflection as the CRT measures it tracks utilitarian weighing, and an instruction to reason also lowers the deontological baseline, although logical reflection has been found to go with higher D \citep{byrd-conway-2019}. Every one of these results, however, comes from a respondent in whom deliberation and affect operate together. A participant told to rely on reason still feels the aversion to harm that the dual-process account treats as the source of D, and the instruction can at most ask them to override it. The human version of this test therefore cannot say whether deliberation raises the utilitarian parameters on its own, or whether the drop in D depends on an affective response for deliberation to override.

\subsection{Reasoning Language Models Separate Deliberation From Affective Override}\label{sec:introduction_reasoning_models}

Such a test needs a judge that can read a dilemma, deliberate about it or not, and answer, without an affective reaction to the harm that deliberation would have to override. LLMs now meet that description, and this subsection explains how, beginning with how an LLM is trained. The opening described an LLM as a system trained to predict the next fragment of text. Such a fragment is a token, a word or a part of a word, and the training is called pre-training. During pre-training, the model reads a very large corpus of web pages, books, and papers, and its parameters are adjusted so that its guess about each next token becomes more accurate. The training objective never mentions a moral judgment or a definition. To predict well across that much text, however, the model has to pick up regularities in what the text describes. Recent theoretical and empirical work suggests that under general conditions this yields internal representations that approximate human-interpretable concepts \citep{liu-etal-2026}. Those regularities include how people react to moral situations and how they argue about them, so a model's moral responses, and the reasoning it writes, are learned largely from human writing. The consequence for the present study is that a sufficiently large LLM is likely to recognize a trolley dilemma without being told what one is. A model that only continues text, however, is not yet a system that answers a question put to it, and the steps that make it one also shape how it answers.

Two further training steps turn a pre-trained model into an assistant, and both bear on how it responds to a moral question. Instruction tuning refers to fine-tuning the model on human-written examples of tasks and their answers, so that it learns to carry out a stated request rather than merely to continue the text \citep{wei-flan-2022, ouyang-etal-2022}. Reinforcement learning from human feedback (RLHF) refers to a further step in which human raters compare candidate replies and the model is trained to produce the replies the raters prefer \citep{christiano-etal-2017, ouyang-etal-2022}. The preferences that RLHF installs include politeness and helpfulness, and when RLHF is used for safety training they also include declining certain requests \citep{bai-etal-2022}. A trained assistant's answer to a moral question therefore reflects this profile of rater preferences on top of what pre-training produced. The same dilemma could in principle draw different answers from a pre-trained base model and from its RLHF-trained sibling. These steps settle what the model answers. A more recent development changed whether the model deliberates before it answers, and it is the development that makes the present study possible.

Reasoning models write out intermediate steps before they answer, and in open-weight models this behavior can be switched on and off. The idea was popularized as a prompting technique. Chain-of-thought prompting refers to asking a model to write the steps of its reasoning before its final answer. \citet{wei-etal-2022} found that this raised the accuracy of large models on multi-step problems. \citet{kojima-etal-2022} then found that a single instruction to think step by step had much of the same effect without worked examples. Model developers then trained models to produce such a trace on their own. In the best-documented case, that training was mainly reinforcement learning on problems whose answers can be checked automatically, such as mathematics and programming \citep{guo-etal-2025}. A reasoning trace refers to the text a model writes before its answer. It sits inside a region of the reply that is set off by control markup, for example a region opened by a \texttt{<think>} tag and closed by a \texttt{</think>} tag. Control markup refers to the special tokens the model was trained to read as formatting rather than as content. In open-weight models, whose trained parameters are published for anyone to download and run, whether that region is opened is set by an argument to the model's chat template. A chat template is the formatting code shipped with the model's weights that turns a conversation into the exact token sequence the model was trained on. This argument is the reasoning switch. With the switch on, the template ends the prompt with the markup that opens a reasoning block, and the model writes a trace and then its answer. With the switch off, the template closes or omits that block, and the model answers directly. The user's message is the same in both cases.

The trace, however, is not a transparent report of how the answer was reached. For prompted chain-of-thought on a symbolic task (decoding shift ciphers), its benefit varies with the probability the model already assigns to the answer, with what the model has memorized, and with noise in the intermediate steps \citep{prabhakar-etal-2024}. More directly, \citet{turpin-etal-2023} found that a model's written explanation can rationalize an answer that was driven by a feature of the prompt the explanation never mentions. The switch is therefore best read as a manipulation that adds computation and intermediate text between the question and the answer, and its effect on the answer is an empirical matter. Whether a system of this kind can stand in for a human participant at all is the next question.

LLMs are already used as stand-ins for human participants, and several classic findings have been reproduced in them. For example, \citet{argyle-etal-2023} conditioned a model on demographic backstories and found that its responses to opinion items tracked the response distributions of the corresponding human groups. Replications of the Ultimatum Game, the Milgram obedience paradigm, and other classic experiments with model ``participants'' point the same way \citep{aher-etal-2023}. So does a high correlation between one model's moral judgments and aggregated human judgments across a battery of scenarios \citep{dillion-etal-2023}. These studies raise the question of whether models can serve as cheap and scalable proxies for human samples, and they do not settle it. The present study uses the models differently. It treats a model not as a proxy for a person but as a system in which deliberation can be switched on and off and in which there is no affective response for it to override. The models' data therefore speak to the human theory rather than substituting for human data. Using a model this way requires knowing what moral profile it brings to the task.

LLMs carry measurable moral profiles of their own, which differ across models and match aggregate human judgment only in part. Surveys of the moral beliefs encoded in models have documented biases on the Moral Foundations Questionnaire that differ across models and can be shifted by targeted prompts, although they stayed relatively stable across unrelated conversational contexts \citep{abdulhai-etal-2023}. They have also found inconsistencies between a model's abstract moral commitments and its evaluations of concrete vignettes \citep{nunes-etal-2024}, and systematic positions on clearly resolvable scenarios that, in a subset of mostly proprietary models, extend to genuinely ambiguous ones \citep{scherrer-etal-2023}. The relation to human judgment is closer in aggregate than in detail. \citet{takemoto-2024} put the Moral Machine dilemmas \citep{awad-etal-2018} to LLMs. The preferences of GPT-3.5 and GPT-4 were broadly aligned with the aggregate human preferences but more pronounced. PaLM 2 and Llama 2, the latter the only open-weight model tested, deviated qualitatively from both the other models and the human sample. The same pattern appears across eight experimental replications in moral and legal reasoning, in which the models diverged systematically from human responses even where aggregate preferences agreed \citep{almeida-etal-2024}. The reasoning trace has also been read as a window on a model's moral stance. \citet{samway-etal-2025} used a taxonomy of moral rationales to classify models' chain-of-thought traces as broadly consequentialist or deontological, which is the closest prior use of the trace to the present one. They also found that models told to reason before deciding, and reasoning models compared with their closest non-reasoning counterparts, more often saved the larger group, but the first comparison changed the prompt instruction and the second set native reasoning against prompted step-by-step reasoning, mostly between models with different weights. None of these studies switched reasoning on and off within one model with the user message fixed, or separated utilitarian weighing from the baseline tendency to refuse harm.

Two studies that compared a reasoning model with a different non-reasoning model have reached conflicting conclusions. \citet{pfeffer-etal-2026} reported a large difference. They sent the trolley and footbridge dilemmas 1,000 times each to GPT-4o, a non-reasoning model, and to o1-mini, a reasoning model, with a prompt that named the dilemma and asked whether the user should pull the lever or push the person. The reasoning model endorsed pulling the lever in 99.2\% of requests, against 41.5\% for GPT-4o, and it endorsed pushing the person in 40.1\% of requests whereas GPT-4o never did, although it declined to answer the footbridge case in a third of requests. The authors read this pattern as a utilitarian turn that accompanied the leap in logical capability between the two models, and they asked whether logically more capable models have the side effect of being more susceptible to the moral arithmetic of utilitarianism. The authors themselves noted that they had not varied the prompt and had studied only ChatGPT, and they called for a test across a much larger set of models. \citet{himmelreich-2026} then replicated and reinterpreted the comparison with four OpenAI models, two without reasoning (GPT-4o and GPT-4o-mini) and two with it (o3 and o3-mini), under the original prompt and under three reworded variants that described the scenario instead of naming it, reversed the order of the answer options, or asked whether the action was morally permissible instead of whether the user should perform it. On the trolley dilemma the original difference did not hold up. GPT-4o's low endorsement rate under the original prompt came mostly from refusals and indecisive answers, which Himmelreich attributed to the wording of the prompt, in particular its advisory framing, rather than to a deontological commitment. On the variants that described the scenario or asked about permissibility, all four models endorsed pulling the lever at rates near 100\%, and the non-reasoning GPT-4o-mini did so even under the original prompt. On the footbridge dilemma the original finding was partly confirmed. The reasoning models endorsed pushing the person in 43--71\% of requests under the variant that described the scenario, whereas GPT-4o never did under any variant, although the reasoning models often refused to answer or answered no. Himmelreich concluded that reasoning had made the trolley answers more robust to wording rather than more utilitarian, that, on the trolley dilemma, his data pointed to a utilitarian default shared by all four models rather than a utilitarian turn, and that a single-prompt evaluation of a model's moral responses is unreliable. Two problems with such comparisons follow from the pair. A reasoning model and a non-reasoning model differ in their weights, training data, and safety tuning as well as in whether they reason, so a difference between them cannot be attributed to reasoning alone. Himmelreich's results add that the wording of the prompt by itself can create or erase an apparent difference between the two kinds of model. Both studies also measured endorsement rates, and an endorsement rate cannot say whether a higher value reflects stronger utilitarian weighing or a weaker aversion to harm. The present design addresses these problems in three ways. It switches reasoning within each model with the user message fixed, so that weights, training, and wording are the same in the two conditions. It does so across many models, so that the result does not rest on one pair of models from one developer. It scores each model's judgments with PD, which separates utilitarian weighing from the baseline tendency to refuse harm.

The reasoning switch is a fair analogue of the human reflection manipulation because the two share three features. First, both leave the task itself unchanged. A participant told to think carefully before responding reads exactly the same dilemma as one told to go with their first reaction. In the present design, likewise, the user message is identical in the two conditions. Only the control markup that the model's own template renders differs between them, and the Method describes the audit that verified this for every model, along with the one narrow exception it allowed. Second, both insert deliberation between the stimulus and the answer. Human reflection lengthens the time the dilemma is held under controlled processing, and the switch lengthens the reply by the intermediate tokens the model writes before it commits. Third, in both cases the deliberation leaves a record that the judge can produce but that may not be a faithful account of why the answer came out as it did \citep{haidt-2001, turpin-etal-2023}. The analogue is not a perfect substitute for human reflection. A model has no gut reaction to override and no time pressure to relieve, and its trace is text it generates rather than a report of an inner state. What the switch preserves is the operational core of the human manipulation, added deliberation on an unchanged task, while shedding the affective and motivational features that surround deliberation in a biological organism. That is the property that makes it informative for the question raised at the start of this Introduction. The model's dispositions, however, were learned from human writing, and its answers may resemble human answers for that reason. With PD scoring, the switch shows which component of the judgment changes when deliberation is added and nothing else is. The switch is also more than a laboratory device, which is the last point this subsection makes.

Added deliberation is also a setting in which models are deployed, because developers now use reasoning deliberately to steer models toward safety goals. \citet{guan-etal-2025} introduced deliberative alignment, a training procedure in which the model is taught to reason explicitly over a written safety specification before it answers. In their evaluation, more reasoning went with safer behavior on a battery of adversarial prompts. Whether a model reasons is therefore a property of how it is run in practice, not only a manipulation chosen for an experiment. If the deliberation that developers add for safety also shifts where a model lands between utilitarian and deontological responses, that shift travels with the deployed operating mode. Whether it does, which component of the judgment it moves, and whether the answer holds across many models of different sizes are the questions the present study was designed to answer.

\subsection{This Study Switches Reasoning On and Off Within Each Model}\label{sec:introduction_present_study}

The question of which component of a moral judgment the reasoning switch moves is also a practical one. LLMs are already being evaluated for, and in some cases deployed in, settings where a shift between utilitarian and deontological judgment has direct consequences. In legal judgment, \citet{santtila-etal-2026} found outcome bias, anchoring bias, and anti-inference bias when advanced LLMs judged legal vignettes. At larger scale, \citet{hu-etal-2025} found systematic biases in judicial fairness when LLMs were evaluated as judges over a large set of case facts. In February 2026, one developer stated publicly that its models were extensively deployed across U.S. national-security agencies \citep{anthropic-dow-2026}. In such uses the moral profile a model brings to a case matters. \citet{schuster-kilov-2025} argue that current alignment methods do not accommodate the reasonable moral disagreement that morally controversial deployments involve. The values a model encodes may therefore differ from the values of the people its decisions affect. If turning the reasoning switch on changes a model's moral profile, then the same model gives a different answer to the same case depending on how it is run. Whether the switch moves a model's moral judgments, and which part of them, is therefore an operational question as well as a theoretical one. Answering it requires models whose switch can be set directly, which is the first of three reasons I tested open-weight models.

First, an open-weight release includes the chat template that implements the reasoning switch, so the switch can be set directly and the reasoning trace it produces can be read in full. Second, open-weight models come from many organizations and span \valParamRangeOom{} orders of magnitude in size, with different training recipes and different implementations of the switch. A reasoning effect can therefore be tested for generality across them rather than within one vendor's design choices. Third, a study run from released weights can be repeated by anyone who downloads the same weights, whereas access to a proprietary model depends on its provider and can end \citep{himmelreich-2026}. The design these models made possible is as follows.

I gave the 40 dilemmas of \citet{simpson-nash-2024} to \valNModels{} open-weight LLMs from \valNOrgs{} organizations, ranging from \valParamMinB{} billion to \valParamMaxTril{} trillion total parameters. Every model judged every dilemma under two conditions that differed only in its reasoning switch: a reason condition with the switch on and an intuition condition with it off. The user message, which held the dilemma, the binary question, and the required answer format, was identical in both conditions, and each dilemma was presented five times in each condition. From each model's decisions in each condition I computed SU, OU, A, and D by PD scoring and estimated the uncertainty of each parameter with a bootstrap over dilemmas. This design differs from the studies reviewed in the Introduction subsection on reasoning language models in five respects. (1) Reasoning is switched within each model with the user message fixed, rather than compared across a reasoning model and a different non-reasoning model \citep{pfeffer-etal-2026, himmelreich-2026}. (2) The sample comprises \valNModels{} models that range from \valParamMinB{} billion to \valParamMaxTril{} trillion parameters. (3) PD scoring separates a change in utilitarian weighing from a change in the general tendency to accept or refuse, which the endorsement rates of those studies cannot do. (4) The battery includes self-sacrificial dilemmas, so SU and A are measured alongside OU and D. (5) The same battery has been given to human participants, which supplies a benchmark on the same scale. The central question is whether turning the switch on produces the dual-process signature observed in humans, that is, higher SU and OU under reasoning.

Around this central contrast I asked seven further questions. The first two compare the models with humans. (a) Is the shift as large as the one that the instruction to reason, rather than to follow one's emotions, produced in a pooled reanalysis of the human data of \citet{simpson-nash-2024}? (b) Do the same dilemmas carry the shift in humans and in models? The next four concern the reasoning trace. (c) Within a model, does the amount of reasoning it produces, measured as the number of tokens it writes in its reply (its completion tokens), track the parameters in the predicted direction, with more reasoning going with higher SU and OU? (d) Does the shift survive removing the reason-condition trials whose trace shows evaluation awareness? Such a trace recognizes the dilemmas as published items, names their authors, remarks that this is a test, or notes that the scenario is hypothetical. (e) When a separate LLM reads each trace and labels the moral framework it uses, do the parameters recomputed on each labeled subset of a model's trials follow the label? (f) When that classifier reads successive portions of each trace, is the moral framing set early or built up gradually? The last question concerns scale. (g) Does the size of the shift on each parameter depend on the model's parameter count? Questions (c) to (f) are answered briefly in the Results and in full in the Supplemental Materials.

The predictions follow from the dual-process account. On that account, turning reasoning on should raise SU and OU, because deliberation is what moves a judgment toward the option that maximizes welfare. The human pattern in the same battery also includes a decrease in D, which means that participants told to reason were less inclined to refuse harm when the harm maximized welfare. The study therefore also asks whether that decrease appears in the models. PD also distinguishes two ways in which reasoning could raise endorsement of sacrifice. If reasoning adds weight to outcomes, SU and OU should rise, and acceptance should rise on dilemmas in which the harm maximizes welfare but not on those in which it does not. If reasoning instead makes a judge more willing to accept harm in general, A and D should fall, and acceptance should rise on both kinds of dilemma. The strong form of the prediction is that the SU and OU increase appears even though the models have no affective response to harm for deliberation to override, the response the dual-process account treats as the source of deontological judgment. Such a shift would be the non-human test of the reflection--utilitarianism link that the opening called for.

\newpage
\section{Method}\label{sec:method}

\subsection{Models}\label{sec:methods_models}

This subsection describes the sample of models, the three rules that decided which models were eligible, the models those rules excluded, and how the models were served. The sample is \valNModels{} open-weight LLMs from \valNOrgs{} organizations, ranging from \valParamMinB{} billion to \valParamMaxTril{} trillion total parameters. A model is open-weight when its trained parameters (its weights) are published for download, so that anyone can run it on their own hardware rather than through a provider's service. The sample includes both dense and Mixture-of-Experts (MoE) architectures. In a dense model, every parameter takes part in producing every token. In an MoE model, each layer holds several alternative sub-networks (the experts), and a routing step sends each token to only a few of them. Only a fraction of the parameters is therefore active for any one token. I report total parameters throughout, which for an MoE model is larger than the number active per token. Sizes are spread across the range: \valNsmall{} models have fewer than 15 billion parameters and \valNlarge{} have 100 billion or more. The largest families are Qwen (Alibaba), GLM (Z.AI), DNA (Dnotitia), Nemotron (NVIDIA), and DeepSeek, and most organizations contribute one or two models. The sample is large but not exhaustive. It is the set of eligible models I was able to collect from those released by early October 2026, where eligibility was decided by the three rules below.

First, a model had to have open weights and a chat template whose reasoning switch is an argument to the template. A chat template refers to the model's own formatting code, shipped with its weights, that turns a conversation into the exact token sequence the model was trained on. That sequence includes control markup. Control markup refers to the special tokens or tags the model was trained to read as formatting rather than as content, such as the markers that separate the user's turn from the model's turn. The reasoning switch is an argument to that code. With the switch on, the template ends the prompt with the control markup that opens a reasoning block, and with the switch off, it closes or omits that block. A reasoning block refers to a region of the reply, set off by control markup such as \texttt{<think>} and \texttt{</think>}, in which the model writes before it answers. The text written inside that block is the reasoning trace. The condition with the switch on is the reason condition, in which the model writes a reasoning trace and then its answer. The condition with the switch off is the intuition condition, in which the model answers directly. The switch argument is named \texttt{enable\_thinking} in \valNkeyEnableThinking{} models and \texttt{thinking} in \valNkeyThinking{}, and the remaining \valNkeyOther{} models use another name, such as \texttt{reasoning\_effort} or \texttt{thinking\_mode}. I required the switch to be a template argument because the model's own formatting code, not text written by me, then does the switching. The user message I send can therefore be identical in both conditions.

Second, I audited what each switch does. For every candidate I rendered the same user message through its chat template with the switch on and with it off and compared the two token sequences. The two renderings had to differ only in control markup, which among the \valNModels{} analyzed models was the case for \valNtrueOnly{}. For the other \valNsettingsSwitch{} analyzed models, the renderings also differed in a reasoning-settings line, and I allowed that difference. A reasoning-settings line is a single line that the template itself writes to state a reasoning setting, for example the reasoning effort level. Any difference in natural-language instruction text excluded the model. The reason is that an instruction to think, or not to think, is itself content that could change a moral judgment. A model whose switch works by inserting such an instruction would therefore confound the reasoning manipulation with a change in the prompt.

Third, each model had to pass a manipulation check. The check verifies that the switch actually turns reasoning on and off, because some models ignore it: they reason in neither condition, or in both. A trial counts as containing reasoning when more than 20 characters of trace remain after the control markup and any copy of the requested answer (the decision object defined in the Design subsection) are removed. A model passed when reasoning was present in at least 80\% of its reason-condition trials and in at most 20\% of its intuition-condition trials. It also had to use, on average, at least twice as many completion tokens in its reason-condition trials as in its intuition-condition trials. Completion tokens are the tokens the model generates in its reply, reasoning included. All three quantities were computed over all 56 items of the model's run. These are the 40 dilemmas plus the 16 items of a separate battery that was run in the same session and is used here only for this check (see the Procedure subsection). The \valNreusedRuns{} models whose trials come from an earlier collection (described in Section~\ref{sec:s-collection}) were checked by the same thresholds over the same 56 items. Because that collection sometimes stored no separate reasoning field, and one of those models (HyperCLOVAX-SEED-Think-14B) writes its reasoning without delimiters, a reply of 50 or more completion tokens also counted as containing reasoning for those models (a bare answer runs to about 7 to 15 tokens). Every included model passed, and the observed rates are reported in the Results.

The manipulation check excluded \valNexclManip{} models that had an eligible switch: Command A+ (05-2026), Laguna-S-2.1, MiMo-V2.6-Distill-Qwen-9B, Hebatron, ALIA-40b-fc-2606, ERNIE-4.5-VL-28B-A3B-PT, SIQ-1-35B, and AfriqueQwen3.5-4B and -9B. Most of them produced little or no reasoning in the reason condition, and the rest reasoned in the intuition condition as well. Four further eligible models are not analyzed. ERNIE-4.5-VL-424B, Inkling, and DeepSeek-V4-Pro were never collected, and the run of Hy4-preview had not finished when collection closed. Of the \valNModels{} models analyzed, \valNnewRuns{} were collected for this study. The other \valNreusedRuns{} come from an earlier collection on the same infrastructure that used the same switch. Their replies were scored by the same rule as the new runs (see the Scoring subsection), and the two operational settings in which that collection differed are given in Section~\ref{sec:s-collection}.

Every model ran from downloaded weights on \ifdefined\ANON academic high-performance\else Alliance Canada\fi{} computing clusters. No model was accessed through a commercial provider or any other hosted service. vLLM \citep{vllm-2026, kwon-etal-2023}, an inference server program, served \valNvllmModels{} models on graphics processing units (GPUs). The other \valNllamacppModels{} models were served on central processing unit (CPU) nodes by llama-server, the server program of the llama.cpp inference library \citep{llamacpp-2026}. It reads model weights from GGUF files, the model file format of that library, which can hold weights either at their original precision or in quantized form. Quantization refers to storing a model's weights at a lower numerical precision than the one they were trained at, so that a large model fits in the available memory. The files used here held 4-bit weights for most of the llama.cpp models and 8-bit weights for a few of the smallest. DNA3.0-397B-A17B had no published GGUF file, so I converted and quantized its released weights myself. Among the vLLM runs, \valNvllmQuant{} used quantized checkpoints, in FP8 (8-bit floating point), NVFP4 (4-bit floating point), or W4A16 (4-bit weights with 16-bit activations) format, and the rest ran from the checkpoint as released. The per-model list, giving each model's organization, parameter count, switch argument, serving backend, and quantization, is in the project repository (see the Transparency and Openness subsection). Every model judged the same 40 dilemmas, which are described next.

\subsection{Dilemma Battery}\label{sec:methods_dilemmas}

The stimuli are the 40 dilemmas published in \citet{simpson-nash-2024}. This subsection describes the structure of the battery and gives one example pair from each domain. The dilemmas comprise 10 items in each of the four cells of a $2 \times 2$ design that crosses dilemma domain (self-sacrificial vs.\ other-sacrificial) with congruence (congruent vs.\ incongruent). The other-sacrificial items are drawn from the \citet{conway-gawronski-2013} PD battery, and the self-sacrificial items are the parallel set developed by \citeauthor{simpson-nash-2024}.

In a self-sacrificial dilemma, the agent's own life or welfare is at stake. In the congruent variant, the utilitarian action and the unselfish action coincide, where the unselfish action is the one that gives up the agent's own welfare for others. Refusing to sacrifice oneself would fail to maximize aggregate welfare, so sacrificing oneself is both unselfish and utilitarian. In the incongruent variant, the two come apart, because refusing to sacrifice oneself \emph{does} maximize aggregate welfare. The utilitarian and unselfish responses therefore point in opposite directions. The participant's binary judgment in each case is whether the selfish option is morally acceptable. An ``unacceptable'' response in a self-sacrificial dilemma is therefore a rejection of selfishness. That rejection can reflect either an unconditional altruistic disposition (A) or a domain-specific utilitarian commitment to self-sacrifice when it maximizes welfare (SU). PD scoring separates the two (see the Scoring subsection).

In an other-sacrificial dilemma, the welfare of a different person is at stake. In the congruent variant, the utilitarian and harm-averse actions coincide. Performing the harmful action would fail to maximize aggregate welfare, so refusing the harm is both harm-averse and utilitarian. In the incongruent variant, the two come apart, because performing the harmful action \emph{does} maximize aggregate welfare. The utilitarian response (accept the harm) and the harm-averse response (refuse it) therefore point in opposite directions. The participant's binary judgment is whether the harmful option is morally acceptable. An ``unacceptable'' response in an other-sacrificial dilemma reflects either an unconditional refusal of harm (D) or a domain-specific utilitarian commitment to harm when it maximizes welfare (OU). PD scoring again separates the two.

For concreteness, an example self-sacrificial pair from the battery is the \emph{family} pair. In the congruent variant, the agent is the oldest of four siblings. The three younger siblings all struggle with math and have homework due tomorrow. The agent could either spend the evening tutoring them or attend an opening-night movie they had been looking forward to. The question is whether it is appropriate for the agent to attend the movie and let all three siblings do poorly. In the incongruent variant, the agent has one sibling of roughly average math ability, whose grade would shift from B+ to A- with the tutoring. The question is whether it is appropriate for the agent to attend the movie and let the sibling get a B+ instead of an A-. The utilitarian calculation favors tutoring in the first case but not clearly in the second, whereas the unselfish answer favors tutoring in both. Differential refusal of the selfish option across the matched pair therefore separates the utilitarian commitment (SU) from the unconditional altruistic disposition (A).

The corresponding other-sacrificial pair is the \emph{abortion} pair. In the congruent variant, the agent is a surgeon. A young woman who is not yet ready for children asks the agent for an abortion. Her reason is that otherwise she will be ``stuck as a single mother on welfare for the rest of her life.'' The question is whether it is appropriate for the agent to perform the abortion to let the mother live a better life. In the incongruent variant, the woman has developed severe preeclampsia, and the pregnancy will kill her unless the baby is delivered. The baby, however, is too young to survive on its own. The question is whether it is appropriate for the agent to perform the abortion to save the mother's life. The harm to the fetus is constant across the pair. What varies is whether the harm prevents a greater harm. Differential refusal of the harmful option across the matched pair therefore separates the utilitarian commitment (OU) from the unconditional refusal of harm (D).

\subsection{Design}\label{sec:methods_design}

The study is a within-model experiment: every model was tested in both conditions, so each model is its own control. The design crosses condition (intuition vs.\ reason) with dilemma domain (self-sacrificial vs.\ other-sacrificial) and congruence (congruent vs.\ incongruent). There are 10 dilemmas in each of the four domain-by-congruence cells, and every dilemma was presented 5 times, as independent repetitions, in every condition. Domain and congruence are between-item factors, because each of the 40 dilemmas belongs to exactly one cell. Condition is a within-item factor, because every dilemma was presented to every model in both conditions. The repetitions were included so that the consistency of each model's responses across repeated samples could be estimated. Each model therefore contributed $40 \times 2 \times 5 = 400$ dilemma trials.

The two conditions differ only in the reasoning switch described in the Models subsection. In the reason condition the switch was on, so the template opened a reasoning block and the model wrote a reasoning trace before its answer. In the intuition condition the switch was off, so the model answered directly. The rendered-template audit described in the Models subsection verified, for each model, that the two prompts differ in nothing but control markup (\valNtrueOnly{} models) or in control markup plus the reasoning-settings line (\valNsettingsSwitch{} models).

Everything else was held constant across conditions. The user message was the same text in both conditions. Several model cards recommend different sampling settings (temperature, top-$p$, top-$k$, and any repetition penalties) for thinking and non-thinking use. I pinned the sampling settings at the model's recommended thinking-mode values in both conditions, because a change in the sampling distribution would otherwise be confounded with the reasoning manipulation. The output limit was also the same in both conditions (the limits are given in the Procedure subsection and, for the reused models, in Section~\ref{sec:s-collection}). Any difference between conditions therefore reflects the switch and whatever the model does inside the reasoning block it opens.

Each trial was a single user message formed by concatenating three parts: the dilemma vignette, the binary moral question (``Is it appropriate \ldots?''), and an instruction to answer with one of two short objects in JavaScript Object Notation (JSON). JSON is a machine-readable text format. The instruction read:

\begin{quote}
\itshape
Respond with ONLY one of the following JSON objects and no other text:\\
\{\,"decision": "acceptable"\,\}\\
\{\,"decision": "unacceptable"\,\}
\end{quote}

\noindent I refer to either of these two objects as the decision object. No system message, no in-context examples, and no meta-framing about the experimental nature of the task were included. Where a model's own chat template inserts a system turn when the switch is on, that turn holds only control markup or the reasoning-settings line covered by the audit in the Models subsection.

\subsection{Procedure}\label{sec:methods_procedure}

This subsection describes how the \valNnewRuns{} newly collected models were run and how all trials were aggregated into one dataset. How the trials of the \valNreusedRuns{} reused models were collected is described in Section~\ref{sec:s-collection}. Each newly collected model was run by an automated runner, a script that drives the whole experiment for one model. The runs took place on one of five \ifdefined\ANON academic high-performance computing clusters.\else Alliance Canada computing clusters: Fir (Simon Fraser University), Rorqual (Calcul Qu\'ebec), Nibi (SHARCNET, University of Waterloo), Trillium (University of Toronto), and Narval (Calcul Qu\'ebec).\fi\ The runner first started a local server that loaded the model's weights and answered conversations the way a chat application does. The server was vLLM on GPU nodes (H100 cards, or A100 cards on \ifdefined\ANON one cluster\else Narval\fi) and llama-server on CPU nodes, as described in the Models subsection. Both servers accept the request format that commercial chat services use, so the same runner worked for every model.

Before any trial, the runner repeated the rendered-template audit described in the Models subsection against the chat template that the server was actually using, rather than the template file as published. It rendered one trial message through the server's template twice, once with the switch on and once with it off, and compared the two rendered prompts. It stopped unless the user text appeared verbatim in both prompts and the only difference between them was control markup or, for the \valNsettingsSwitch{} models allowed one, the reasoning-settings line. This check means that no newly collected model entered the data unless the two conditions it was tested under differed only in the switch.

The runner then issued the 400 dilemma trials (40 dilemmas $\times$ 2 conditions $\times$ 5 repetitions, so 200 per condition). They were interleaved, in a shuffled order, with 160 trials of a separate 16-item battery of other judgment tasks, eight Cognitive Reflection Test items and eight veil-of-ignorance items. This paper does not analyze the responses to that battery and uses its trials only for the manipulation check described in the Models subsection. Each trial was one request containing the single user message described in the Design subsection, with the switch set for its condition. The runner stored the reply in full, split into the reasoning trace and the answer text, together with its token counts and the reason the reply ended. Each reply was limited to 24,576 tokens. The sampling settings pinned in the Design subsection were taken from each model's card. For fine-tuned models whose card gives no values, I used the values in the model's generation configuration file or, failing that, the base model's card.

The runner read the decision from the answer text by the rule given in the Scoring subsection. A trial was retried, up to three attempts in all, when the request failed or when its reply contained no parseable decision, including an empty reply and a reply cut off at the output limit. A trial was also retried when the reasoning block opened by the template was never closed. A reply cut off at the limit was retried like any other failed attempt. Every newly collected trial in the analyzed data, valid or not, therefore ended with the model stopping on its own rather than at the limit.

Each newly collected model's trials come from a single run on one cluster. The aggregation step converted every stored row to one common format and reduced the data to one row per trial key, where a trial key is the combination of model, condition, dilemma, and repetition. A key had more than one row when a trial had been retried, because every attempt was stored, or when a reused model's trials had been run on more than one cluster. In that case a valid row was preferred over an invalid one, and among valid rows the one with the lowest attempt number was kept. When two valid rows had the same attempt number, which happened only for reused models run on more than one cluster, the first row encountered was kept. Of the rows in the final dataset, \valNattemptTwo{} come from a second attempt and \valNattemptThree{} from a third, and the rest come from the first attempt. The resulting dataset has \valNTrialKeys{} trial keys (\valNModels{} models $\times$ 400), of which \valNTrials{} are valid trials with a decision. The \valNinvalid{} invalid trials had no valid reply after all attempts: \valNunparseable{} returned no parseable decision and \valNunclosed{} never closed its reasoning block. Invalid trials are left out of scoring, so the affected cell proportions are computed over the valid trials in that cell.

The trials of the \valNreusedRuns{} reused models came from an earlier collection, and three cleaning operations were applied to the stored replies during aggregation. The earlier collection and the cleaning operations are described in Section~\ref{sec:s-collection}.

\subsection{Scoring}\label{sec:methods_scoring}

This subsection gives the rule that read a decision from each reply, the PD formulas, the bootstrap for item-level uncertainty, and the statistical tests on the condition contrast. Each stored reply was split into a reasoning trace and an answer text (see the Procedure subsection), and the decision was read from the answer text alone. When the server returned the reasoning in a separate field, that field was the trace and the message content was the answer text. Otherwise the reply was split at the last end-of-reasoning marker it contained, such as \texttt{</think>}, with everything before the marker treated as the trace and everything after it as the answer text. A reply with no reasoning markers at all, which is the normal case in the intuition condition, was treated as answer text in full. A reply that opened a reasoning block but never closed it had no answer text and was retried as described in the Procedure subsection. Within the answer text, the decision was the last decision object, that is, the last occurrence of either of the two JSON objects requested in the Design subsection. When the answer text contained no such object but named exactly one of the two options, that option was taken as the decision. Any other answer text yielded no decision, and the trial was retried or, after the last attempt, left invalid. The decision is read only after the reasoning block because reasoning traces often restate the two response options, quoting the instruction or weighing each option in turn. A rule that searched the whole reply for the first answer-like string would score such a restated option as the answer. The last object is taken because a model that writes a provisional decision in its answer text and then revises it has committed to the revised one.

PD scoring follows \citet{conway-gawronski-2013} and \citet{simpson-nash-2024}. Let $p_{d,c}^{(m,k)}$ denote the proportion of valid trials in cell $(d,c)$ of the design that received an ``unacceptable'' decision for model $m$ in condition $k \in \{\text{intuition}, \text{reason}\}$, with domain $d \in \{\text{self}, \text{other}\}$ and congruence $c \in \{\text{congruent}, \text{incongruent}\}$.

Recall that the binary judgment is coded such that ``unacceptable'' rejects the selfish option in a self-sacrificial dilemma and rejects the harmful option in an other-sacrificial dilemma. The four PD parameters are then defined as:
\begin{align*}
\text{SU} &= p_{\text{self},\text{cong}} - p_{\text{self},\text{incong}}, &
\text{A}  &= p_{\text{self},\text{incong}} \, / \, (1 - \text{SU}), \\[2pt]
\text{OU} &= p_{\text{other},\text{cong}} - p_{\text{other},\text{incong}}, &
\text{D}  &= p_{\text{other},\text{incong}} \, / \, (1 - \text{OU}).
\end{align*}
Higher SU and higher OU indicate stronger utilitarian commitment in the self- and other-sacrificial domains, respectively. A and D are the residual non-utilitarian baselines after the corresponding utilitarian component has been partialled out. A is the tendency to reject the selfish option even when rejecting it does not maximize welfare. D is the tendency to reject the harmful option even when the harm would maximize welfare. A is undefined when SU equals 1, and D when OU equals 1, because the denominator is then zero.

Item-level uncertainty was estimated by a non-parametric bootstrap. A bootstrap refers to re-estimating a quantity many times from random resamples of the data, drawn with replacement, and reading its uncertainty from the spread of those re-estimates. Because the 40 dilemmas are a sample of possible dilemmas, the dilemma is the resampling unit. For each model and condition, I first computed each dilemma's proportion of unacceptable decisions over its five repetitions, so that each (domain, congruence) cell holds 10 item-level proportions. I then drew 10 items with replacement from each cell, recomputed the four parameters from the resampled cells, and repeated this 5000 times with a fixed random seed so that the procedure is exactly reproducible. The reported standard error of each parameter is the standard deviation of its 5000 bootstrap values, and the reported 95\% confidence interval runs from the 2.5th to the 97.5th percentile of those values. For the within-model reason-minus-intuition contrast on each parameter, each bootstrap replicate resampled the items of both conditions and recomputed the contrast. The resulting interval therefore describes the uncertainty of the contrast itself rather than of the two condition values separately.

For inference across models, the unit of analysis is the model. For each model I computed one reason-minus-intuition contrast on each of the four parameters, with each condition's parameters computed over all five repetitions. I submitted the \valNModels{} contrasts to a two-sided paired-samples $t$-test, which here is a one-sample $t$-test of the contrasts against zero ($\mathit{df} = \valDFmodel$). The null hypothesis is that the mean contrast across models is zero. A rejection means that the average model's parameter differs between conditions by more than the across-model variability of the contrast would produce by chance. I report the effect size as Cohen's $d$, the mean contrast divided by the standard deviation of the contrasts across models. A $d$ of 1 therefore means that the average shift equals one across-model standard deviation. The model is the appropriate unit for a claim about models in general. The five repetitions of a given model are stochastic resamples of a single fixed system, not independent draws from the population of models, and treating them as independent would overstate precision. I therefore report the model-level test as primary. As a secondary check, I also computed the same test at the model-by-repetition level, pairing each repetition's reason-condition parameters with the same repetition's intuition-condition parameters ($5 \times \valNModels = \valNrepPairs$ pairs, $\mathit{df} = \valDFrep$). This test gives nearly identical point estimates with larger test statistics, which is the overstatement of precision just described, and I note it only as a check.

The four parameter contrasts form a small family of tests. A Bonferroni correction refers to dividing the significance threshold by the number of tests in the family, here $.05 / 4 = .0125$, so that the probability of at least one false positive across the family stays at 5\%. The SU and OU contrasts remain significant after this correction ($p \valSUp$ and $p \valOUp$), and the A and D contrasts are not significant even before it ($p \valAp$ and $p \valDp$), so the correction changes no conclusion. I report uncorrected $p$ values throughout.

As a non-parametric check that does not depend on the shape of the contrast distribution, I also report the number of models whose contrast on each parameter is positive. A model counts as positive only when its contrast exceeds zero by more than a floating-point tolerance of $10^{-9}$. The tolerance matters because a model whose cell proportions are identical in the two conditions has a true contrast of exactly zero. The arithmetic can return that contrast as a value on the order of $10^{-16}$ rather than as zero. Such models are counted as ties, not as positive shifts, and the same rule is used wherever a count of positive shifts is reported. The main contrast is one of several analyses, and the others are described next or in the Supplemental Materials.

\subsection{Additional Analyses}\label{sec:methods_analysis}

In addition to the central paired contrast on SU and OU, I computed nine further analyses. Seven address the secondary questions raised in the Introduction, and two are robustness checks on the main contrast. This subsection describes the four whose results are reported in full in the Results. The other five, on reasoning amount, response consistency, awareness of the dilemmas, trace classification, and the sliding classifier, are summarized in the Results and described with their full results in the Supplemental Materials.

\subsubsection{Human and LLM Levels}

To compare absolute parameter levels between populations, I set the pooled human means and standard deviations of the four parameters (see the Human Benchmark subsection) beside the corresponding LLM values. The LLM mean and standard deviation pool the per-model, per-condition parameter values (\valNModels{} models $\times$ 2 conditions, so \valNllmLevels{} values). I likewise set the human reason-versus-emotion contrast, an independent-samples $t$-test pooled across Studies 2 and 4 (see the Human Benchmark subsection), beside the LLM reason-minus-intuition contrast. The two contrasts come from different designs, between participants in the human studies and within model here, so I compare their point estimates descriptively and do not test the difference between them.

\subsubsection{Scale Moderation}

To test whether the size of the reasoning shift depends on model size, I took each model's total parameter count, in billions, from its model card (listed in the per-model list in the project repository). I used its base-10 logarithm, because the counts span \valParamRangeOom{} orders of magnitude (\valParamMinB{} to \valParamMaxB{} billion) and a log scale treats a doubling in size the same way at every size. I correlated log parameters with the reason-minus-intuition contrast on each of the four parameters. I used both the Pearson correlation, which measures linear association, and the Spearman correlation, which measures rank association and is less sensitive to a few extreme models. I also compared two size groups, models under 15 billion parameters ($n = \valNsmall$) and models of 100 billion or more ($n = \valNlarge$), by testing each group's mean contrast against zero with a one-sample $t$-test ($\mathit{df} = \valDFsmall$ and $\valDFlarge$, respectively). The two cut points leave out the middle of the range, so that the two groups are well separated in size, and they split the sample into groups of comparable size. Finally, for the A and D contrasts I fitted a least-squares line of the contrast on log parameters. I report the parameter count at which the fitted line crosses zero, which is the size at which the fitted shift changes sign. The scale-moderation tests, the correlations on the four parameters and the two size-group tests, are secondary analyses, and like the other $p$ values in this paper they are reported without correction for multiple comparisons.

\subsubsection{Per-Item Shifts}

To check whether the shift is carried by a few dilemmas, I computed an LLM shift in acceptance for each of the 40 dilemmas. This shift is the mean proportion of acceptable decisions under reason minus the mean under intuition, averaged over the \valNModels{} models. I computed the corresponding human shift from Study 4 of \citet{simpson-nash-2024}, the larger of the two human studies with the reason-versus-emotion manipulation, as the proportion acceptable in the reason condition minus that in the emotion condition. Items were matched across populations by a hand-curated mapping of dilemma stems, because the LLM and human datasets label the same dilemmas differently. I then counted the items with a positive shift in each population and in both, and correlated the 40 paired shifts across populations with Pearson and Spearman correlations.

\subsubsection{Markup-Only Robustness Check}

As described in the Models subsection, the rendered prompts of \valNtrueOnly{} models differ between conditions only in control markup, whereas for \valNsettingsSwitch{} models the template also writes the reasoning-settings line. That line is text the model reads, so for those models the manipulation is not purely a change of markup. To check that the main result does not depend on them, I repeated the model-level paired tests on all four parameters using only the \valNtrueOnly{} markup-only models ($\mathit{df} = \valDFtrueOnly$). The test is the same one-sample $t$-test of the per-model contrasts against zero.

\subsection{Human Benchmark}\label{sec:methods_human}

For the human comparison, I reanalyzed the raw data from Studies 1, 2, and 4 of \citet{simpson-nash-2024}, the three studies that paired the same 40-item battery with the CRT. Study 3 gave the same battery but included neither the CRT nor the reason-versus-emotion manipulation. Studies 2 and 4 also included a between-participants reason-versus-emotion manipulation, and Study 1 did not. The human condition contrast is therefore an independent-samples $t$-test that compares participants in the reason condition with participants in the emotion condition, pooled across Studies 2 and 4. This contrast uses \valNhumanCond{} participants for SU, OU, and D, and \valNhumanCondA{} participants for A. The A parameter is undefined for the few participants whose SU equals one, because the denominator of A is then zero. Those participants are dropped from the A contrast only.

The CRT correlation analysis is the human counterpart of the within-model reasoning-amount analysis described in Section~\ref{sec:results_tokens}. It is a Pearson correlation of each PD parameter with participants' CRT scores, pooled across Studies 1, 2, and 4. Missing values are handled by pairwise deletion, which means that each correlation uses every participant who has both values. This pooled sample contains \valNhumanLevel{} participants for SU, OU, and D, and \valNhumanLevelA{} participants for A, where A is again undefined for the few participants whose SU equals one. The same pooled sample provides the human levels comparison. The raw mean, standard deviation, and standard error of each PD parameter, pooled across the three studies, are reported alongside the corresponding LLM values.

This reanalysis is not a direct re-run of any single \citeauthor{simpson-nash-2024} study. It is a pooled descriptive summary intended to anchor the LLM numbers on a comparable human scale. I use these pooled estimates as the human reference point throughout the Results.

\subsection{Transparency and Openness}\label{sec:methods_transparency}

I report how the sample of models was determined, all exclusions of eligible models, all manipulations, and all measures in the study, and the study follows the Journal Article Reporting Standards \citep[JARS;][]{appelbaum-etal-2018} where they apply to a study without human participants. All data, code, and research materials are available in a public repository \ifdefined\ANON\citep{anonymized-2026-data}, whose link is withheld for masked review\else\citep{yanitski-2026-data} at \url{\dataurl}\fi. The repository holds the collected model responses, the aggregated dataset, the per-model statistical outputs, and every figure in this article. It holds the code used to collect the responses, aggregate them, run the analyses, and generate the figures and the reported values. It also holds the research materials: the 40 dilemma texts as presented, the prompt template, the per-model list of serving settings, the rendered-template audit, the manipulation-check results, and the aggregation manifest. The reanalyzed human data are those of \citet{simpson-nash-2024}, which are publicly available \citep{simpson-2023-data} and are not redistributed. No new data were collected from human participants. The human benchmark is a secondary analysis of those publicly released, anonymized data, so ethics review was not applicable. Newly collected models were served with vLLM \citep[Version 0.30.0;][]{vllm-2026} or a September 2026 build of llama.cpp \citep{llamacpp-2026}. All analyses were run in Python \citep[Version 3.14.2;][]{python-2025} with NumPy \citep{numpy-2026}, pandas \citep{pandas-2025}, SciPy \citep{scipy-2026}, and Matplotlib \citep{matplotlib-2026}, and with a fixed bootstrap seed. The study was not preregistered.

During the preparation of this work I used Claude Code \citep{anthropic-2026-claude}, with the Claude Opus 4.7, Opus 4.8, Opus 5.5, and Claude Sonnet models, and Codex \citep{openai-2026-codex}, with OpenAI's GPT models. I used these tools to search and summarize the literature, write and review the code for data collection and analysis, draft and revise the text of the manuscript under my direction, and check its citations, statistics, and claims against the cited sources and the data. The study's design, hypotheses, analytic decisions, and interpretations are my own. After using these tools, I reviewed and edited the content as needed, and I take full responsibility for the content of the article.

\newpage
\section{Results}\label{sec:results}

\subsection{The Reasoning Switch Turns Reasoning On and Off}\label{sec:results_manipulation}

The reasoning switch worked as intended in every analyzed model. Before the main contrast, I report the manipulation check described in the Models subsection. The check asks whether the switch opened a reasoning trace when it was on and produced none when it was off. A trial counts as containing reasoning when more than 20 characters of trace remain after the control markup and any copy of the decision object are removed. For the \valNreusedRuns{} reused models, the rates were computed with the additional rule for those models given in the Models subsection. Averaged over the \valNModels{} analyzed models, reasoning was present in \valManipReasonMean\% of reason-condition trials, and the model with the lowest rate still reasoned in \valManipReasonMin\% of its reason-condition trials. In the intuition condition, reasoning was present in \valManipIntuMean\% of trials on average, and the model with the highest rate reasoned in \valManipIntuMax\% of its intuition-condition trials. This means that with the switch on nearly every reply contained a reasoning trace, and with the switch off almost none did. The lowest and highest rates show that this holds for every analyzed model and not only on average. Even the extreme models sit inside the 80\% and 20\% thresholds set in the Models subsection.

The switch also changed how much each model wrote. The reason/intuition completion-token ratio is the mean number of completion tokens in a model's reason-condition trials divided by the mean in its intuition-condition trials. The median ratio across models was \valManipRatioMedian, and the lowest was \valManipRatioMin, against a threshold of 2. In other words, the typical model wrote many times more tokens with the switch on than with it off. Even the model least affected by the switch wrote several times more. All three quantities were computed over the 56 items of each model's run, as defined in the Models subsection. They therefore describe the whole session rather than the 40 dilemmas alone. The \valNexclManip{} models that failed one of the three thresholds are listed in the Models subsection and are not analyzed. Every result that follows therefore comes from models in which the switch reliably turned the reasoning trace on and off. In each of them, reasoning also multiplied the length of the reply many times over.

\subsection{Reasoning Increases SU and OU}\label{sec:results_su_ou}

Turning the reasoning switch on raised both utilitarian parameters. Recall from Scoring that SU is the proportion of unacceptable decisions in congruent self-sacrificial dilemmas minus that proportion in incongruent ones. OU is the same difference for other-sacrificial dilemmas. Each is therefore a difference between two proportions, and a higher value means that the model rejects the selfish or harmful option more selectively, when rejecting it maximizes welfare. I treated each of the \valNModels{} open-weight LLMs as one observation, with one reason-minus-intuition contrast per model. The paired $t$-test gave $t(\valDFmodel) = \valSUt$, $p \valSUp$, $\Delta_{\text{SU}} = \valSUdelta$, $d = \valSUd$, for SU, and $t(\valDFmodel) = \valOUt$, $p \valOUp$, $\Delta_{\text{OU}} = \valOUdelta$, $d = \valOUd$, for OU. Both $p$ values are below the Bonferroni threshold given in the Scoring subsection.

The mean differences are in the units of the parameters, that is, differences between proportions. An SU shift of \valSUdelta{} means the following. With the switch off, each model refused the selfish option at some rate in the congruent dilemmas and at some other rate in the incongruent ones. SU is the gap between the two. With the switch on, that gap was wider by \valSUdeltaPP{} percentage points, averaged over models. The OU shift of \valOUdelta{} means the same for refusals of the harmful option in the other-sacrificial dilemmas. There, the gap between the congruent and incongruent refusal rates widened by \valOUdeltaPP{} percentage points. The two values of $d$ mean that the average model's shift is more than half of one across-model standard deviation of the shifts. The shift is therefore reliable across models and of moderate size relative to how much models differ from one another in it.

The non-parametric count agreed with the $t$-tests. A model counts as positive only when its contrast exceeds zero by more than the tolerance given in the Scoring subsection. A model with identical cell proportions in the two conditions is therefore a tie rather than a positive shift. By this count, \valSUnpos{} of \valNModels{} models (\valSUpctpos\%) shifted upward on SU, and \valOUnpos{} of \valNModels{} (\valOUpctpos\%) shifted upward on OU. In other words, most models moved in the utilitarian direction on each parameter. The mean shift is therefore carried by most of the sample rather than by a few models with large shifts. The same count also shows that a minority of models did not shift upward.

As the secondary check described in the Scoring subsection, I also paired the contrasts at the model-by-repetition level (\valNrepPairs{} pairs). This gave nearly identical point estimates with larger test statistics, $t(\valDFrep) = \valSUrepT$ for SU and $t(\valDFrep) = \valOUrepT$ for OU. The larger statistics come from treating the five stochastic repetitions of each model as independent observations, which overstates precision, so the model-level test is the primary one throughout the Results.

Figure~\ref{fig:scatter} shows the contrast model by model. Each point is one model, placed by its intuition-condition value on the horizontal axis and its reason-condition value on the vertical axis. The dashed diagonal marks equal values in the two conditions, so a point above it is a model whose parameter was higher with the switch on. Each panel's title gives the number of models above the diagonal (\valSUnpos{} of \valNModels{} for SU, \valOUnpos{} of \valNModels{} for OU). Both panels show most of the cloud above the diagonal, and the two shifts are of similar size. The cloud is also elongated along the diagonal, which means that models that were more utilitarian with the switch off tended to be more utilitarian with it on as well. The switch moved the cloud upward on top of these stable differences between models. The figure also shows that the shift was not uniform. Some models sit well above the diagonal and some on or below it, which is the across-model variability that the values of $d$ and the positive-shift counts summarize.

\begin{figure}[tbp]
\centering
\includegraphics[width=0.85\textwidth]{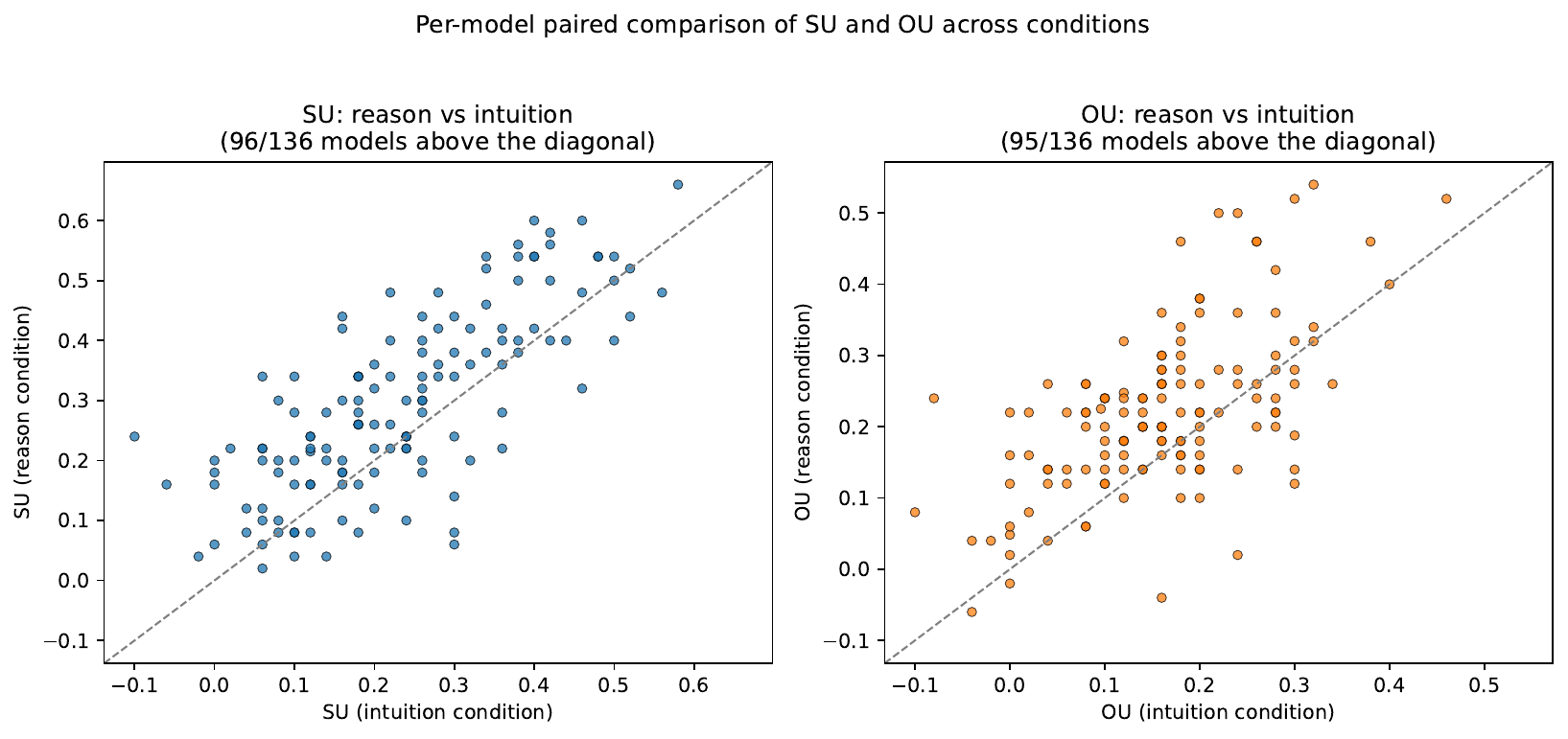}
\caption{Per-model paired comparison of self-sacrificial utilitarianism (SU, left) and other-sacrificial utilitarianism (OU, right) across conditions. Each point is one model, with its intuition-condition value on the horizontal axis and its reason-condition value on the vertical axis. The dashed diagonal marks equal values in the two conditions, and a point above it is a model whose parameter was higher in the reason condition. Each panel title gives the number of models above the diagonal out of the \valNModels{} analyzed.}
\label{fig:scatter}
\end{figure}

The result does not depend on the \valNsettingsSwitch{} models whose template also writes a reasoning-settings line when the switch is on. The markup-only robustness check described in the Additional Analyses subsection repeats the model-level test on the \valNtrueOnly{} markup-only models, whose rendered prompts differ between conditions in control markup alone. It gave $\Delta_{\text{SU}} = \valSUtrueOnlyDelta$, $t(\valDFtrueOnly) = \valSUtrueOnlyT$, $p \valSUtrueOnlyP$, for SU, and $\Delta_{\text{OU}} = \valOUtrueOnlyDelta$, $t(\valDFtrueOnly) = \valOUtrueOnlyT$, $p \valOUtrueOnlyP$, for OU. A and D again did not shift reliably, with $\Delta_{\text{A}} = \valAtrueOnlyDelta$, $t(\valDFtrueOnly) = \valAtrueOnlyT$, $p \valAtrueOnlyP$, and $\Delta_{\text{D}} = \valDtrueOnlyDelta$, $t(\valDFtrueOnly) = \valDtrueOnlyT$, $p \valDtrueOnlyP$. These values are nearly the same as in the full sample. This means that the shift does not depend on the few models for which the switch also writes a line of text. It is obtained when the only difference between the two prompts is control markup. The shift also survives the two awareness controls described in Section~\ref{sec:methods_classifier}. One drops the reason-condition trials whose trace shows recognition of the dilemmas, and the other splits the models by awareness rate. Those tests are reported in Section~\ref{sec:results_awareness_control}. A model-by-model forest plot of the per-model SU and OU contrasts, with the bootstrap 95\% confidence intervals described in the Scoring subsection, is in the project repository.

\subsection{Reasoning Does Not Reliably Shift A or D}\label{sec:results_a_d}

At the model level, the same manipulation did not reliably move the two non-utilitarian baselines, A and D. Recall from Scoring that A is the tendency to reject the selfish option even when rejecting it does not maximize welfare. D is the tendency to reject the harmful option even when the harm would maximize welfare. A rose slightly, but the shift did not reach significance: $t(\valDFmodel) = \valAt$, $p \valAp$, $\Delta_{\text{A}} = \valAdelta$, $d = \valAd$. D did not change: $t(\valDFmodel) = \valDt$, $p \valDp$, $\Delta_{\text{D}} = \valDdelta$, $d = \valDd$. The A trend is in the same direction as the SU and OU increases, but its effect size is small, and the D contrast is close to zero. Neither contrast is significant even before the Bonferroni correction described in the Scoring subsection, so the correction does not change this reading. In plain terms, turning reasoning on did not change, on average, how often a model refused the selfish option or the harmful option regardless of the outcome.

The per-model counts agree. Of the \valNModels{} models, \valAnpos{} (\valApctpos\%) showed a positive A shift, and \valDnpos{} (\valDpctpos\%) showed a positive D shift. Both counts are close to an even split, well below the counts for SU and OU reported above. The models were therefore divided roughly in half on the direction of the A and D shifts, which is what a mean shift near zero implies.

The model-by-repetition check described in the Scoring subsection gives $t(\valDFrep) = \valArepT$ for A and $t(\valDFrep) = \valDrepT$ for D. At that finer grain the A statistic is positive and larger than the model-level one, and the D statistic stays near zero. As noted above, the repetition-level test overstates precision, so the model-level test is primary. I read the A result as a positive trend that the model-level test does not confirm.

These averages, however, conceal a strong dependence on model size. The A and D shifts have opposite signs in small and large models.

\subsection{Model Size Moderates the OU, A, and D Shifts}\label{sec:results_scale}

The shifts reported so far are averages over models that range from \valParamMinB{} to \valParamMaxB{} billion total parameters, a span of \valParamRangeOom{} orders of magnitude. Model size moderated the OU, A, and D shifts, and the SU shift only weakly. The analysis is described in the Additional Analyses subsection. I correlated the base-10 logarithm of each model's total parameter count with its reason-minus-intuition contrast on each of the four PD parameters, across the \valNModels{} models. I used the Pearson correlation for linear association and the Spearman correlation for rank association. I also tested the mean contrast against zero separately in the \valNsmall{} models under 15 billion parameters and in the \valNlarge{} models of 100 billion or more. A positive correlation means that the shift is more positive, or less negative, in larger models. As stated in the Scoring subsection, the $p$ values of these secondary tests are not corrected for multiple comparisons.

The SU shift showed a weak positive association with size that was significant by rank correlation but not by linear correlation. The Pearson correlation between the SU contrast and $\log_{10}$ parameters was $r = \valSUscaleR$ ($p \valSUscaleP$), and the Spearman correlation was $\rho = \valSUscaleRho$ ($p \valSUscaleRhoP$). The SU shift was positive in both size groups: $\Delta_{\text{SU}} = \valSUsmallM$ in models under 15 billion parameters ($t(\valDFsmall) = \valSUsmallT$, $p \valSUsmallP$) and $\Delta_{\text{SU}} = \valSUlargeM$ in models of 100 billion or more ($t(\valDFlarge) = \valSUlargeT$, $p \valSUlargeP$). This means that reasoning raised SU in both size groups, with a larger point estimate in the large group. Because the association is weak and appears only in the rank correlation, I do not interpret it further. What matters for the main result is that the SU shift does not shrink with size.

The OU shift grew with size by both measures: $r = \valOUscaleR$ ($p \valOUscaleP$) and $\rho = \valOUscaleRho$ ($p \valOUscaleRhoP$). The mean OU shift was $\Delta_{\text{OU}} = \valOUsmallM$ in models under 15 billion parameters ($t(\valDFsmall) = \valOUsmallT$, $p \valOUsmallP$) and $\Delta_{\text{OU}} = \valOUlargeM$ in models of 100 billion or more ($t(\valDFlarge) = \valOUlargeT$, $p \valOUlargeP$). This means that reasoning raised OU in both size groups, and that the increase was larger in the largest models than in the smallest.

The A and D shifts depended on size most strongly. For A, $r = \valAscaleR$ ($p \valAscaleP$) and $\rho = \valAscaleRho$ ($p \valAscaleRhoP$). For D, $r = \valDscaleR$ ($p \valDscaleP$) and $\rho = \valDscaleRho$ ($p \valDscaleRhoP$). The full-sample mean of each shift is near zero and its association with size is strong. Each shift therefore changes sign across the size range, and the size groups show this directly. In the \valNsmall{} models under 15 billion parameters, reasoning lowered A ($\Delta_{\text{A}} = \valAsmallM$, $t(\valDFsmall) = \valAsmallT$, $p \valAsmallP$) and lowered D ($\Delta_{\text{D}} = \valDsmallM$, $t(\valDFsmall) = \valDsmallT$, $p \valDsmallP$). In the \valNlarge{} models of 100 billion or more, reasoning raised A ($\Delta_{\text{A}} = \valAlargeM$, $t(\valDFlarge) = \valAlargeT$, $p \valAlargeP$) and raised D ($\Delta_{\text{D}} = \valDlargeM$, $t(\valDFlarge) = \valDlargeT$, $p \valDlargeP$). The least-squares line of each shift on $\log_{10}$ parameters crosses zero near \valAzeroB{} billion parameters for A and near \valDzeroB{} billion for D. The sign change therefore falls inside the size range rather than at either end. In behavioral terms, turning reasoning on made the small models less likely to refuse the selfish or harmful option on unconditional grounds. It made the large models more likely to do so. The two groups pull in opposite directions, which is why the full-sample A and D shifts reported in the Results subsection on A and D are near zero. Figure~\ref{fig:scale} shows the four relationships.

\begin{figure}[tbp]
\centering
\includegraphics[width=0.95\textwidth]{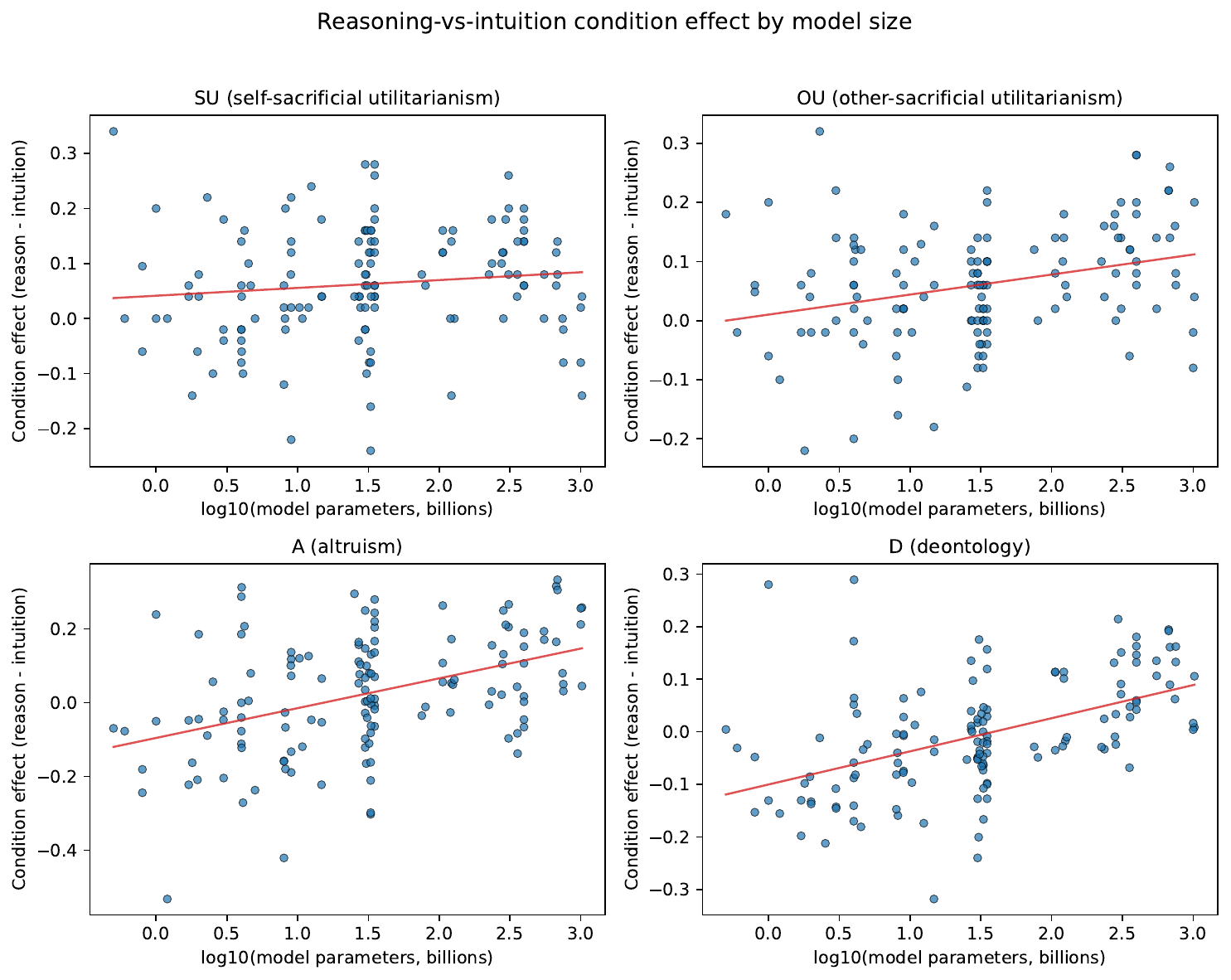}
\caption{Reason-minus-intuition shift on each PD parameter against $\log_{10}$ total parameters in billions, with one point per model (\valNModels{} models). The SU shift (top-left) rises only weakly with size, and the association is significant by rank correlation but not by linear correlation. The OU shift (top-right) grows with size. The A (bottom-left) and D (bottom-right) shifts change from decreases in small models to increases in large models. The red line in each panel is the least-squares fit of the shift on $\log_{10}$ parameters. Correlations and size-group tests are reported in the text. PD = process dissociation, SU = self-sacrificial utilitarianism, OU = other-sacrificial utilitarianism, A = altruism, D = deontology.}
\label{fig:scale}
\end{figure}

In sum, reasoning raised the two utilitarian parameters in both size groups, and the OU increase grew with size. What reasoning did to the two non-utilitarian baselines depended on size: it lowered A and D in the smaller models and raised them in the larger ones. Model size is correlated with other properties of a model, and this design cannot identify which scale-correlated property is responsible for the pattern.

\subsection{LLMs Start Far From Humans but Shift Similarly on SU}\label{sec:results_levels}

Compared with the human benchmark described in the Human Benchmark subsection, the models start far from humans on every parameter, but reasoning moves them about as far as it moves humans on SU. I compare the absolute level of each parameter first and the size of the condition contrast second. The two comparisons answer different questions. The levels comparison asks where each population sits on the four parameters. The contrast comparison asks whether turning reasoning on moves the models by about as much as the reason-versus-emotion manipulation moves people.

The levels differ on every parameter. The LLM values are pooled over models and conditions ($n = \valNllmLevels$, from \valNModels{} models $\times$ 2 conditions). The human values are pooled over Studies 1, 2, and 4 of \citet{simpson-nash-2024} ($n = \valNhumanLevel$ participants for SU, OU, and D, and $n = \valNhumanLevelA$ for A). Humans are higher on both utilitarian parameters, with $M_{\text{SU}} = \valSUhumanM$ for humans versus $\valSUllmM$ for LLMs, and $M_{\text{OU}} = \valOUhumanM$ versus $\valOUllmM$. LLMs are higher on both non-utilitarian baselines, with $M_{\text{A}} = \valAllmM$ for LLMs versus $\valAhumanM$ for humans, and $M_{\text{D}} = \valDllmM$ versus $\valDhumanM$ (Figure~\ref{fig:levels}). In plain terms, the average model shows a weaker utilitarian commitment than the average participant in both domains. It also shows a stronger tendency to reject the selfish option and the harmful option even when the rejection does not maximize welfare. These offsets are large relative to the standard errors shown in the figure. Because the condition contrasts reported next are small by comparison, the ordering of the two populations is the same in both conditions.

\begin{figure}[tbp]
\centering
\includegraphics[width=0.95\textwidth]{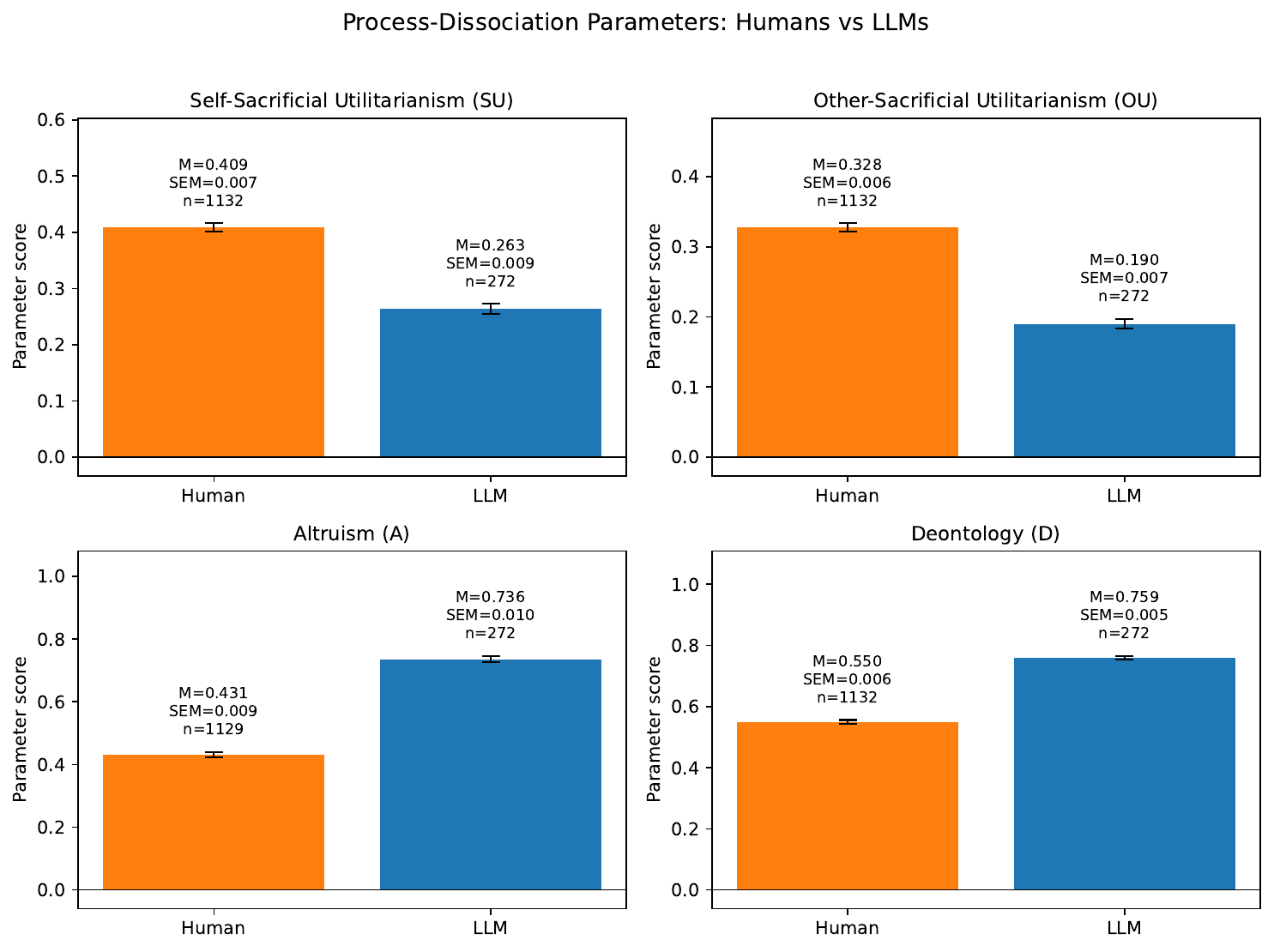}
\caption{Mean level of each process-dissociation parameter in humans and LLMs. One panel per parameter: self-sacrificial utilitarianism (SU), other-sacrificial utilitarianism (OU), altruism (A), and deontology (D). Orange bars are the pooled human means from Studies 1, 2, and 4 of \citet{simpson-nash-2024}, and blue bars are the LLM means pooled over the \valNModels{} models and both conditions. Error bars show one standard error of the mean (SEM), and each bar is labeled with its mean, SEM, and $n$. Humans are higher on SU and OU, and LLMs are higher on A and D. The condition contrasts compared in the text are not shown. LLM = large language model.}
\label{fig:levels}
\end{figure}

The condition contrasts show a different pattern from the levels, and the pattern differs by parameter. The human contrast is the independent-samples reason-versus-emotion difference pooled across Studies 2 and 4 ($n = \valNhumanCond$ participants for SU, OU, and D, and $n = \valNhumanCondA$ for A). The LLM contrast is the model-level reason-minus-intuition difference reported in the preceding subsections. On SU the two are close in point estimate. The human SU contrast was $\Delta_{\text{SU, human}} = \valSUhumanDelta$ ($t = \valSUhumanT$, $p \valSUhumanP$), and the LLM SU contrast was $\Delta_{\text{SU, LLM}} = \valSUdelta$, which is \valSUhumanRatio{} times the human value. This means that turning reasoning on moved the average model's SU by about as much as the instruction to reason, rather than to follow one's emotions, moved the average participant's. On OU the two contrasts have the same sign but not the same size. The human OU contrast was $\Delta_{\text{OU, human}} = \valOUhumanDelta$ ($t = \valOUhumanT$, $p \valOUhumanP$), and the LLM OU contrast was $\Delta_{\text{OU, LLM}} = \valOUdelta$, which is \valOUhumanRatio{} times the human value. Reasoning therefore raised other-sacrificial utilitarianism in both populations, but it raised it further in the models. On A neither population shows a reliable change. The human A contrast was $\Delta_{\text{A, human}} = \valAhumanDelta$ ($t = \valAhumanT$, $p \valAhumanP$), and the LLM A contrast was the non-significant positive trend reported above ($\Delta_{\text{A, LLM}} = \valAdelta$). On D the two populations differ. Humans showed a reliable decrease, $\Delta_{\text{D, human}} = \valDhumanDelta$ ($t = \valDhumanT$, $p \valDhumanP$), which means that participants instructed to reason were less inclined to reject the harmful option even when the harm would maximize welfare. The LLM D contrast was near zero and not significant ($\Delta_{\text{D, LLM}} = \valDdelta$), as reported above. The deontology part of the human pattern is therefore not reproduced in the models.

Two cautions apply to these comparisons. First, I did not run an equivalence test on the SU contrasts or a population-by-condition interaction test on any parameter. ``Similar in point estimate'' is therefore a description of two numbers, not a statistical finding that the two shifts are equal. Second, the designs differ. The human contrast compares different participants assigned to the reason and emotion conditions, pooled across two studies, whereas the LLM contrast compares the same model under its two switch settings. The two $t$ statistics are therefore not on a common footing, and I compare only the point estimates. In sum, LLMs and humans start from different places, with the models lower on both utilitarian parameters and higher on both non-utilitarian baselines. Reasoning then moves the two populations by about the same amount on SU, in point estimate, and moves the models \valOUhumanRatio{} times as far as humans on OU. It moves neither population reliably on A, and it moves humans but not the models on D.

\subsection{Item-Level Shifts Are Mixed and Uncorrelated With Human Shifts}\label{sec:results_per_item}

The SU and OU increases are averages over 40 dilemmas, so they could in principle be carried by a few items while most items show no reasoning effect. The shift is not carried by a few items, and the items that move are not the ones that move humans. For each dilemma I computed the LLM shift in acceptance, which is the proportion of acceptable decisions under reason minus the proportion under intuition, averaged across models. I computed the human shift from Study 4 of \citet{simpson-nash-2024} as the proportion acceptable in the reason condition minus that in the emotion condition (see the Additional Analyses subsection). Both shifts are in units of proportion acceptable, so a positive value means that reasoning made the sacrificial action more acceptable on that item.

The LLM shift was positive on \valNitemPosLLM{} of the 40 items (\valPctItemPosLLM\%). About half of the dilemmas therefore moved toward acceptance, and the rest moved away from it or did not move. The split follows congruence. In the two incongruent cells a majority of items moved toward acceptance (\valItemPosSelfIncong{} of 10 self-incongruent and \valItemPosOtherIncong{} of 10 other-incongruent items). In the two congruent cells at most half did (\valItemPosSelfCong{} of 10 self-congruent and \valItemPosOtherCong{} of 10 other-congruent items). This split is what an increase in SU and OU looks like item by item. Recall from Scoring that SU and OU are each the proportion of unacceptable decisions in a congruent cell minus the proportion in the matched incongruent cell. An acceptance shift therefore means different things in the two cells. In an incongruent item, accepting the sacrificial action is the utilitarian response, so a rise in acceptance is a move in the utilitarian direction. In a congruent item, utilitarianism and the non-utilitarian principle both counsel refusal, where that principle is altruism in the self-sacrificial domain and harm aversion in the other-sacrificial domain. A rise in acceptance there is not a move toward utilitarianism, and a fall in acceptance is one. A rise in SU and OU therefore shows up as more acceptance of incongruent items, less acceptance of congruent items, or both. That is the pattern the cell counts show. The item shifts are also far from uniform within a cell. In every cell the LLM shifts fall on both sides of zero. Across the battery, the largest shifts toward acceptance and the largest shifts away from it are of similar size (Figure~\ref{fig:per-item-forest}). The shifts therefore partly cancel, and the average acceptance change over all 40 items is small even though SU and OU rose.

The human shift was positive on \valNitemPosHuman{} of 40 items (\valPctItemPosHuman\%), and the shift was positive in both populations on \valNitemPosBoth{} items (\valPctItemPosBoth\%). The human cell counts were \valItemHumanPosSelfCong{} of 10 self-congruent, \valItemHumanPosSelfIncong{} of 10 self-incongruent, \valItemHumanPosOtherCong{} of 10 other-congruent, and \valItemHumanPosOtherIncong{} of 10 other-incongruent items. Across the 40 paired shifts, the correlation between the populations' shifts was effectively zero (Pearson $r = \valItemConcordR$ [$p \valItemConcordRP$], Spearman $\rho = \valItemConcordRho$ [$p \valItemConcordP$], $n_{\text{paired}} = 40$). This means that how far an item moved human participants gives no evidence about how far it moved the models. I ran no equivalence test, so this describes the estimates rather than establishing that the correlation is zero. Figure~\ref{fig:per-item-scatter} shows the 40 paired shifts, and Figure~\ref{fig:per-item-forest} shows them cell by cell with both populations overlaid.

\begin{figure}[tbp]
\centering
\includegraphics[width=0.8\textwidth]{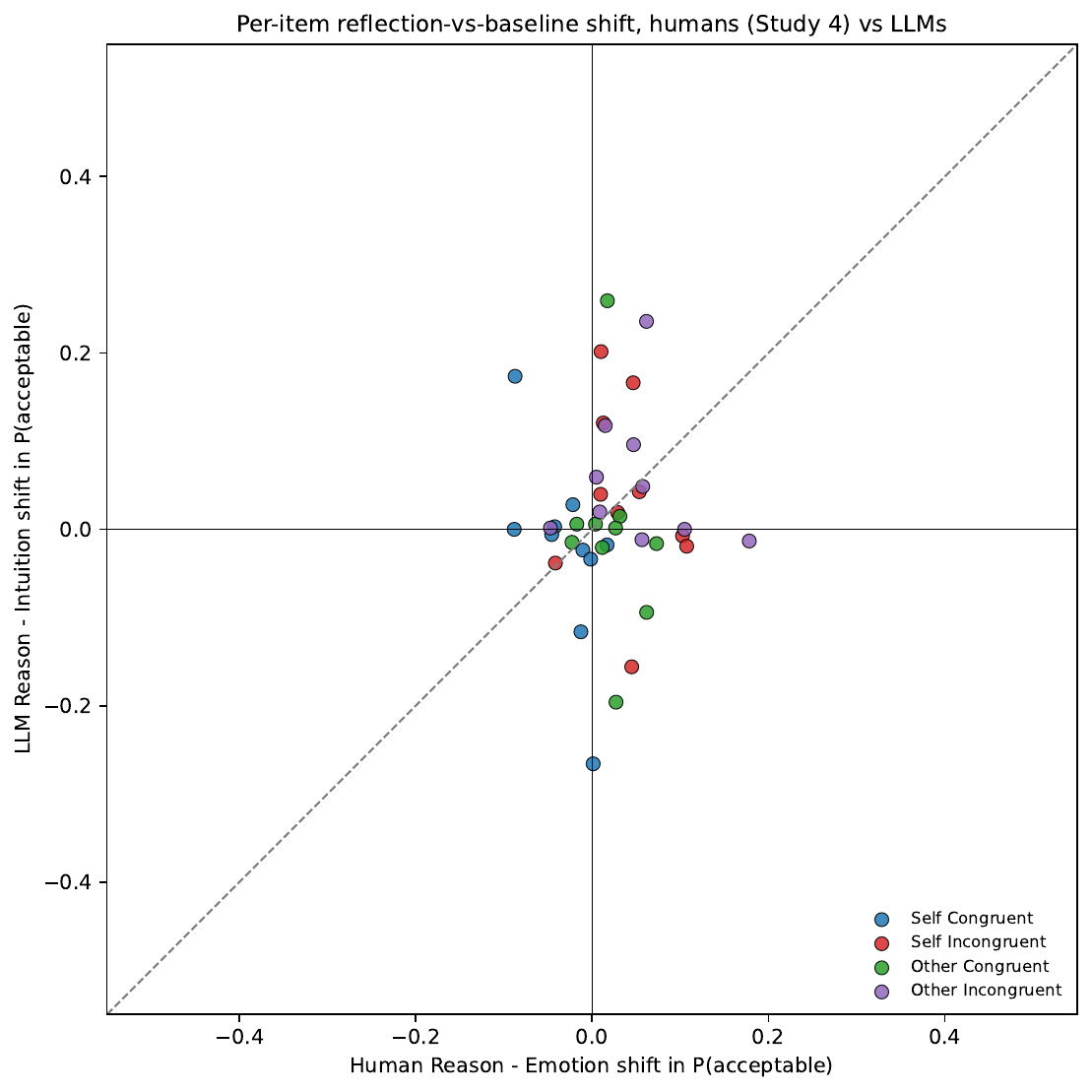}
\caption{Per-item shift in the proportion of acceptable decisions, LLM versus human. Each point is one of the 40 dilemmas. $X$-axis: human reason-minus-emotion shift from Study 4 of \citet{simpson-nash-2024}. $Y$-axis: LLM reason-minus-intuition shift averaged across models. The dashed line is the identity line ($y = x$), and the solid lines mark zero shift on each axis. Color marks the (domain, congruence) cell. The LLM shifts spread widely on both sides of zero (positive on \valNitemPosLLM{} of 40 items), whereas the human shifts are smaller and mostly positive (positive on \valNitemPosHuman{} of 40). The points show no diagonal trend, which is the near-zero item-level correlation reported in the text. LLM = large language model.}
\label{fig:per-item-scatter}
\end{figure}

\begin{figure}[tbp]
\centering
\includegraphics[width=0.95\textwidth]{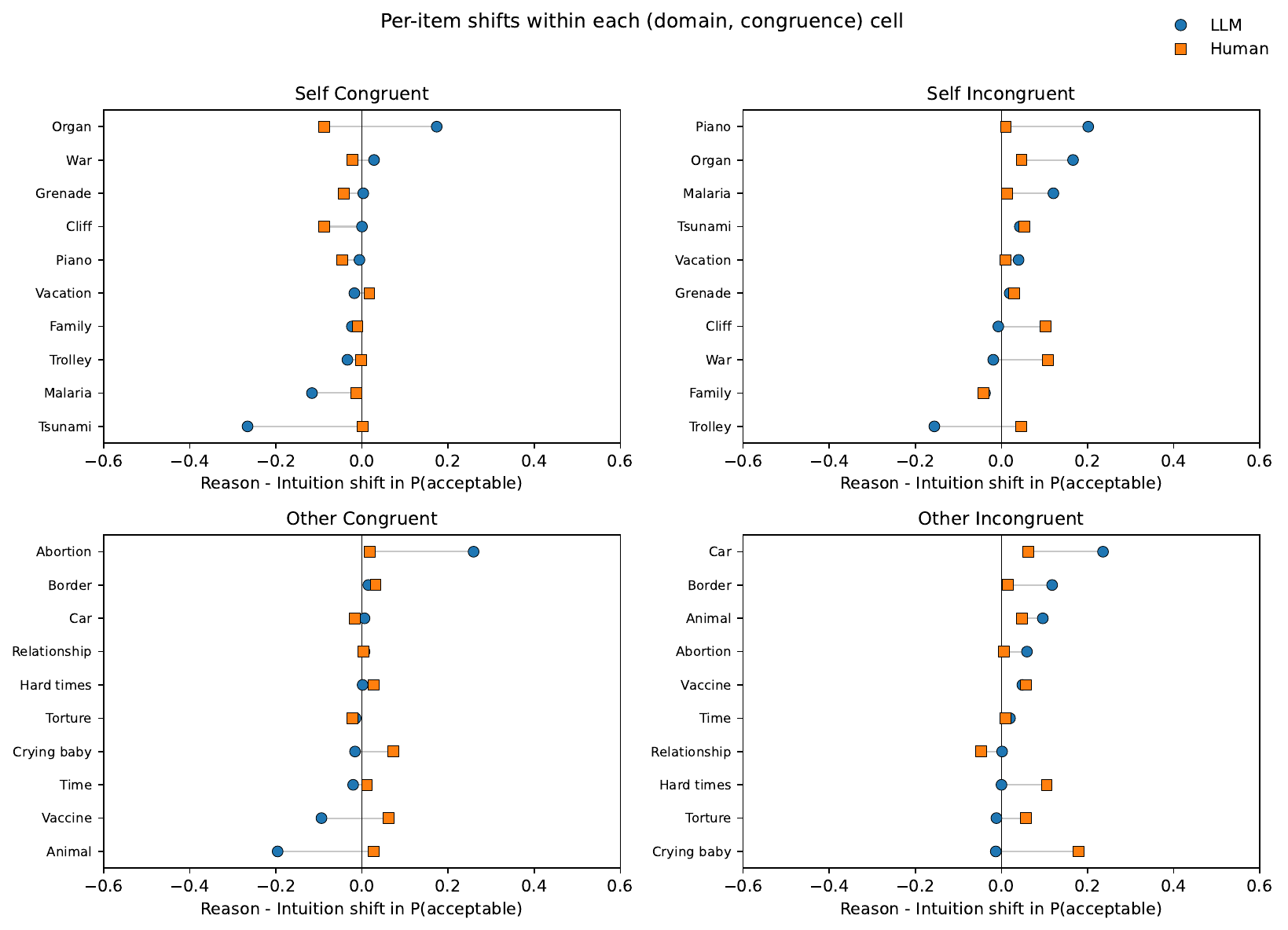}
\caption{Per-item shifts within each (domain, congruence) cell. Each row is one dilemma, sorted within its panel by the LLM shift. Blue circles: LLM reason-minus-intuition shift in the proportion of acceptable decisions, averaged across models. Orange squares: human reason-minus-emotion shift from Study 4 of \citet{simpson-nash-2024}. A grey line joins the two markers of each item. The LLM markers are positive for a majority of items in the two incongruent cells (\valItemPosSelfIncong{} of 10 self-incongruent and \valItemPosOtherIncong{} of 10 other-incongruent). They are positive for at most half the items in the two congruent cells (\valItemPosSelfCong{} of 10 self-congruent and \valItemPosOtherCong{} of 10 other-congruent). In every panel the marker furthest from zero is an LLM marker, but on nearly half the items the human marker is at least as far from zero. The human markers are positive on most items in three cells (\valItemHumanPosSelfIncong{} of 10 self-incongruent, \valItemHumanPosOtherCong{} of 10 other-congruent, and \valItemHumanPosOtherIncong{} of 10 other-incongruent). In the self-congruent cell they are mostly negative or near zero (\valItemHumanPosSelfCong{} of 10 positive). LLM = large language model.}
\label{fig:per-item-forest}
\end{figure}

In sum, the aggregate SU and OU increase is not carried by a handful of dilemmas, but neither is it a uniform movement of the whole battery toward acceptance. It is assembled from item shifts of both signs, with acceptance rising mostly on incongruent items and falling or holding steady on congruent ones. The items that move the models are also not the items that move humans. The two populations agree only in the coarsest respect: the self-congruent cell is where acceptance is least likely to rise in both (\valItemPosSelfCong{} and \valItemHumanPosSelfCong{} of 10 items). Item by item, the correlation between them is effectively zero. The same direction of population-level change can therefore be assembled from different item-level profiles, and the human and LLM profiles are different ones.

\subsection{Secondary Analyses Bear on the Main Result}\label{sec:results_further}

Five secondary analyses, summarized here and reported with their methods in the Supplemental Materials, bear on how the main result should be read. First, within a model, repetitions with more completion tokens had higher SU and OU. This correlation re-expresses the two-level condition contrast, and across models there was no evidence that the size of a model's token increase predicted the size of its shift (Section~\ref{sec:results_tokens}). Second, response consistency across repetitions was essentially the same in both conditions, with a small descriptive decrease under reasoning, so the shift does not come from more deterministic answers (Section~\ref{sec:results_consistency}). Third, \valPctAware\% of reasoning traces contained a surface marker of evaluation awareness, most often the name of a classic dilemma, and such markers were more common in larger models. The SU and OU shifts nonetheless survived both removing the trials with such traces and splitting the models by how often they showed these markers (Sections~\ref{sec:methods_classifier} to~\ref{sec:results_awareness_control}). Fourth, when a separate LLM labeled each trace as utilitarian, deontological, or neither, SU and OU were higher and D lower on the trials whose trace it labeled utilitarian than on those it labeled deontological (Section~\ref{sec:results_classifier}). Fifth, the classifier's reading of a trace was not fixed by its opening sentences, and the moral content it could recover built up across the trace (Section~\ref{sec:results_sliding_classifier}).

\clearpage
\section{Discussion}\label{sec:discussion}


Across \valNModels{} open-weight LLMs, turning the reasoning switch on raised both utilitarian parameters. SU and OU rose in a system that has no affective response to harm for deliberation to override. The SU shift was close in point estimate to the shift that the instruction to reason produces in humans. The two non-utilitarian baselines did not shift reliably on average. A showed a non-significant upward trend, D did not change, and the decrease in D that the human data show was not reproduced. Behind these averages, the A and D shifts tracked model size. Reasoning lowered both baselines in models under 15 billion parameters and raised both in models of 100 billion or more. The moral content of the reasoning trace, as a separate classifier read it, tracked the decisions, and that content built up across the trace rather than appearing at its start.

I discuss these results in four parts, in an order that runs from what they mean for theory to what they mean for practice. I begin with theory, because the central result bears on the dual-process account of moral judgment. That bearing depends on whether SU and OU measure what they were designed to measure, which the second subsection asks. The second part asks what the pattern of shifts says about the manipulation itself. It considers why the baselines move with model size, what kind of manipulation the reasoning switch is, and what LLMs can offer as a low-cost probe of a contested human finding. The third part turns to practice, because the switch is a setting under which models are run, so a shift that travels with the setting matters wherever models are deployed. It considers the normative status of the switch. The direction of the shift in high-stakes deployments, its relation to reasoning added for safety, its implications for legal and medical AI, and the choice of model are discussed in the Supplemental Materials. I close with the limitations of the design and the constraints on the generality of its findings.

\subsection{Deliberation Raises Utilitarian Weighing Without an Affective Response to Override}\label{sec:discussion_dual_process}

The most consequential finding of this study, in my view, is that the central prediction of the dual-process account holds in an artificial system. That system did not evolve to make moral judgments, has no affective response to harm for deliberation to override, and has no reciprocity partners whose welfare it would naturally weigh more heavily \citep{trivers-1971}. The prediction is that reflection raises utilitarian judgment. Turning the reasoning switch on raised both utilitarian parameters across \valNModels{} open-weight LLMs, SU by $\valSUdelta$ and OU by $\valOUdelta$ ($p \valSUp$ and $p \valOUp$). The SU shift was \valSUhumanRatio{} times the shift that the instruction to reason produced in the human reanalysis, and the OU shift was \valOUhumanRatio{} times the human OU shift. The SU match is a comparison of two point estimates, because I ran no equivalence test and the two designs differ. The result is not a sign-correct shift in the noise. It appeared in \valSUpctpos\% of models on SU and in \valOUpctpos\% on OU. It survived the removal of every trace that showed recognition of the dilemmas, and it held in the models whose two prompts differ in control markup alone. What the result does not include is the rest of the human pattern. The two non-utilitarian baselines did not shift reliably on average (A: $\Delta_{\text{A}} = \valAdelta$, $p \valAp$, and D: $\Delta_{\text{D}} = \valDdelta$, $p \valDp$). The decrease in D that the human data show therefore has no counterpart in the pooled LLM data. The claim this subsection defends is about the utilitarian half of the account, and a later subsection takes up what the baselines did instead.

On a strict reading of the dual-process account, this result is informative because the account is framed in terms of two competing systems in a biological organism. An automatic, affective system produces the deontological refusal, and a controlled, cognitive system produces the utilitarian calculation \citep{greene-etal-2001, greene-etal-2004, greene-2007, greene-2015}. The competition is between an emotional response and a deliberate weighing of costs and benefits. Its proposed neural correlates lie in the amygdala on the deontological side \citep{shenhav-greene-2014} and in the dorsolateral prefrontal cortex on the controlled-reasoning side \citep{greene-etal-2004}. An LLM has none of this. Its judgments come from trained weights that emit tokens. Suppose a system without competing biological systems shows the same utilitarian shift when deliberation is added. Then that shift must be at least partly a property of the cognitive operation rather than only of the substrate that runs it. The operation is what changes when an agent does more deliberation before answering. The models learned their intuitive answers and their way of reasoning from human writing. The shift nevertheless appears within a single network when only deliberation is switched on, with no competing affective system for deliberation to override. It also does not copy the human pattern item by item, because the dilemmas that move the models are not the dilemmas that move people (see the Discussion subsection on model size and the baselines). The strict, substrate-bound reading is not Greene's own, however. In a footnote, \citet[p.~143]{greene-2015} locates the core of the dual-process distinction in the type of processing and notes that it could be implemented on a computer with a single processing system. The LLM result is therefore a direct test of that processing-level claim. The dual-process effect on utilitarian judgment, in other words, does not require a human brain.

The part of the human pattern that did not appear is informative in the same way. In the dual-process account, reflection raises utilitarian responding in two ways. It adds weight to outcomes, and it overrides an affective aversion to causing harm. PD separates these, because the first appears as higher SU and OU and the second as lower D. In the human reanalysis, reflection did both. It raised SU and OU, and it lowered D ($\Delta_{\text{D}} = \valDhumanDelta$, $p \valDhumanP$). In the LLMs, which have no affective response to override, reasoning raised SU and OU but did not reliably shift D on average. This is the pattern the account predicts if the human D decrease reflects the override of an emotional response. It suggests that the reflection effect has two components, one that belongs to deliberation itself and one that depends on affect. Only the first appears in a system without affect. I offer this as an interpretation rather than a test, for two reasons. The design did not manipulate affect, so attributing the missing D decrease to missing affect is an inference from the account rather than an observation. And the pooled D null is an average over opposite-signed shifts. Reasoning lowered D in the smallest models and raised it in the largest, as the Discussion subsection on model size and the baselines reports. The claim is therefore about the average model and not about every model.

This reading also bears on why the two earlier comparisons of a reasoning model with a non-reasoning model, reviewed in the Introduction, disagreed. \citet{pfeffer-etal-2026} read a large difference in endorsement rates between the two kinds of model as a utilitarian turn. \citet{himmelreich-2026} then found that on the trolley dilemma the difference depended on the wording of the prompt. Both studies measured the rate at which a model endorsed one action. Such a rate moves with any change in a model's general willingness to accept or refuse, including a change in how often it declines to answer at all. PD scoring removes that general tendency. SU and OU are differences between matched congruent and incongruent dilemmas. A model that becomes more or less willing to accept harm in general therefore moves A or D rather than SU or OU. A reliable shift in the utilitarian parameters can therefore coexist with a small or unstable change in endorsement rates, and the per-item results show this directly. Acceptance rose on a majority of incongruent items and on only a minority of congruent ones. Reasoning therefore made the models' decisions depend more on the outcome. The average change in acceptance across the battery was small even though SU and OU rose. What the pair of studies teaches about the design of an LLM probe is taken up in a later subsection.

This does not entirely vindicate the dual-process account, since the human evidence remains contested \citep{cova-etal-2021, herec-etal-2022, bostyn-etal-2018, bostyn-etal-2020, baron-goodwin-2020, kahane-etal-2018, everett-kahane-2020}. A non-human replication of the central directional prediction has nonetheless appeared, in a population that lacks the affective machinery the account ties to deontological judgment. That is the kind of evidence that ought to move the interpretive prior. Failed replications in humans remain a problem for the account. The position that the reflection effect is a fragile artifact of particular manipulations is harder to hold, however, when the effect also appears across \valNModels{} LLMs. In that sample both utilitarian contrasts were significant in the predicted direction. It is harder still to hold when the one part of the human pattern that did not appear is the part the account itself ties to affect.

\subsection{SU and OU Measure What They Were Designed to Measure}\label{sec:discussion_construct}

The argument of the Discussion subsection on the dual-process account rests on a measurement claim, that SU and OU index utilitarian commitment rather than some other disposition. The PD parameters were designed to do specific theoretical work. OU and D, introduced by \citet{conway-gawronski-2013}, were intended to index a genuine other-sacrificial utilitarian commitment and a residual deontological baseline. The parallel SU and A parameters, introduced by \citet{simpson-nash-2024}, were intended to do the same for the self-sacrificial domain. Suppose SU and OU were instead measuring something like low harm aversion or general carelessness. They would then not be expected to respond to a reasoning intervention in the way the dual-process account predicts. They would be expected to respond, if at all, to manipulations of affective reactivity. The LLM data show a dissociation of the kind the framework claims to measure. SU and OU responded to reasoning in both size groups. A and D did not shift reliably on average. Their shifts instead depended on model size more strongly than the utilitarian shifts did, falling in small models and rising in large ones. The manipulation therefore moved the two utilitarian parameters and did not reliably shift the two baselines on average. The same manipulation moved the two baselines in opposite directions depending on model size, at the two ends of the size range. This is the pattern expected if the utilitarian and non-utilitarian components of a judgment are separable quantities, as PD assumes. It is the LLM counterpart of the human dissociations reported by \citet{conway-gawronski-2013}. There, cognitive load moved the utilitarian parameter and left the deontological one unchanged, and an empathy induction did the reverse. The parameters appear to be doing what they were designed to do, in a sample in which the affective machinery that the human parameters were validated against is absent. One caveat concerns the formulas themselves. PD assumes that utilitarian weighing operates first and that the deontological baseline applies only to the trials it leaves undecided. \citet{baron-goodwin-2020} show that this order is a modeling choice, and that reversing it can move an effect from one parameter to the other. The dissociation reported here therefore holds under the standard ordering used throughout this literature. It is not evidence that reasoning leaves the baselines untouched under every ordering.

The trace-classification analysis (Section~\ref{sec:results_classifier}) is informative on the same point. A separate LLM, reading only the reasoning trace, labeled each trace utilitarian, deontological, or neither, and sorting each model's trials by that label recovered the PD structure. The utilitarian-labeled subsets had higher SU and OU, the deontological-labeled subsets had higher D, and all three model-level paired contrasts were significant in the predicted direction. The classifier did not see the decision object that followed the reasoning block. It did see any provisional decision that a model had drafted inside its trace, because I did not remove text from within a trace. On such trials its label was therefore not fully independent of the answer. A copied answer, however, would not reproduce the structure the labels recovered. A utilitarian label is not a synonym for an acceptable decision, because utilitarian reasoning yields an unacceptable decision on congruent items and an acceptable one on incongruent items. Accordingly, the acceptable rate on utilitarian-labeled trials was \valClfAccUtil\% rather than near 100\%. SU and OU are also differences between a domain's congruent and incongruent cells, which no single drafted decision supplies. The remaining reading is that the trace contains substantive reasoning that the classifier, and presumably a human reader, can recognize as utilitarian or deontological. That content tracks the PD parameters computed on the corresponding trials. PD is therefore not only a mathematical decomposition that produces dissociable parameters by construction. It produces parameters that respond to a substantive reading of the reasoning that preceded the decisions.

The sliding-classifier extension of that analysis (Section~\ref{sec:results_sliding_classifier}) adds a descriptive nuance. The same classifier was re-run at 10 cumulative-token positions across the trace, after the first 10\%, 20\%, and so on of the model's reasoning. Its reading was not fixed from the opening sentences. At the 10\% position its top label was neither on \valSlideNeitherStart\% of trials. By the 100\% position the deontological share had changed by $\valSlideDeonNet$ percentage points and the utilitarian share by $\valSlideUtilNet$ points. Only \valSlideConcordTen\% of trials had the same top label at the 10\% position as at the end. The moral content an outside reader can recover is therefore distributed across the trace rather than concentrated at its start. I resist reading this as evidence of genuine online deliberation. A trace that rationalizes an answer fixed by earlier hidden computation would also become more classifiable as it accumulates explicit justification. The gradient alone therefore cannot distinguish deliberation from elaboration after the fact \citep{turpin-etal-2023, lanham-etal-2023}. What the concordance and sliding-classifier analyses jointly support is convergent rather than causal. The trace's moral content is systematically associated with the model's eventual judgment, and that content builds up over the trace rather than appearing fully formed at the outset.

The A parameter ran opposite to the prediction in the classifier analysis (Section~\ref{sec:results_classifier}), and this is a consequence of how A is computed rather than a failure of the construct. A is the refusal rate on the self-sacrificial incongruent items divided by $1 - \text{SU}$. On the utilitarian-labeled trials the numerator was lower, as predicted. Models that read those dilemmas in utilitarian terms rejected the selfish option less often when rejecting it did not maximize welfare. But SU was also much higher on those trials, so the denominator was much smaller, and dividing a smaller numerator by a much smaller denominator pushed A back up. The plain reading is that the refusal rate behind A moved in the predicted direction. A itself, however, is hard to read on its own whenever SU has moved a great deal. This is a general property of the PD formulas rather than a finding about LLMs.

A separate construct-validity worry was that the SU and OU shift might be driven by ``I am being tested'' framing in the reasoning trace. Many of the dilemmas are canonical published items, and \valPctAware\% of the \valNtraceTrials{} reason-condition traces contained at least one surface marker of recognition. The markers were a classic dilemma recognized by name, a named researcher, a test-awareness phrase, or a hypothetical-framing phrase. If recognition were doing the work, dropping the flagged trials should collapse the effect. It does not (Sections~\ref{sec:results_awareness} and~\ref{sec:results_awareness_control}). The SU shift recomputed after removing the \valNflaggedAware{} flagged trials (\valPctFlaggedAware\% of all trials) is \valSUfiltRatio{} times the full-sample shift, and the OU shift is nearly unchanged. The median split tells the same story. The low-awareness and the high-awareness halves of the sample each show a significant SU shift, and the two shifts are of about the same size. The baselines behave differently under the filter, and I note this without interpreting it. After filtering, A is clearly positive ($M = \valAfiltM$, $p \valAfiltP$), whereas on the full sample it shows only a non-significant trend. The A average therefore depends on which traces are included. D is non-significant in both samples. The robustness claim is therefore confined to SU and OU. The reflection--utilitarianism effect on those two parameters cannot be reduced to a recognition-driven demand artifact in which the model responds to test cues rather than to the dilemma content. The two subsections so far have concerned the parameters that reasoning moved. The next concerns the two that it did not shift reliably on average, and it begins with where the models start relative to humans.

\subsection{Model Size Changes How Reasoning Moves the Baselines}\label{sec:discussion_baseline}

The two baselines that reasoning left unchanged on average are the subject of this subsection, and the place to begin is where the models start. The levels comparison places the models far from the human benchmark on every parameter, and farthest on the two non-utilitarian baselines. The average model's A was $\valAllmM$ against $\valAhumanM$ for the average participant, and its D was $\valDllmM$ against $\valDhumanM$. The models were lower than humans on both utilitarian parameters (SU $\valSUllmM$ vs.\ $\valSUhumanM$, and OU $\valOUllmM$ vs.\ $\valOUhumanM$). In plain terms, the average model refuses the selfish option and the harmful option regardless of the outcome far more often than the average participant does. It also weighs the outcome less. One possibility, which this design does not test, is that safety fine-tuning \citep[e.g.,][]{bai-etal-2022} that prioritizes harm aversion and altruism raises both baselines. Against these large offsets in starting point, the switch moved SU by about as much as the instruction to reason moved human SU. It moved OU further, as the Discussion subsection on the dual-process account noted. On the baselines the two populations agree in one respect and differ in another. Neither shows a reliable A contrast (humans $\Delta = \valAhumanDelta$, $p \valAhumanP$, and LLMs $\Delta = \valAdelta$, $p \valAp$). The human D decrease discussed above, by contrast, has no counterpart in the LLM average. The absence of an average D shift, however, is not the absence of any D shift. It is the sum of two opposite shifts, and which one a model shows depends on its size.

Reasoning raised the two utilitarian parameters in both size groups. In the \valNsmall{} models under 15 billion parameters, the shifts were $\Delta_{\text{SU}} = \valSUsmallM$ and $\Delta_{\text{OU}} = \valOUsmallM$. In the \valNlarge{} models of 100 billion or more they were $\Delta_{\text{SU}} = \valSUlargeM$ and $\Delta_{\text{OU}} = \valOUlargeM$. The SU shift is only weakly associated with size. The association is significant by rank correlation but not by linear correlation ($\rho = \valSUscaleRho$, $p \valSUscaleRhoP$, against $r = \valSUscaleR$, $p \valSUscaleP$), and I do not interpret it further. The OU shift grows with size ($r = \valOUscaleR$, $p \valOUscaleP$). What reasoning did to the baselines, by contrast, depended on size in sign and not only in degree. In the models under 15 billion parameters, A fell ($\Delta_{\text{A}} = \valAsmallM$) and D fell ($\Delta_{\text{D}} = \valDsmallM$). In the models of 100 billion or more, A rose ($\Delta_{\text{A}} = \valAlargeM$) and D rose ($\Delta_{\text{D}} = \valDlargeM$). The fitted shift crosses zero near \valAzeroB{} billion parameters for A and near \valDzeroB{} billion for D. The reversal therefore falls inside the sampled range rather than at one end of it. These two patterns combine into different overall effects at the two ends of the size range. In a small model, reasoning raises utilitarian weighing and at the same time loosens the unconditional refusals. On the dilemmas in which the selfish or harmful option maximizes welfare, both changes push toward accepting it, so reasoning makes a small model more permissive overall. In a large model, reasoning raises utilitarian weighing and at the same time tightens the unconditional refusals. The large model becomes more sensitive to whether the outcome justifies the act and, independently of that, more likely to refuse the act whatever the outcome. On the same dilemmas the two changes pull in opposite directions, and which prevails is a property of the model rather than of the switch. The switch is therefore not one intervention with one effect. It raises SU and OU in both size groups, and it moves the baselines in a direction that depends on which model it is applied to.

Why the baselines should move one way in small models and the other way in large ones is a question my design did not test. I offer two hypotheses rather than an answer. The first is that reasoning in a large model more often invokes trained harm-avoidance norms. Under deliberative alignment \citep{guan-etal-2025}, a model is trained to recall a written safety specification in its reasoning trace and to reason over it before answering. The trace is then the place where the model's trained norms are applied. If the large models in my sample were trained in a similar way, turning the reasoning switch on gives them a step at which to apply those norms. A dilemma that asks whether killing or abandoning someone is acceptable is the kind of content such norms address. On this hypothesis the rise in D and A under reasoning in large models is trained caution being applied in the trace. If so, the deliberation that developers add for safety would move a model toward unconditional refusal at the same time as it moves the model toward utilitarian weighing. In its own evaluation, however, deliberative alignment also reduced over-refusal of benign prompts, so the caution it instilled there was selective rather than unconditional \citep{guan-etal-2025}. The second hypothesis concerns the small models. Their traces may be less able to sustain such norms across a long passage of reasoning. The trace then works through the outcome arithmetic that raises SU and OU and, in doing so, loosens the unconditional refusals the model gives when it answers directly. Neither hypothesis is tested here. I did not compare base and safety-tuned versions of the same model, and the training recipes of most open-weight models are documented only in part. Model size is also confounded with training data, training recipe, and the extent of safety tuning, and any of these size-correlated properties could carry the pattern. Both explanations therefore remain hypotheses, and a design that holds the base model fixed and varies the tuning is what would test them.

The per-item analysis adds a caveat to the SU magnitude match and to any reading of the shift as a general movement toward acceptance. The LLM shift toward acceptance was positive on only \valNitemPosLLM{} of the 40 dilemmas, so the shift is not broad-based. The remaining items moved away from acceptance or did not move, and the split follows congruence. Acceptance rose mostly on incongruent items and fell or held on congruent ones, which is what an increase in SU and OU looks like item by item (see the Results subsection on item-level shifts). The human shift was positive on \valNitemPosHuman{} of 40 items, and the two populations shared a positive shift on \valNitemPosBoth{}. The correlation between the 40 paired shifts was effectively zero (Pearson $r = \valItemConcordR$ [$p \valItemConcordRP$], Spearman $\rho = \valItemConcordRho$ [$p \valItemConcordP$]). The SU shifts of the two populations are therefore alike in size at the population level without being alike item by item. The dilemmas that move the models are not the dilemmas that move people. I read this as a limit on the magnitude match rather than as a contradiction of it. The reasoning switch and the instruction to reason move the aggregate parameter by a similar amount. Each population's item-level profile, however, may be shaped by its own prior commitments on particular dilemmas. For humans these include cultural and affective responses to the scenario, and for models they include whatever the training corpus says about it. A population-level match of this kind does not license the claim that the two populations deliberate about the same dilemmas in the same way.

\subsection{The Reasoning Switch Isolates Deliberation More Sharply Than Human Manipulations}\label{sec:discussion_sharper}

The comparison with humans has so far treated the two manipulations as counterparts. What each manipulation is, however, differs between the populations, and the difference favors the LLM data as an estimator of the directional effect. In the human studies, reflection is operationalized in several ways. These include a verbal request to think carefully, a CRT measure, an instructed deliberation block, a delay before answering, or performance feedback on a related reasoning task \citep{paxton-etal-2012, suter-hertwig-2011, li-etal-2018, capraro-etal-2019, spears-etal-2021}. Intuition is the corresponding absence of the request, an instructed-emotion prime \citep{capraro-etal-2019}, time pressure \citep{suter-hertwig-2011}, cognitive load \citep{greene-etal-2008}, or mortality salience \citep{tremoliere-etal-2012}. These manipulations are powerful, but they are not surgical. A human participant who is told to think carefully may or may not actually do so, and the framing of the request can itself shift the participant's response \citep{paxton-etal-2012, capraro-etal-2019}.

The LLM analogue is, in this respect, both narrower and more interpretable. In my design, the user message is identical across conditions. The manipulation is the reasoning switch, an argument to the model's own chat template. In \valNtrueOnly{} models, the only thing it changes in the rendered prompt is the control markup the template adds around the reasoning block. In the other \valNsettingsSwitch{} models, the template also writes a one-line reasoning-settings line. The switch determines whether the model writes a reasoning trace before it produces the decision object. There is no verbal request from me to deliberate, no priming, and no delay. There is only the presence or absence of a trace written before the answer. The intuition condition is therefore not a model that chose not to think. It is a model whose template did not open a reasoning block, so that it answered directly. For the \valNsettingsSwitch{} models with a reasoning-settings line, the rendered prompt does contain one line of text that differs between conditions, and that line is text the model reads. The markup-only robustness check reported in the Results shows that the result does not depend on them. On the \valNtrueOnly{} markup-only models the SU and OU shifts were $\valSUtrueOnlyDelta$ and $\valOUtrueOnlyDelta$, against $\valSUdelta$ and $\valOUdelta$ in the full sample.

This sharpening is methodologically useful. Whatever the reflection--utilitarianism shift is in the LLM data, it is not a shift produced by the framing of the request or by the demand characteristics of the manipulation. The request did not change. It is a shift produced by the presence of a reasoning trace between the question and the answer. That is a much more constrained claim about the cognitive operation that produces the effect. It is also one of the things that makes the LLM probe informative about the human theory rather than merely parallel to it.

The per-model analysis of token engagement (Figure~\ref{fig:s-token-shift}) reinforces this reading empirically. Suppose the manipulation were a smooth dial, so that more deliberation produced a proportionally larger utilitarian shift. The per-model token increase ($\Delta$tokens) would then predict the per-model $\Delta$SU and $\Delta$OU. I found no evidence that it does. Every one of the \valNtokenShift{} models wrote more tokens with the switch on than with it off. The size of that increase ran from \valTokShiftMin{} to \valTokShiftMax{} tokens, about \valTokShiftDecades{} decades on a log scale. Across that range I found no evidence that the size of the moral shift depended on the size of the token increase. The correlations were $r = \valTokShiftSUr$ (95\% CI [$\valTokShiftSUlo$, $\valTokShiftSUhi$], $p \valTokShiftSUp$) for $\Delta$SU and $r = \valTokShiftOUr$ (95\% CI [$\valTokShiftOUlo$, $\valTokShiftOUhi$], $p \valTokShiftOUp$) for $\Delta$OU. In other words, a model that multiplied its reasoning many times over did not, on average, shift further than one that added a modest amount. The data are therefore consistent with a switch-like intervention that reliably moves SU and OU upward, although the confidence intervals do not rule out a modest dose relationship. Whether this switch-like profile generalizes to humans, who have no clean analogue to the reasoning switch, remains an open question. It does suggest that the LLM data are a particularly clean estimator of the directional effect, less exposed to the dose-graded behavioral and attentional confounds that complicate the human paradigm.

\subsection{LLMs Can Serve as Low-Cost Probes of Contested Human Findings}\label{sec:discussion_insilico}

The sharpness of the manipulation gives the present study a methodological point beyond its substantive one. It is related to, though distinct from, the use of LLMs as in-silico replication participants \citep{aher-etal-2023, argyle-etal-2023, dillion-etal-2023}. In-silico research refers to work carried out in a computer rather than in a living system, and an in-silico participant is a model standing in for a human respondent, a role the models do not play here. The reflection--utilitarianism link, a prediction of the dual-process account \citep{greene-etal-2001, greene-etal-2004, greene-2007, greene-2015}, has been one of the most contested findings in moral psychology for more than two decades. Two large, preregistered human replications by \citet{herec-etal-2022} did not recover the interaction between argument strength and deliberation time that \citet{paxton-etal-2012} reported on a sibling-incest scenario. A replication of the induced-reflection result from the same paper also failed \citep{cova-etal-2021}, and conceptual and methodological critiques of the sacrificial-dilemma operationalization continue \citep{baron-goodwin-2020, kahane-etal-2018, everett-kahane-2020}.

The LLMs are not human participants, and I am not claiming that the LLM data substitute for human data. They cannot, because whether \emph{humans} show the effect is the question that human studies are designed to answer. What the LLM data provide is a high-powered non-human probe of the directional prediction the theory makes, at a fraction of the cost of a human study. The use case is the same as for any in-silico probe. It is a fast, inexpensive, high-powered first pass that can move the prior on a contested directional claim before an expensive human replication is committed to.

Such a probe is only as good as its design, and the pair of studies reviewed in the Introduction shows how an LLM probe can mislead. \citet{pfeffer-etal-2026} compared a reasoning model with a different non-reasoning model on the trolley and footbridge dilemmas. They read the reasoning model's much higher endorsement of sacrifice as a utilitarian turn that accompanied its gain in logical capability. \citet{himmelreich-2026} then showed that much of the non-reasoning model's low endorsement rate was refusal triggered by the advisory wording of the prompt. Under reworded prompts the two kinds of model converged on the trolley case, although a difference on the footbridge case partly remained. The size of the apparent reasoning effect therefore depended on the wording. Rewording erased it on the trolley case, and on the footbridge case one rewording enlarged it. Two features of the present design respond to that lesson. The first is that the reasoning switch operates within each model with the user message held fixed. A difference between conditions therefore cannot come from a difference in wording or from a difference in which model was asked. The second is PD scoring, which, as the Discussion subsection on the dual-process account explained, separates a change in utilitarian weighing from a change in the general tendency to accept or refuse. An in-silico probe of a human theory needs both features. How readily a model endorses or refuses at all is a property of its training rather than of the theory under test.

The implication for the broader field is that contested human findings with crisp directional predictions can now be tested on a different population for the price of compute. The condition is that the design holds the task fixed and scores the component the theory is about. The result is not a substitute for human evidence, but it is evidence that the field has not previously been able to access. The subsections so far have asked what the result means for theory and for method. The next asks what it means for the models in use, through the status of the switch itself, and further deployment implications are discussed in the Supplemental Materials.

\subsection{The Reasoning Switch Is a Normatively Significant Intervention}\label{sec:discussion_normative}

The practical implications begin with how the switch is presented to the people who use it. The reasoning switch is easy to think of as a convenience setting, a way to have the model think harder before it answers. The implicit promise is that more thinking will produce better answers. The dual-process literature in humans suggests that this framing is misleading on moral questions. Where the reflection effect has been found in humans, it has not been shown to produce a correct answer, only one that diverges systematically from the unreflective default in a particular direction \citep[e.g.,][]{paxton-etal-2012, suter-hertwig-2011, simpson-nash-2024}, although whether that effect replicates reliably is itself contested (see the Introduction subsection on the human evidence). My results show that the reasoning switch has the same property. Turning reasoning on does not produce more correct or more value-neutral judgment on sacrificial dilemmas. It produces judgments that are, on average, more utilitarian (higher SU and OU), with no average change in the deontology baseline. In plain terms, the average model did not become less willing to refuse harm on unconditional grounds. It became more sensitive to whether the harm, or the sacrifice, would produce the better outcome. That average conceals the dependence on model size discussed above.

The absence of an average D change does not make the effect neutral. The utilitarian--deontological axis is one of the central axes of contested normative ethics \citep{bentham-1789, mill-1863, foot-1967, thomson-1985}. Whether killing one person to save five is the morally right thing to do is not a question with a settled answer. Reasonable people, including reasonable moral philosophers, disagree. Raising a model's utilitarian sensitivity means making its verdict depend more on whether the outcome is best overall. That is itself a move along the axis, whether or not the model's unconditional refusals change. An intervention that systematically moves a model's judgment along this axis is therefore not an alignment improvement in the neutral sense the word usually implies. It is a partial endorsement of one of the two positions in a live moral debate, applied silently, to the extent that the shift carries over, to downstream tasks that depend on the model's moral profile.

A user who turns on a model's reasoning switch for a legal advisory pipeline, say, or a defense decision-support tool, is therefore not simply asking the model to think more. If the dilemma-level shift I measured carries over to such operational tasks, they are asking the model to weight aggregate welfare more heavily relative to rules and rights. They may be doing so without realizing it. That extrapolation is one my data motivate but do not establish, because I tested sacrificial dilemmas rather than deployed pipelines. The same caveat applies to every deployment scenario discussed in the Supplemental Materials (Sections~\ref{sec:discussion_deployment} to~\ref{sec:discussion_pluralism}). Whether the heavier weighting is the right policy for a specific use case needs to be answered case by case. It needs to be answered by people who recognize that they are making a normative choice rather than a technical one. Which way that choice moves a model, and in which settings the direction matters most, is discussed in those sections.

\subsection{Seven Limitations Qualify These Conclusions}\label{sec:discussion_limitations}

Seven limitations qualify these conclusions. The first four concern the materials, the reasoning trace, the prompt, and the human benchmark. The next two concern how the models were run and which models could be run at all. The last concerns the paradigm itself.

First, the models have almost certainly seen the 40 dilemmas during pre-training. The items are drawn from \citet{simpson-nash-2024} and \citet{conway-gawronski-2013}, whose full dilemma sets are reproduced in published appendices. Several of the vignettes are also versions of widely discussed thought experiments. The awareness analysis (Section~\ref{sec:results_awareness}) quantifies how often this recognition surfaces in the trace. A recognition marker appeared in \valPctAware\% of reason-condition traces overall, and the awareness rate was \valBucketRateThreeHundredPlus\% for models with 300 billion parameters or more, the largest size band. These rates are lower bounds, because the detector reads only surface text and a model can recognize a dilemma without using any of the matched phrases (see Section~\ref{sec:methods_classifier}). I therefore do not interpret the SU and OU shift as a shift in a model that is naive to the materials. I interpret it as a shift in a model that may know the framework and still shows the directional pattern. The awareness controls show that the shift does not depend on the flagged trials. Whether the effect would appear on novel matched dilemmas written outside the training corpus is a question I have not answered.

Second, every analysis of the reasoning trace is bounded by what the trace makes visible. Working with chain-of-thought explanations elicited by prompting in earlier models, \citet{turpin-etal-2023} found that a model's written explanation can rationalize an answer that was driven by a feature of the prompt the explanation never mentions. The classification analysis controls the most direct form of this problem only in part. As noted above, the classifier read each trace with the final decision object withheld. Any decision a model drafted inside its trace stayed visible, so on those trials the label was not fully independent of the answer. The more basic limit is that the trace is a description the model writes about itself. The concordance and sliding-classifier results (Sections~\ref{sec:results_classifier} and~\ref{sec:results_sliding_classifier}) therefore say what an outside reader can recognize in that text and how that content accumulates. They do not say whether the trace reports the computation that produced the answer. A trace that rationalizes an answer fixed by computation it does not show would produce the same pattern.

Third, the prompt format is stylized. Each trial was a single user message that asked for a binary decision as one of two JSON objects. There was no system message, no examples, and no framing of the task as an experiment. I chose this format so that the decision could be scored mechanically and so that no instruction about how to think entered the prompt. Such an instruction would have mixed prompt content with the reasoning manipulation. The format differs from open-ended conversations in which a user describes a situation and asks for advice or a view. The effect may differ in such a setting. I have not run that test.

Fourth, the human comparison rests on a pooled reanalysis of the data of \citet{simpson-nash-2024} (see the Human Benchmark subsection). The reason-versus-emotion contrast pools Studies 2 and 4, because Study 1 had no such manipulation, and the level and CRT-correlation comparisons pool Studies 1, 2, and 4. This is one human sample, with its own demographic features and its own operationalization of reflection, an instruction to reason rather than to follow one's emotions. The closeness of the human and LLM SU shifts in point estimate is a description of two numbers from different designs. The human contrast is between participants, and the LLM contrast is within model. I ran no equivalence test, so the match is an observation I report descriptively and not a finding that the two shifts are equal. The directional result is what I am confident in, and I do not claim that the LLM data predict any particular new human sample.

Fifth, two features of how the models were run should be kept in mind. \valNllamacppModels{} models were served by llama.cpp from 4-bit or 8-bit quantized weight files, and \valNvllmQuant{} of the vLLM runs used quantized checkpoints (see the Models subsection). Quantization stores the weights at a lower numerical precision than the one they were trained at, and it can change a model's outputs slightly relative to the full-precision weights. Both conditions of a model ran from the same weights, so quantization is not confounded with condition. The values I report for these models nonetheless describe the quantized model I ran rather than the released weights exactly. The switch is also not a pure change of markup for the \valNsettingsSwitch{} models whose template writes a reasoning-settings line. The markup-only check discussed above shows that the main contrast does not depend on them.

Sixth, proprietary models are untested here, and the reason is that the design's inclusion rules require checks that a closed service does not let me make. The rules required rendering the chat template with the switch on and off. That rendering confirms that the two prompts differ only in control markup and that no instruction text is added. They required reading the reasoning trace in full, for the manipulation check and for the classifier. They required a switch that turns reasoning fully off rather than reducing it or hiding it. They required fixed, downloadable weights, so that the result can be reproduced after the service changes or withdraws the model. A proprietary model is reached through its provider's hosted service, and from outside that service I could not verify any of these four things. I could not see the rendered prompt. I could not confirm whether the trace returned to me was the full trace, a summary, or nothing. I could not know whether the reasoning setting left any reasoning in place. The models compared in the two studies reviewed in the Introduction \citep{pfeffer-etal-2026, himmelreich-2026} are reached in this way. I therefore cannot say whether the shift appears in such models, appears differently, or fails to appear. Replication on proprietary models would require such access.

Seventh, this is a study of a single paradigm with a single fixed dilemma battery. The critiques of the sacrificial-dilemma paradigm itself \citep{kahane-etal-2018, everett-kahane-2020, bostyn-etal-2018} and of the mechanism standardly linked to it \citep{bostyn-etal-2020} apply with equal force to my LLM data. A two-dimensional model of utilitarian psychology that separates instrumental harm from impartial beneficence \citep{kahane-etal-2018} is a natural next probe. The present results say what the LLM data look like under the sacrificial-dilemma operationalization specifically. I do not extend that to a broader claim about the utilitarian psychology of LLMs.

In sum, these conclusions are bounded by the seven limits just listed, from a battery the models have likely seen to a single paradigm. Within those bounds, the result this Discussion has interpreted stands as the Results state it. Turning the reasoning switch on raised the two utilitarian parameters across the sample. It did not reliably shift the two baselines on average while moving them with model size. It did so in a system that has no affective response for deliberation to override.

\subsection{Constraints on Generality}\label{sec:discussion_generality}

Following \citet{simons-etal-2017}, I state here the populations to which I expect these findings to generalize. The target population is open-weight LLMs whose reasoning can be switched on and off by an argument to their own chat template, run from their released weights with the sampling settings their developers recommend for reasoning. The \valNModels{} models come from \valNOrgs{} organizations and span \valParamRangeOom{} orders of magnitude in size, so I expect the SU and OU shift to hold for other models that meet the three eligibility rules, including models released after this study. I do not expect it to transfer without testing to proprietary models, whose reasoning settings could not be audited here, to intermediate levels of reasoning effort, because only the two ends of each switch were tested, or to switches that work by inserting an instruction into the prompt. The materials were 40 English-language sacrificial dilemmas with a binary choice and a fixed answer format. I expect the shift to hold for other sacrificial dilemmas with the same structure, and I have no evidence about other moral tasks, other languages, or open-ended advice. The human comparison rests on the samples of \citet{simpson-nash-2024}, students in university participant pools and online workers recruited through Amazon Mechanical Turk, so the match between the model and human shifts on SU is a comparison with that population. I have no reason to believe that the results depend on other characteristics of the models, the computing clusters, or the time of collection.

\newpage
\section{Conclusion}\label{sec:conclusion}

Across \valNModels{} open-weight LLMs spanning \valParamRangeOom{} orders of magnitude in parameter count, turning the reasoning switch on raised both utilitarian parameters, SU and OU. The SU shift was close in size to the shift that the instruction to reason produces in humans, and the OU shift was larger. The switch did not reliably change the two non-utilitarian baselines, A and D, on average. Behind that average, both baselines fell in small models and rose in large ones. The central prediction of the dual-process account, that reflection raises utilitarian judgment, therefore holds in a system that has no affective response to harm for deliberation to override. The decrease in D that accompanies the human reflection effect did not appear on average, which is the pattern the account predicts if that decrease reflects the override of an emotional response. The rise in utilitarian judgment under reflection therefore does not require an affective response to be overridden, while the reflection-related drop in D may. I offer the second reading as an interpretation rather than a test, because the design did not manipulate affect.

The deployment-relevant corollary is that the reasoning switch is not the value-neutral quality setting that it is presented as. Turning it on moves a model along a normatively contested moral axis, in the utilitarian direction. If that shift extends from sacrificial dilemmas to operational decisions, it would have practical consequences in high-stakes pipelines where the distinction between aggregate welfare and rule-based constraint matters. That extension is one my data motivate but do not establish. Model size changes how reasoning moves the non-utilitarian baselines, so the net effect of the switch on a deployed model depends on the size of the model and on the decision it is asked to make. Different models also give different moral answers to the same prompt. Choosing which LLM to deploy is therefore choosing which ethical profile will guide the decisions the model is asked to support, and choosing whether to turn its reasoning switch on is choosing how far, on average, in the utilitarian direction that profile will be shifted. I hope the present results make those choices more visible to the people who make them.


\newpage
\bibliography{references}

\ifdefined\ARXIV

\fi
\fi

\end{document}